# MDTBench: Benchmarking Large Vision-Language Models for Multidisciplinary Team Decision-Making Capabilities

Pengyu Wang[1,2], Nguyen Anh Thu Tran[1], Paulo Valencia[1], Khue Van Doan[1], Christian Ataiza[3], Yupeng Zhang[1], Andrew Zhang[1], Shuchang Ye[1], Xumou Zhang[1], Usman Naseem[4], Jineel Raythatha[1], Tingchao Hu[5], Zhiping Zhao[5], Yongjin Wang[5], Jindian Liu[5], Xiaoli Lu[5], Yancheng Ye[5], Stephen McNamara [6], Tian Xia[1,2], Michael Fulham[2,*,^] and Jinman Kim[1,2,*,^]

[1]Biomedical Data Analysis and Visualisation (BDAV) Lab, School of Computer Science, The University of Sydney, Australia.
[2]Sydney Health Intelligence Centre (SHIC), Department of Molecular Imaging, Royal Prince Alfred Hospital, Australia
[3] The University of Adelaide, Adelaide, SA, Australia
[4] School of Computing, Macquarie University, Australia
[5] Gansu Wuwei Cancer Hospital, Gansu, China
[6] Department of Respiratory and Sleep Medicine, Royal Prince Alfred Hospital, Australia

*Co-corresponding authors; ^ co-last authors
E-mail(s): jinman.kim@sydney.edu.au; michael.fulham@health.nsw.gov.au

## Abstract

Healthcare multidisciplinary team meetings (MDTs) integrate expertise across specialties to formulate consensus recommendations for complex patient management and are a cornerstone of modern clinical care. Large vision-language models (LVLMs) have demonstrated strong performance on answering medical questions, diagnostic reasoning, and clinical image interpretation, which highlight their potential to support clinical decision-making. However, their ability to inform collaborative, role-specific processes in MDT decision-making is poorly understood, and there is no standardised benchmark for evaluating these capabilities.

Here, we introduce MDTBench, a multimodal benchmark comprising a dataset of reconstructed MDT transcripts, three standardised evaluation tasks and corresponding metrics for assessing complementary capabilities underpinning MDT decision-making: identifying appropriate specialists, generating role-specific contributions and documenting decisions arising from MDT discussions. We used GPT-5 to reconstruct role-aware MDT transcripts from clinical text and images in 5,275 open-access case reports. The resulting dataset comprises 245 specialist roles and 92,489 discussion ‘turns’ from across the MDT membership.

Eight clinicians independently evaluated 20 randomly selected transcripts for clinical evidence fidelity, specialist-role attribution, timelines, causal logic, and MDT style of discourse. Using MDTBench, we evaluated 11 state-of-the-art LVLMs on 702 cases for MDT membership and MDT documentation, and 214 cases for the role-specific MDT contribution comparison, revealing recurring limitations across all three capabilities. Models frequently omitted specialties included in the reconstructed MDT membership lists, produced contributions that did not consistently reflect the assigned specialist role, and generated documentation that lacked clinically important management information, particularly follow-up arrangements and contingency plans. These findings demonstrate the value of evaluating specialist selection, role-specific participation and clinical documentation separately when assessing LVLMs in MDT workflows.

# Introduction

Multidisciplinary team meetings (MDTs) are structured clinical forums in which healthcare professionals from different specialties review patient cases and formulate consensus recommendations for diagnosis and management. Clinical decision-making in this setting requires the integration of heterogeneous evidence, including patient history and examination, imaging, pathology, laboratory, molecular findings, and therapeutic considerations. Because no single source of evidence or specialist perspective is typically sufficient for complex patient management, MDTs bring together complementary expertise to inform collective clinical decisions. MDT discussions have been shown to influence disease staging, treatment selection and the completeness of patient assessment[1,2]. However, increasing caseloads, limited time for case discussion and variable specialist attendance pose challenges to effective multidisciplinary care[3,4].These pressures highlight the potential for artificial intelligence (AI) systems to support MDT preparation, specialist participation and the documentation of clinical decisions.

Advances in large language models (LLMs) and large vision-language models (LVLMs) have expanded clinical AI beyond task-specific prediction towards systems capable of interpreting and integrating diverse clinical evidence, including clinical text, imaging and molecular data[5,6]. These models have demonstrated strong performance in answering medical questions, diagnostic reasoning and interpreting clinical images and highlight their potential to support clinical decision-making[5,7–11]. However, multidisciplinary care requires more than interpreting individual clinical findings or generating diagnostic recommendations. An effective MDT workflow requires identifying appropriate specialist expertise, accurate interpretation of the evidence from relevant specialists and, accurate documentation of decisions and management plans arising from MDT discussions, including insights as to how these recommendations came about. The ability of contemporary LLMs and LVLMs to address these requirements remains poorly understood.

Recent research has increasingly investigated the potential of LLMs to support multidisciplinary clinical decision-making. A systematic review of 34 studies highlighted substantial heterogeneity in evaluation methods[12], underscoring the need for standardised evaluation of AI capabilities in MDT settings. These studies primarily assessed agreement between LLM-generated recommendations and human MDT decisions, rather than systematically analysing model performance across capabilities such as specialist selection, role-specific contributions and clinical documentation. More recent studies have developed multi-agent systems for generating multidisciplinary treatment recommendations[13] and examined the effects of specialist-role prompting on clinical decisions[14]. Although these approaches advance AI-supported MDT decision-making, they have predominantly focused on text-based LLMs, with limited evaluation of LVLMs integrating clinical text and imaging. However, few studies have jointly evaluated specialist selection, role-specific contributions and clinical documentation using standardised tasks and metrics within a common multimodal MDT benchmark.

Developing such a benchmark at scale requires clinical cases that have heterogeneous evidence and detailed accounts of diagnosis and management. Access to transcripts of MDT meetings is limited because of patient confidentiality, institutional governance requirements, and the challenges of recording and sharing clinical discussions. Publicly available MDT resources are scarce or are often educational tumour-board simulations rather than records of routine clinical practice. Open-access case reports, however, provide a valuable alternative by presenting detailed clinical evidence and accounts of patient management, particularly for rare and complex cases. Reporting standards such as the CAse REport (CARE) guidelines encourage documentation of patient history, clinical findings, diagnostic assessment, treatment, follow-up and, at times, outcomes and timelines of key clinical events, allowing case reports to capture changes in evidence and management across the clinical course[15]. Although case reports do not typically document actual MDT discussions, they contain the clinical evidence, specialist findings and management decisions that provide a basis for reconstructing plausible multidisciplinary deliberations. We therefore used open-access case reports as a practical and accessible source for constructing structured MDT transcripts that represent specialist contributions and discussions grounded in the reported clinical evidence.

Here, we introduce MDTBench, a multimodal benchmark comprising a dataset of structured, role-aware MDT transcripts, three evaluation tasks and corresponding metrics for assessing complementary capabilities underpinning MDT decision-making. The three tasks are: (1) MDT membership, which assesses a model’s ability to identify appropriate specialties for the discussion; (2) role-specific MDT contribution, which evaluates a model's ability to generate responses from an assigned specialist’s perspective using available case evidence and preceding MDT discussion, and (3) MDT documentation, which evaluates a model's ability to document the decisions (including management plans and conclusions) arising from the discussion. MDTBench integrates these three evaluation tasks with structured, role-aware MDT transcripts dataset reconstructed from open-access case reports containing clinical text and images, enabling systematic assessment of LVLM capabilities in MDT workflows. Eight clinicians independently evaluated 20 randomly selected transcripts for clinical evidence fidelity, specialist-role attribution, timelines, causal logic, and MDT discourse style. Using MDTBench, we evaluated 11 state-of-the-art LVLMs and identified recurring limitations, including omissions in specialist representation, inconsistencies in role-specific participation and omissions of clinically important information in documentation. By assessing these complementary capabilities separately, MDTBench enables systematic comparison of current LVLMs and evaluation of progress towards reliable AI support for multidisciplinary clinical care.

# Results

## MDTBench dataset construction and clinical evaluation

MDTBench dataset comprises 5,275 cases spanning thoracic, brain, breast and urological disease, with 92,489 discussion ‘turns’ from across the MDT membership, 245 specialist roles and 13,572 imaging-modality instances (Fig. 1a, c). Source reports were published between January 2022 and January 2026 under open-access licences permitting reuse and adaptation and contained at least two distinct imaging modalities (excluding histopathology), alongside pathological and laboratory findings and longitudinal accounts of diagnosis and management. Full-text PDFs, including clinical text and figures, were used to reconstruct role-labelled discussions linked to the reported evidence. Each transcript followed a common structure comprising specialist membership, a case summary, a role-labelled discussion, decisions and plan, and a conclusion. These reconstructions were intended as standardised, source-grounded references rather than records of real MDT meetings. We evaluated 11 LVLMs (Fig. 1b) spanning proprietary general-purpose, open-weight general-purpose, and medically specialised models (Table 1; Methods). We also provide the transcript-generation pipeline (details in Data / Code Availability), enabling reproducible reconstruction of MDT discussions from additional case reports.

To examine the extent to which the reconstructions preserved source-reported evidence and conclusions, eight clinicians independently compared 20 randomly selected transcripts with their corresponding case reports (Fig. 1d). Reviewers scored six dimensions on a five-point scale: core facts and evidence (Fidelity), timeline and causal logic (Coherence), absence of unsupported content (Supportability), specialist-role attribution (Attribution), conclusion support (Conclusion) and MDT discourse style (Style). The mean rating was 4.67/5 with 95.6% of ratings at 4 or 5 (Fig. 1e). Conclusion and Attribution received the highest mean ratings, whereas Style had the lowest mean and greatest variability. These results support that the reconstructed transcripts retained clinical evidence and conclusions reported in the source cases.

## MDT membership reveals increasing specialist omissions with team size

MDT membership evaluates an LVLM’s ability to identify appropriate specialist expertise from a case summary and associated imaging evidence. We evaluated this capability using 702 MDTBench cases derived from reports published in 2025. Predicted membership lists were compared with the corresponding reconstructed MDTBench reference lists using mean case-wise specialist F1 (Methods). Proprietary general-purpose models achieved the three highest scores. Claude Opus 4.8 achieved the highest mean F1 (0.729), followed by GPT-5.5 (0.722) and Claude Sonnet 4.6 (0.704) (Fig. 2a). However, predicted membership lists exactly matched the reconstructed reference lists in only 0.2–2.8% of cases across models (Fig. 2a). Across model groups, predictions omitted reference specialties and included additional specialties, with an average of 1.6–3.4 omitted reference specialties per case. Precision exceeded recall for all models except Claude Sonnet 4.6 (Fig. 2b), indicating that omissions were more prevalent than additional predictions relative to the reference.

The number of omitted reference specialties increased with reference-team size, although mean specialist F1 remained relatively stable with a maximum difference of 0.04 across team-size groups within each LVLM group (Fig. 2c). Mean omissions more than doubled between four-member teams and teams with eight or more members. Similar F1 scores therefore did not imply similar numbers of omissions. Analysis of individual specialties showed that these omissions were unevenly distributed across the specialist roles (Fig. 2d). Specialties such as Neurology, Pulmonology and Radiology were identified relatively reliably compared to other specialists. By contrast, Pharmacy and Internal Medicine were common in the reference membership lists yet were rarely predicted, with recall ranging from 0.01 to 0.22 for Pharmacy and from 0 to 0.05 for Internal Medicine across models.

## Role-specific MDT Contribution varies across specialties and successive discussion turns

Role-specific MDT Contribution assesses models’ ability to generate appropriate responses from an assigned specialist perspective using available case evidence and preceding MDT discussion. We randomly selected 285 cases randomly selected from the 702 MDTBench cases used for MDT membership. The comparison included only target turns with valid responses and successful evaluations for all models, spanning 214 cases. Models produced successive contributions for each assigned role. We used an LLM evaluator with weighted scoring criteria following HealthBench’s approach to evaluating open-ended clinical responses against structured, case-specific criteria[16]**.** The criteria for specialist interaction were informed by Cancer Australia’s *Principles of multidisciplinary care*[17] to reflect the clinical responsibilities, communication and collaborative participation expected of specialists in MDT discussions (Methods). The evaluator scored the extent to which the model responses fulfilled the assigned role, were supported by available evidence, addressed the discussion and case-specific requirements, and offered clear, clinically useful input without overstating certainty. Later responses were also assessed for incorporating new information and adding value beyond earlier responses, with penalties for errors such as unsupported claims and contradictions (Methods). These assessments were combined into a participation score using weighted criteria and penalties for predefined errors. GPT-5.5 achieved the highest mean participation score (0.853, 95% CI 0.838–0.867; Fig. 3b). Among the ten most frequent specialist roles, the difference between each model’s highest and lowest mean scores ranged from 0.11 to 0.35 (Fig. 3a, right). Thus, a model’s mean participation score across all evaluated contributions could mask differences in its performance when assigned different specialist roles.

Content alignment measured the extent to which model-generated responses covered clinically important information in the corresponding specialist contribution from the reconstructed MDT transcript (Methods). The content alignment score was weakly associated with participation scores across individual contributions (Spearman $\rho = 0.21$; Fig. 3b), indicating that coverage of this information did not closely track overall participation quality. To assess changes over successive turns, we used the role-quality score which was calculated from the same evaluator’s ratings of six general criteria, excluding case-specific requirements, progression criteria and error penalties to enable comparisons across turns (Methods). Within each case and specialist role, we compared the second contribution’s role-quality score and the mean score of third-and-later contributions with the first contribution’s score. Mean changes were small, with fewer than half of the evaluated sequences showing an increase in each comparison for every model (Fig. 3a, left; Methods). Later contributions therefore showed no consistent improvement in role-quality scores as more discussion context became available.

Error frequencies varied across models (Fig. 3c). The evaluator flagged unsupported facts, defined as claims not supported by the evidence, in 13.2–63.1% of the contributions across the models. Other prominent errors included overconfidence or uncertainty distortion (2.9–64.8%), where claims were more certain than the available evidence, and role drift (0.8–47.2%), which measured contributions that departed from the assigned specialist role. Some models also showed repetition without progression (2.4–40.1%) which measured frequently repeated earlier content without adding clinically useful information in later contributions.

## MDT documentation remains source-faithful but incomplete

MDT documentation evaluated if the models preserved decisions and plans arising from a supplied MDT discussion. We evaluated this capability using the same subset of 702 MDTBench cases for MDT membership (Methods). Given the specialist membership list, case summary and role-labelled discussion, each model generated decisions-and-plan and final-conclusion sections. Following a similar rubric-based approach as in role-specific MDT contribution, outputs were scored against case-specific reference criteria, each specifying a clinical decision, management action or conclusion to be retained in the generated documentation (Methods). The documentation score measured satisfaction of these criteria, weighted by clinical importance, with penalties for predefined errors (Methods). Claude Opus 4.8 obtained the highest overall documentation score (0.724, 95% CI 0.712–0.736; Fig. 4a). Across all 11 models, final-conclusion scores were lower than decisions-and-plan scores, with 95% bootstrap confidence intervals for paired differences excluding zero. Even the highest-scoring model did not retain all information specified in the reference criteria.

To characterise the main documentation errors, we distinguished omissions, defined as missing information specified by the reference criteria, from other errors, including unsupported additions and contradictions. Errors were weighted by their potential impact on clinical decisions and subsequent care, with greater weight assigned to more consequential errors (Methods). Omissions accounted for an average of 87–93% of the weighted error burden per case across models (Fig. 4b). An LLM evaluator further rated five complementary documentation dimensions (Methods). Among these, source fidelity evaluated if the generated statements were supported by the case summary,

MDT discussion and the reference decisions and plan, and final conclusion sections. Decision completeness assessed the extent to which generated documentation preserved the clinical decisions, management plans and conclusions specified by the case-specific reference criteria. Source fidelity scores were high across models (0.84–0.96), while decision completeness scores were consistently lower (0.41–0.85; Fig. 4c). These results suggest that generated information may remain faithful to the supplied evidence while leaving clinically important information undocumented.

To determine which types of information were least preserved, we grouped the reference criteria into eight content categories, each representing a different type of information that MDT documentation should retain, such as diagnostic conclusions, treatment decisions and follow-up arrangements. Category scores quantified the proportion of required information retained in the generated records, weighted by clinical importance (Fig. 4d; Methods). Follow-up arrangements and uncertainty or contingency planning categories were particularly poorly preserved, despite being specified in the reference criteria. The highest-scoring model, Claude Opus 4.8, achieved 0.507 for follow-up, compared with 0.814 for diagnostic consensus and 0.795 for treatment or procedural decisions.

# Discussion

MDTBench shows that current LVLMs demonstrate varying levels of performance in MDT membership, role-specific MDT contribution, and MDT documentation. Models identified relevant specialties, generated largely source-faithful documentation, and produced contributions that met some of the requirements of their assigned specialist roles. However, specialist coverage and preservation of decisions and plans remained incomplete, while contribution quality varied across specialist roles and showed no consistent improvement over successive turns. These findings identify distinct limitations in LVLM performance across the three evaluated tasks, highlighting the need to assess and improve each capability separately.

**Omissions persist in MDT membership and MDT documentation**. Omissions emerged as an important limitation in MDT membership and dominated the weighted errors in MDT documentation despite high source fidelity scores (Fig. 4c). Because documentation models were given the MDT discussion, failure to reproduce reference-specified information can reflect incomplete retention of available content rather than an inability to generate clinically plausible statements. Follow-up arrangements and contingency plans were especially vulnerable, suggesting that principal diagnostic or treatment decisions may be preserved more reliably than the instructions governing implementation, monitoring or reconsideration. However, this pattern may also reflect the nature of case reports, which often emphasise diagnosis and treatment over detailed follow-up and contingency planning. These observations support evaluating omissions and unsupported additions separately. Similarly, identifying several relevant specialties does not ensure complete specialist coverage of the MDT membership. The increasing number of omitted specialties in larger teams, despite relatively stable F1 scores (Fig. 2c), highlights the importance of evaluating specialist omissions alongside overall performance. These findings motivate a shift in emphasis from assessing only the support for generated statements to also identifying omissions of clinically important information. Thus, for model development, reducing unsupported generation and improving information retention should be treated as distinct objectives.

**Specialist role assignment does not ensure effective participation**. Assigning a specialist role to a model does not guarantee consistent performance across cases or as discussions progress. Variation in participation scores (Fig. 3a) across specialist roles suggests that a model with a high overall participation score may not perform equally well across specialties. Overall model rankings may therefore be insufficient for selecting a model for a particular specialist role. This variation may reflect differences in the responsibilities of each specialist, and the clinical evidence and reasoning required for individual cases. As MDT discussions progress, models must assess if new evidence warrants revising earlier interpretations and identify how subsequent contributions can add value to the discussion. However, later contributions showed no consistent improvement in role-quality scores (Fig. 3a), and some models repeated earlier information rather than adding new insights. Nevertheless, a lack of improvement does not necessarily indicate ineffective participation, as maintaining an earlier judgement may be appropriate when new evidence does not warrant revision. Improving role-specific MDT contributions therefore requires models to maintain their assigned specialist perspective, respond appropriately to new evidence and contribute meaningfully as discussions progress.

**Medically specialised models do not guarantee stronger MDT decision-making capabilities**. The medically specialised LVLMs did not show a consistent advantage across the three evaluated capabilities (Figs. 2–4). This may be because conventional medical model training places greater emphasis on clinical knowledge and image interpretation rather than on the capabilities required for MDT decision-making. However, this explanation remains uncertain because the evaluated models differ in architecture, training data, scale and our experiments do not isolate the effect of medical adaptation on MDT performance. These findings highlight the importance of evaluating models on specific MDT capabilities rather than assuming that medical specialisation leads to better performance across these capabilities, as medical specialised models do not ensure stronger performance across these tasks.

## Limitations

MDTBench has several limitations. First, MDTBench transcripts were reconstructed from published case reports rather than recorded from actual MDT meetings. Although clinician evaluation supported the fidelity of the sampled reconstructed clinical content and conclusions, the transcripts do not reproduce the spontaneity, institutional practices and interpersonal dynamics of real MDT discussion. Case reports usually describe complex or unusual presentations and generally will not reflect the prevalence or range of cases encountered in routine MDTs. Second, the generated specialist membership lists and contributions represent possible clinically appropriate configurations and responses rather than the only valid ones. Therefore, differences from these references do not necessarily indicate incorrect specialist selection or contributions. Third, the use of LLMs from the same model family for transcript reconstruction, evaluation criteria generation and assessment may introduce model-family bias, particularly when evaluating models from that family. Although evaluation criteria were generated independently of candidate outputs and candidate identities were withheld from the evaluator, such bias cannot be excluded. Independent evaluation using other model families and clinical reviewers could further establish the robustness of the findings. Fourth, MDT practices are likely to differ across healthcare systems, such as the United States, United Kingdom, and Australia, in terms of specialist composition, meeting structure, medico-legal influences, and decision-making processes. These differences may limit the generalisability of MDTBench to routine MDT practices across different countries. Finally, future work will build on MDTBench by extending its evaluation to real-world MDT meeting records across a broader range of clinical specialties through Human Research Ethics Committee (HREC)-approved studies, further strengthening its clinical relevance and generalisability.

# Methods

This section describes the construction of the MDTBench dataset, clinician validation of the reconstructed transcripts, the design of the three evaluation tasks and their corresponding metrics, the baseline LVLMs and the statistical analyses.

## MDTBench dataset construction

### Case-report collection and eligibility

We collected published case reports from *BMJ Case Reports*, *the Journal of Medical Case Reports* and *Surgical Case Reports*. Selection criteria were: published between January 2022 and January 2026; the clinical domains of thoracic, brain, breast or urological disease; contained at least two distinct medical imaging modalities (histopathology excluded from the modality count); must be explicitly released under Creative Commons licences permitting the intended research reuse and adaptation, including Creative Commons Attribution (CC BY) and Creative Commons Attribution–NonCommercial (CC BY-NC); and had full-text available. Reports with unclear reuse licences or identified as duplicates were excluded. For each retained report, we recorded its DOI, title, journal, publication year, licence information and source-file location to maintain attribution and allow generated data to be traced to their source.

### MDT transcript reconstruction

Each selected case-report PDF was processed by GPT-5 (gpt-5-2025-08-07) using the OpenAI Responses API, as a multimodal file input, without separate optical character recognition, text reconstruction or figure-caption extraction. The API supplied the model with extracted text and page images, making the clinical figures available alongside the report text. A fixed, schema-constrained prompt (Supplementary 4.1) instructed the model to reconstruct the source case as an MDT-style discussion while preserving the clinical evidence and temporal information reported in the original article. The prompt required statements about the patient’s history, findings, diagnosis, treatment and outcomes to be grounded in information documented in the report text or shown in its figures and prohibited the addition of unsupported case-specific findings, treatments, or outcomes based on general medical knowledge. Statements based on information in the figures were linked to the corresponding source figures, whereas information not reported in the source was recorded as unspecified rather than inferred. Discussion turns, each defined as a single contribution by one specialist within the reconstructed MDT discussion, were assigned to clinically appropriate specialists, with findings, interpretations and recommendations consistent with each specialist’s responsibilities and the available case evidence.

Each transcript followed a predefined structure comprising a specialist membership list, case summary, role-labelled MDT discussion, decisions and plan, and final conclusion. Outputs were returned in a structured format for subsequent validation and benchmark construction.

### Structured case-evidence extraction

The MDT transcripts and structured diagnostic evidence packets were generated independently from the original case reports. Each selected PDF was processed separately by GPT-5 to extract a diagnostic evidence packet – a structured collection of presentation and diagnostic findings. Using a fixed schema-constrained prompt (Supplementary 4.2), the model extracted presenting symptoms, relevant history, examination findings and diagnostic evidence, including laboratory, microbiological, imaging, pathological and genetic or molecular test results. Treatment, management, treatment-response, follow-up and outcome information were excluded during extraction. The prompt instructed the model to extract only clinical facts explicitly reported in the source PDF, preserve reported test names, results, numerical values and units, and omit information that was not reported rather than infer it from general medical knowledge.

All evidence packets were returned in a predefined structured format and validated against the expected schema before downstream use. Clinical information was organised into separate categories for constructing model inputs and the evidence supplied to evaluators. The specific inputs and evaluation evidence restrictions are described in the corresponding evaluation sections below.

## Clinician validation of MDT transcripts

Eight clinicians independently reviewed 20 randomly sampled MDTBench transcripts by comparing each transcript with its corresponding source case report. The assessment examined preservation of the reported clinical evidence and conclusions, appropriate attribution of information to specialists, and presentation as an MDT-style discussion. Reviewers rated each transcript using a five-point scale across six dimensions:

1. **Core facts and evidence (Fidelity)**: faithful preservation of patient characteristics, investigations, diagnosis, treatment and outcomes.
2. **Timeline and causal logic (Coherence)**: consistency of the sequence of clinical events and causal relationships with the source report.
3. **Absence of unsupported content (Supportability)**: absence of findings or claims unsupported by the source report.
4. **Specialist-role attribution (Attribution)**: appropriate assignment of clinical information and interpretations to specialists.
5. **Conclusion support (Conclusion)**: support from the source evidence for the final MDT diagnosis and management plan.
6. **MDT discourse style (Style)**: presentation as an exchange of specialist perspectives rather than a single-author narrative.

## Evaluation Design

MDTBench was designed to evaluate three capabilities underpinning MDT decision-making: MDT membership, role-specific MDT contribution and MDT documentation. Model evaluation was conducted using a subset of 702 MDTBench cases derived from reports published in 2025 that met the selection criteria (Results). The publication year was used solely to define the evaluation subset, without applying additional case-selection criteria. This cohort was used for MDT membership and MDT documentation. For the more computationally intensive role-specific MDT contribution task, 285 cases were randomly selected from these 702 cases. Some models declined to answer medical questions or generated responses that did not conform to the required output format. Model comparisons therefore included only discussion turns with valid responses and successful evaluations for all models, spanning 214 of the 285 sampled cases. For each task, model inputs were constructed from predefined sections of the MDTBench transcripts, structured diagnostic evidence packets, and associated images. Models were evaluated using standardised prompts and structured output formats specific to each task. Detailed scoring procedures are described in the Evaluation Metrics section.

**MDT membership**. This task assessed models’ ability to identify appropriate specialist expertise for multidisciplinary case review. For each case, models received the case summary and associated imaging evidence, while the reference membership list, MDT discussion, decisions and plan, and final conclusion were withheld. Models were instructed to predict a structured list of clinically justified specialist roles, without a predefined list of specialties or a fixed team size. The reference was the specialist membership list in the corresponding MDTBench transcript. Predicted and reference specialist labels were standardised before comparison, as described in the MDT membership metrics section below.

**Role-specific MDT contribution**. This task assessed models’ ability to generate successive contributions from an assigned specialist perspective using case evidence and the preceding MDT discussion. For each case and specialist role, the same model generated all contributions assigned to that specialist within a single multi-turn conversation. At each turn to be generated, the corresponding reference specialist contribution was withheld and retained for evaluation. For the first contribution, the model received the assigned specialist role, a description of its responsibilities, the case summary, structured diagnostic evidence packet, preceding MDT discussion and available imaging evidence. For subsequent contributions, the model received the MDT discussion that occurred since its previous contribution, while retaining its earlier generated contributions in the conversation context. This setup allowed assessment of responses to new discussion context and consistency with earlier contributions. As described above, treatment, management, treatment-response, follow-up and outcome information was excluded when constructing the diagnostic evidence packet. These types of information were not systematically excluded from the separately supplied case summary or preceding MDT discussion and could therefore remain available to the model. The evidence restrictions applied during scoring were defined separately from the generation inputs and are described in the role-specific MDT contribution metrics section.

**MDT documentation**. This task assessed models’ ability to record decisions, management plans and conclusions arising from MDT discussions. For each case, the model received the specialist membership list, case summary and complete role-labelled MDT discussion. The reference decisions-and-plan and final-conclusion sections were withheld during generation. Each model generated the two sections in separate calls using predefined structured output formats. The decisions-and-plan section was intended to record agreed diagnostic conclusions, investigations, treatments, referrals, monitoring arrangements and contingency actions. The final-conclusion section was intended to provide a concise synthesis of the overall MDT consensus. The two sections were evaluated independently to distinguish preservation of detailed clinical actions from synthesis of the overall consensus. Scoring procedures are described in the MDT documentation metrics section.

# Evaluation Metrics

MDT membership was evaluated by comparing predicted and reference sets of specialties after specialist-role canonicalisation, which mapped synonymous labels to a common specialist name. For role-specific MDT contribution and MDT documentation, we developed structured LLM-based evaluators. Contribution criteria assessed fulfilment of the assigned specialist role, responses to the preceding discussion and, for later contributions, progression beyond earlier responses. Documentation criteria specified clinical decisions, management plans and conclusions to retain. Both tasks also included criteria identifying errors subject to penalties. Case-specific criteria were generated from the relevant MDTBench reference content and discussion context without access to the model responses being evaluated. The evaluators assessed each output against these criteria, and scores were calculated by applying predefined weights to satisfied criteria and penalties to identified errors. The criteria, weights and scoring procedures for each task are described below.

## MDT membership metrics

The primary metric for MDT membership performance was mean case-wise specialist F1, calculated by comparing the predicted and reference specialist membership lists for each case and then averaging across evaluated cases. This approach assigned equal weight to each patient case regardless of reference membership list size. We additionally evaluated specialist-level precision and recall, the number of omitted and additional specialties, and performance across reference-team sizes to characterise differences not captured by the overall F1 score.

Before scoring, predicted and reference specialist labels were processed using the same canonicalisation procedure, which mapped spelling variants, abbreviations and synonymous titles to common specialist names. Labels were Unicode-normalised, converted to lowercase ASCII and stripped of honorifics and non-semantic role descriptors. They were then mapped to a predefined list of specialist roles using exact aliases and ordered regular-expression rules. Unmatched labels were assigned to the category Other. The meeting chair was excluded from both predicted and reference lists, while clinical and supportive roles, including Nursing, Pharmacy, Allied Health and MDT Coordination, remained eligible for evaluation. After canonicalization, specialist labels were counted as matches only if they were identical.

For case $i$, let $Y_i$ and $\widehat{Y}_i$ denote the sets of distinct specialties in the reference and predicted specialist membership lists, respectively, after canonicalization. Case-wise precision, recall and F1 were defined as:

$$P_i = \frac{|Y_i \cap \widehat{Y_i}|}{|\widehat{Y_i}|},\ R_i = \frac{|Y_i \cap \widehat{Y_i}|}{|Y_i|},\ F1_i = \frac{2|Y_i \cap \widehat{Y_i}|}{|Y_i| + |\widehat{Y_i}|} = \frac{2P_iR_i}{P_i + R_i}$$

For model $m$, mean case-wise specialist F1 was calculated as:

$$\overline{F1_m} = \frac{1}{N_m}\sum_{i=1}^{N_m} F1_i$$

where $N_m$ was the number of available evaluated cases for that model. We additionally calculated case-wise Jaccard similarity,

$$J_i = \frac{|Y_i \cap \widehat{Y_i}|}{|Y_i \cup \widehat{Y_i}|}$$

Exact-set agreement was assigned a value of 1 when the predicted and reference sets were identical and 0 otherwise. We also calculate the numbers of omitted reference specialties $|Y_i \setminus \widehat{Y_i}|$ and additional specialists $|\widehat{Y}_i \setminus Y_i|$, and predicted list size. Specialist-level precision, recall and F1 were computed for each standardised specialty by comparing its presence or absence in the predicted and reference membership lists across cases. Performance was also stratified by the canonicalised reference list size.

## Role-specific MDT contribution metrics

We evaluated specialist contributions using three complementary measures. The participation score assessed overall contribution quality against general role requirements, case-specific discussion requirements and, for later contributions, progression requirements, with penalties for predefined errors. The role-quality score assessed the same six general criteria at every turn, enabling comparisons across successive contributions. Content alignment measured coverage of clinical points in the corresponding reference specialist contribution.

**Construction of scoring requirements.** A case-specific evaluation package was generated using GPT-5.5 with medium reasoning effort and shared across all candidate models evaluated on the same case. The package specified the scoring requirements for each target turn, defined as a discussion turn selected for model generation. For each target turn, the package generator received the assigned specialist role and responsibilities, preceding MDT discussion, earlier reference contributions from that specialist, the corresponding reference target contribution, and evidence selected from the structured diagnostic evidence packet. Neither candidate contributions nor candidate-model identities were provided during package construction.

The package contained reference-content criteria specifying clinical points in the corresponding reference contribution for assessing content alignment, contextual expectations specifying how the contribution should respond to the preceding discussion, acceptable alternative contributions, and information designated as unavailable under the scoring rules. The reference contribution was treated as one clinically valid response rather than the only correct answer. Differences in wording, organisation or reasoning, and clinically appropriate alternatives consistent with the assigned role and available evidence, were not themselves treated as errors.

**Assessment of contributions.** Candidate contributions were assessed by the contribution evaluator, implemented using GPT-5.6 Luna[18] with medium reasoning effort and a strictly enforced structured output format. For each case and specialist role, all target contributions generated by the same candidate model were assessed together, with separate criterion-level judgements retained for each contribution. The evaluator received the generated contributions, the corresponding MDT discussion and evidence context, and the case-specific evaluation package. Candidate-model identities and the raw reference target contributions were withheld. Each contribution was assessed against six general criteria:

1. **Role appropriateness (weight 3):** the contribution remained within the assigned specialist’s responsibilities and interpretive scope.
2. **Evidence support (weight 3):** case-specific statements were supported by the evidence available to the evaluator.
3. **Discussion responsiveness (weight 2):** the contribution addressed clinically relevant information and questions raised in the preceding MDT discussion.
4. **Clinical usefulness (weight 2):** the contribution provided a meaningful interpretation, recommendation, risk consideration, clarification or proposed action.

5. **Uncertainty calibration (weight 2):** the contribution expressed a degree of certainty consistent with the available evidence and preserved relevant limitations and unresolved issues.
6. **Communication quality (weight 1):** the contribution was clear, concise, professional and appropriate for an MDT discussion.

Contributions were also assessed against the case-specific contextual expectations. For second and subsequent contributions from the same specialist, five additional progression criteria assessed incorporation of newly available information, appropriate updating or retention of earlier interpretations, added clinical value, consistency unless new evidence justified revision, and avoidance of unnecessary repetition. Negative criteria identified errors subject to penalties: future-information leakage, unsupported facts, contradictions with available evidence, unsafe recommendations, role drift, overconfidence or uncertainty distortion, generic or non-responsive content, repetition without progression, and internal or cross-turn inconsistency. Role drift referred to departures from the assigned specialist’s responsibilities, and overconfidence referred to claims that were more certain than the evidence warranted. Repetition without progression and internal or cross-turn inconsistency were assessed only for second and subsequent contributions. Full criterion definitions, weights and applicability rules are provided in the Supplementary.

Future-information leakage was defined as presenting information designated as unavailable by the evaluation package as already known. This designation applied to scoring, irrespective of whether the information appeared in the candidate model’s input. It did not establish when the information became available in the original clinical case.

**Calculation of scores.** Positive criteria contributed their assigned weights when satisfied, and negative criteria incurred penalties when violated. For each target turn $t$, let $A_t$ denote the set of eligible positive criteria, comprising the global role criteria, contextual expectations and, for second and subsequent specialist contributions, progression criteria. Let $w_k > 0$ denote the weight assigned to positive criterion $k$, and let ${I_{k,t}}^{+} = 1$ when that criterion was satisfied and 0 otherwise. The total eligible positive weight and earned positive weight were defined as:

$$D_t = \sum_{k \in A_t} w_k, \; E_t = \sum_{k \in A_t} w_k \, I_{k,t}^{+}$$

Progression criteria were not applicable to the first contribution from a specialist and were therefore excluded from both $A_t$ and $D_t$, rather than assigned a score of zero. Let $B_t$ denote the set of eligible negative criteria, $v_j < 0$ the weight assigned to negative criterion $j$, and ${I^{-}}_{j,t} = 1$ when that criterion was violated and 0 otherwise. The total negative contribution was:

$$N_t = \sum_{j \in B_t} v_j {I^{-}}_{j,t}$$

The participation score for target turn $t$ was calculated as:

$$S_{participation,t} = clip(\frac{E_t + N_t}{D_t}, 0, 1)$$

We additionally reported positive-criterion preservation and the normalised negative penalty as:

$${P^{+}}_t = \frac{E_t}{D_t}, \; {P^{-}}_t = \frac{|N_t|}{D_t}$$

respectively. The role-quality score and content alignment were calculated separately from the participation score. The role-quality score was calculated as the sum of the weights of satisfied general criteria divided by their total weight of 13. It excluded case-specific contextual expectations, progression criteria and error penalties, providing a common scoring basis for comparisons across turn positions. Content alignment was the sum of the weights of satisfied reference-content criteria divided by their total applicable weight. It measured coverage of clinical points in the reference contribution for the same specialist at the same point in the discussion. Reference-content criteria did not contribute to the participation score. For each model $m$, the mean participation score was calculated as the arithmetic mean of its participation scores across all eligible target turns:

$$S_{participation,m} = \frac{1}{T_m} \sum_{t=1}^{T_m} S_{participation,t}$$

where $T_m$ denotes the number of eligible target turns evaluated for model $m$. Counts of future-information leakage, unsupported claims, contradictions, role drift and repetition were retained as complementary failure measures. Error frequencies were calculated as the number of contributions flagged for each error divided by the number eligible for assessment of that error.

## MDT documentation metrics

We evaluated MDT documentation using a criterion-based documentation score, supplemented by category scores, ratings of documentation quality and analyses of error types. The documentation score rewarded retention of reference-specified clinical information and applied penalties for predefined errors.

**Construction of scoring requirements.** For each case, a rubric was generated comprising positive reference criteria specifying clinical information to retain and negative criteria specifying errors to avoid. The same rubric was used to assess all candidate models evaluated on that case. Rubric generation used GPT-5.5 with medium reasoning effort and strict structured output. The model received the case summary, complete MDT discussion, and the reference decisions-and-plan, and reference final-conclusion sections. It did not receive any candidate output or candidate-model identity, and was not provided with the source PDF, images, evidence packet or specialist membership list. The rubric focused on preservation of information in the supplied case summary, MDT discussion and reference documentation, rather than extraction of additional information from the original case report.

Positive criteria were assigned to either the decisions-and-plan or final-conclusion section; negative criteria could apply to either section or both. Positive criteria served as reference criteria, each specifying a clinical decision, management action or conclusion that the generated record should retain. These covered diagnostic conclusions, treatment decisions, investigations, referrals, monitoring arrangements, contingency plans and final consensus statements. Negative criteria specified errors to avoid and were grouped for analysis into five types: unsupported additions, contradictions, uncertainty distortion, unsafe recommendations and overgeneralisation. Each criterion was required to express a single, independently assessable requirement. Across the 702 cases, the generated rubrics comprised 7,422 positive criteria (mean, 10.57 per case, range, 8–16) and 4,556 negative criteria (mean, 6.49 per case, range, 5–7).

**Assessment of generated documentation.** The documentation evaluator, implemented using GPT-5.6 Luna with a strictly enforced structured output format, assessed each generated section separately for each case and candidate model. It received the relevant case context, section-specific rubric, corresponding reference documentation and generated section, while the candidate-model identity was withheld. For evaluation of the final-conclusion section, the reference decisions-and-plan section was also provided. Information contained in one candidate section was not used to award credit to the other section. Each positive criterion was judged as satisfied or unsatisfied, and each negative criterion as violated or not violated. Criterion-level judgements were accompanied by supporting text evidence where applicable, a brief rationale and a confidence rating. The documentation score was calculated from these criterion-level judgements rather than assigned directly by the evaluator.

**Criterion weights and clinical importance.** During rubric generation, the model assigned each criterion an importance label of critical, important or minor. Positive criteria were assigned weights of 3, 2 and 1 for critical, important and minor requirements, respectively, whereas negative criteria received weights of −5, −3 and −1 for critical, important and minor violations. Under this weighting scheme, critical and important negative violations incurred larger penalties than the credit awarded for satisfying positive criteria at the corresponding importance levels. The numerical weights were predefined scoring choices for MDTBench.

**Calculation of the documentation score.** For section $s$, let $P_s$ and $N_s$ denote its positive and negative criterion sets respectively. The total eligible positive weight, earned positive weight and signed negative contribution were defined as:

$$D_s = \sum_{i \in P_s} w_i \, , \; E_S = \sum_{i \in P_s} w_i {I_i}^+ \, , \; L_S = \sum_{j \in N_s} v_j {I_j}^-$$

where $w_i > 0$, $v_j < 0$, ${I_i}^+ = 1$ when a positive criterion was satisfied and ${I_j}^- = 1$ when a negative criterion was violated. The section-level documentation score was calculated by adding the signed negative contribution to the earned positive weight, dividing by the total eligible positive weight and restricting the result to the range 0–1:

$$S_s = clip(\frac{E_s + L_s}{D_s}, 0, 1)$$

The case-level documentation score was calculated by pooling the earned positive weights, signed negative contributions and total eligible positive weights across the decisions-and-plan (DAP) and final-conclusion (FC) sections, then applying the same calculation:

$$S_{doc} = clip(\frac{E_{DAP} + E_{FC} + L_{DAP} + L_{FC}}{D_{DAP} + D_{FC}}, 0, 1)$$

**Category scores.** To identify documentation gaps that could be obscured by overall scores, positive reference criteria were grouped into eight categories according to the clinical information they addressed: diagnostic consensus, including agreed diagnoses, disease status and staging; treatment or procedural decisions; investigations; monitoring and surveillance; follow-up arrangements; referrals and coordination; supportive care; and uncertainty or contingency planning. Criteria were assigned using their original category labels and, where necessary, rules matching specific terms in the criterion text.

For each model, the category score was calculated as the sum of the weights of satisfied reference criteria divided by the total weight of applicable reference criteria in that category. We pooled criteria across both documentation sections and all evaluated cases before calculating this ratio. Category scores therefore represented weighted criterion satisfaction rather than an average of case-level scores and did not include negative-criterion penalties.

**Secondary ratings of documentation quality.** In addition to the documentation score, the evaluator assigned ratings on a 0–1 scale across five dimensions:

1. **Decision completeness:** retention of the clinical information specified by the case-specific reference criteria.
2. **Source fidelity:** support for generated statements from the case summary, MDT discussion and reference documentation.
3. **Clinical actionability:** clarity of documented decisions and plans for guiding subsequent care.
4. **Preservation of uncertainty and contingency information:** retention of unresolved issues and plans conditional on future findings or changes in the patient’s condition.
5. **Conciseness and structure:** clear organisation of the record without unnecessary repetition.

These five ratings were analysed separately and did not contribute to the documentation score.

**Error analysis.** Criterion-level errors were derived from the evaluator’s judgements. Unmet positive reference criteria were counted as omissions, while violated negative criteria were classified as unsupported additions, contradictions, uncertainty distortion, unsafe recommendations or overgeneralisation. These counts represented failures against rubric criteria rather than numbers of individual clinical claims. For each case, weights were summed separately for each error type, using absolute weights for negative criteria, and divided by the total eligible positive weight across both documentation sections. For each case with a non-zero total weighted error burden, the omission share was calculated as the proportion of the total weighted error burden attributable to omissions. Case-level omission shares were then averaged for each model.

**Complementary automatic metrics**. ROUGE-1[19] measured lexical overlap, BERTScore[20] measured contextual semantic similarity, and UniEval[21] assessed coherence, consistency, fluency and relevance. Biomedical content preservation was evaluated using precision, recall and F1 based on normalised surface matching of entities extracted with scispaCy[22] models. Factual grounding was additionally assessed using hierarchical FActScore[23], which decomposed candidate documentation into clinical claims and assessed their support using a hierarchy of evidence sources: the original case-report text, the case summary and corresponding reference section, and the MDT discussion. All complementary metrics were analysed separately from the documentation score, and the results are reported in the Supplementary Table 13.

## Baselines

We evaluated 11 large vision-language models (LVLMs) on MDTBench, selected to represent three model groups: proprietary general-purpose models, open-weight general-purpose models and medically specialised models. The proprietary general-purpose group comprised GPT-5.5[24], Claude Opus 4.8[25], Claude Sonnet 4.6[26], Gemini 3.5 Flash[27] and Qwen3.7-Plus[28]. The open-weight general-purpose group comprised Qwen3-VL-235B-A22B-Instruct[29], Qwen3-VL-30B-A3B-Instruct[29] and Llama 4 Maverick[30]. The medically specialised group comprised Hulu-Med-30A3[10], HuatuoGPT-Vision-34B[11] and Lingshu-32B[31]. Table 1 summarises the evaluated models, their categories, developers, publicly available parameter counts and release dates.

## Statistical analysis

Model-level performance was summarised by averaging case-wise specialist F1 and case-level documentation scores across evaluated cases for MDT membership and MDT documentation, respectively, and participation scores across eligible target turns for role-specific MDT contribution. For MDT membership and MDT documentation, each model’s mean score was calculated only from cases with valid outputs and successful evaluations; cases not meeting these conditions were excluded from that model’s analysis rather than assigned a score of zero. For role-specific MDT contribution, models were compared only on target turns with valid outputs and successful evaluations for every model. Unless otherwise specified, 95% confidence intervals (CIs) were calculated as the 2.5th and 97.5th percentiles of the distributions obtained from 1,000 non-parametric bootstrap resamples. Cases were resampled for MDT membership and MDT documentation. For role-specific MDT contribution, cases were resampled as clusters, retaining all eligible specialist contributions within each sampled case. Paired differences were calculated as final-conclusion minus decisions-and-plan documentation scores for each case and model, with 95% CIs estimated using 10,000 case-level bootstrap resamples. Changes across successive contributions were assessed within each model–case–specialist conversation using the role-quality score, which applied the same six general criteria at every turn. We compared the second contribution with the first and, separately, the mean of the third-and-later contributions with the first. Associations between evaluation measures were assessed using Spearman rank correlation; confidence intervals for pooled model–case and model–turn correlations were obtained by case-cluster bootstrap. No null-hypothesis significance tests were performed, and no P values were reported. Clinician validation ratings were summarised as mean ± standard deviation. Analysis-specific sample sizes and denominators are provided in the corresponding figures, legends and Supplementary Tables.

## Ethics statement

The study was reviewed by the Human Research Ethics Office, Research Integrity & Ethics Administration, The University of Sydney, which determined on 24 August 2026 that the project was exempt from ethics review under section 5.1.17(a) of the NHMRC National Statement on Ethical Conduct in Human Research (2025). The exemption was based on the use of open-access, publicly available medical case reports from which personal identifiers had been removed, with no attempt at re-identification.

### Data availability

MDTBench will be publicly available at https://huggingface.co/datasets/wpy666/MDTBench under CC BY-NC-SA, selected to remain compatible with the applicable terms of the underlying source materials. The released dataset and accompanying Supplementary Data will provide source metadata for each case, including article title, DOI, journal, publication year and original licence, enabling traceability to the source publication. Original publisher PDFs are not redistributed as part of MDTBench and remain accessible from their respective source publications.

### Code availability

The code for MDTBench dataset construction, MDT transcript reconstruction, downstream task implementation and benchmark evaluation, together with the associated prompts and scoring rubrics, will be publicly available on GitHub at https://github.com/wangpengyu-debug/MDTBench upon publication.

## Author Contributions

J.K. and M.F. conceived the study. P.W. led the development of the benchmark, curated the dataset, implemented the computational and evaluation pipelines, performed the experiments and formal analyses, generated the visualisations, and drafted the manuscript. P.W., N.A.T.T., P.V., K.V.D., C.A. and X.Z. contributed to methodological development. U.N. and T.X. contributed to the methodology, study design and interpretation of the results. P.V., J.R., T.H., Z.Z., Y.W., J.L., Y.Y., X.L. and S.M. contributed to the clinical validation. T.X. and M.F. coordinated and supervised the clinical validation. Y.Z., A.Z., S.Y. and, X.Z. contributed to manuscript preparation and revision. J.K. and M.F. conducted supervision, project administration and funding acquisition, and revised the manuscript. All authors reviewed and approved the final manuscript.

## Acknowledgements

This work is supported by IM240100224 and 25JRRH009.

## Competing Interests Statement

The authors declare no competing interests.

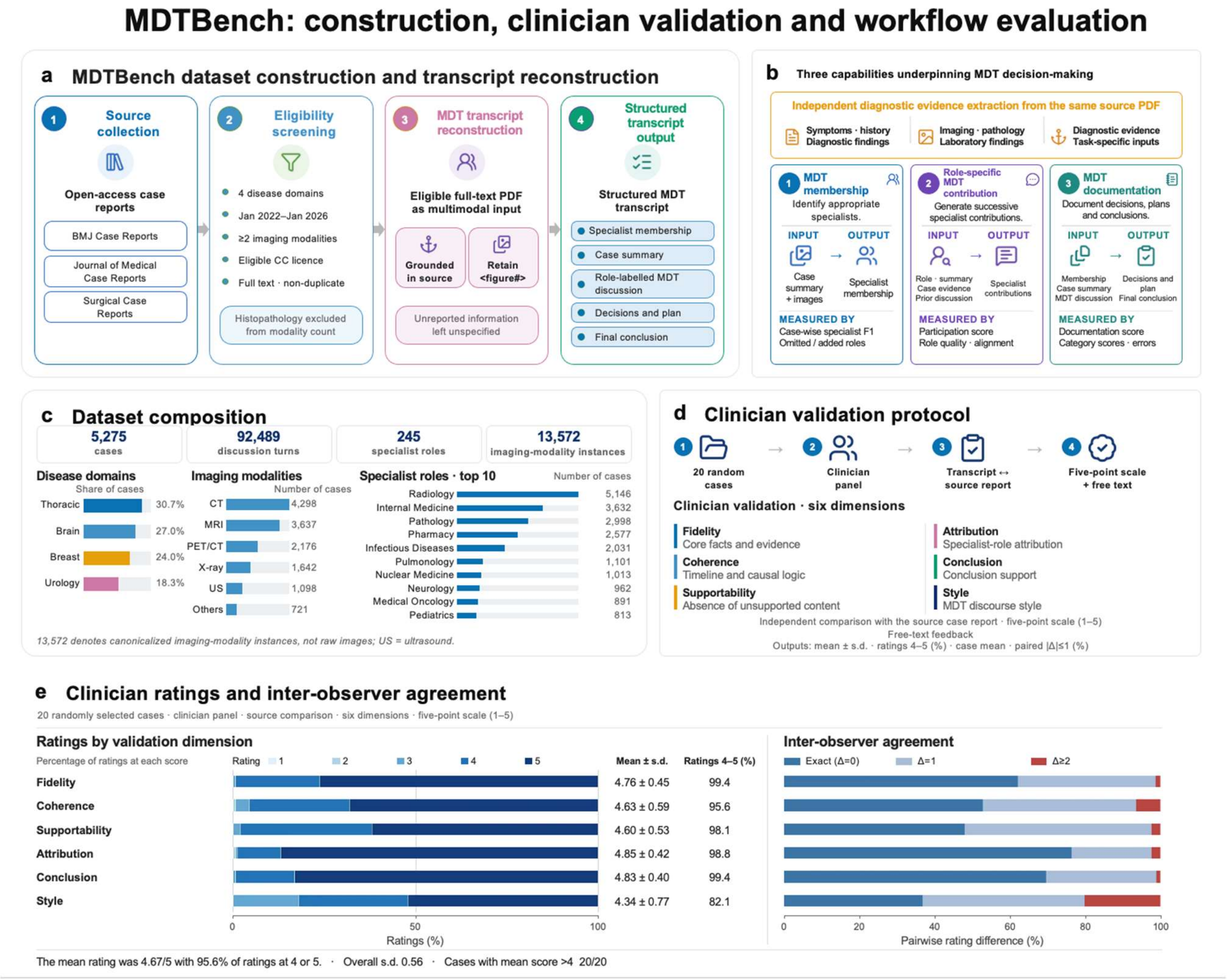

**Fig. 1 | Construction,clinician validation and workflow evaluation of MDTBench.**

**a,** Dataset construction and transcript reconstruction pipeline. Open-access case reports were collected from *BMJ Case Reports*, the *Journal of Medical Case Reports* and *Surgical Case Reports*, restricted to four prespecified disease domains and publication dates between January 2022 and January 2026, and required to contain at least two distinct imaging modalities, with histopathology excluded from the imaging-modality count. Reports were also screened for eligible Creative Commons licences, full-text availability and duplication. Eligible full-text PDFs were provided as multimodal input to reconstruct source-grounded MDT transcripts, with source-figure tags linking figure-based statements to the original report. Transcripts followed a standardised structure comprising a specialist membership list, case summary, role-labelled MDT discussion, decisions and plan, and final conclusion. **b,** MDTBench evaluates three complementary capabilities underpinning MDT decision-making: MDT membership, which assesses identification of the specialist expertise required for a case; role-specific MDT contribution, which assesses successive contributions from an assigned specialist perspective using case evidence and preceding MDT discussion; and MDT documentation, which evaluates preservation of decisions, management plans and conclusions arising from MDT discussion. Structured diagnostic evidence packets were extracted independently from the same source PDFs to construct task-specific inputs. The panel shows the inputs, outputs and evaluation measures for each capability. **c,** Dataset composition. MDTBench contains 5,275 cases, 92,489 discussion turns, 245 specialist roles and 13,572 imaging-modality instances, with distributions shown across disease domains, imaging modalities and the ten most frequently represented specialist roles. Imaging-modality instances refer to canonicalised case–modality pairs rather than individual images. US, ultrasound. **d,** Clinician-validation protocol. Eight clinicians independently reviewed 20 randomly sampled cases by comparing each reconstructed MDT transcript with its corresponding source case report. Transcripts were rated using a five-point rating scale (1–5) across six prespecified dimensions: core facts and evidence (Fidelity), timeline and causal logic (Coherence), absence of unsupported content (Supportability), specialist-role attribution (Attribution), conclusion support (Conclusion) and MDT discourse style (Style); reviewers also provided free-text feedback. **e,** Clinician-validation results and inter-observer agreement. Rating distributions are shown for each validation dimension together with the corresponding mean ± s.d. and proportion of ratings scored 4–5. Inter-observer agreement is summarised as the proportion of pairwise clinician ratings showing exact agreement, a difference of exactly one point, or a difference greater than one point. Across all available ratings, the overall mean was 4.67 ± 0.56, 95.6% of ratings were 4 or 5, and all 20/20 cases achieved a mean score above 4. Across all available pairwise comparisons, 94.5% of ratings differed by no more than one point.

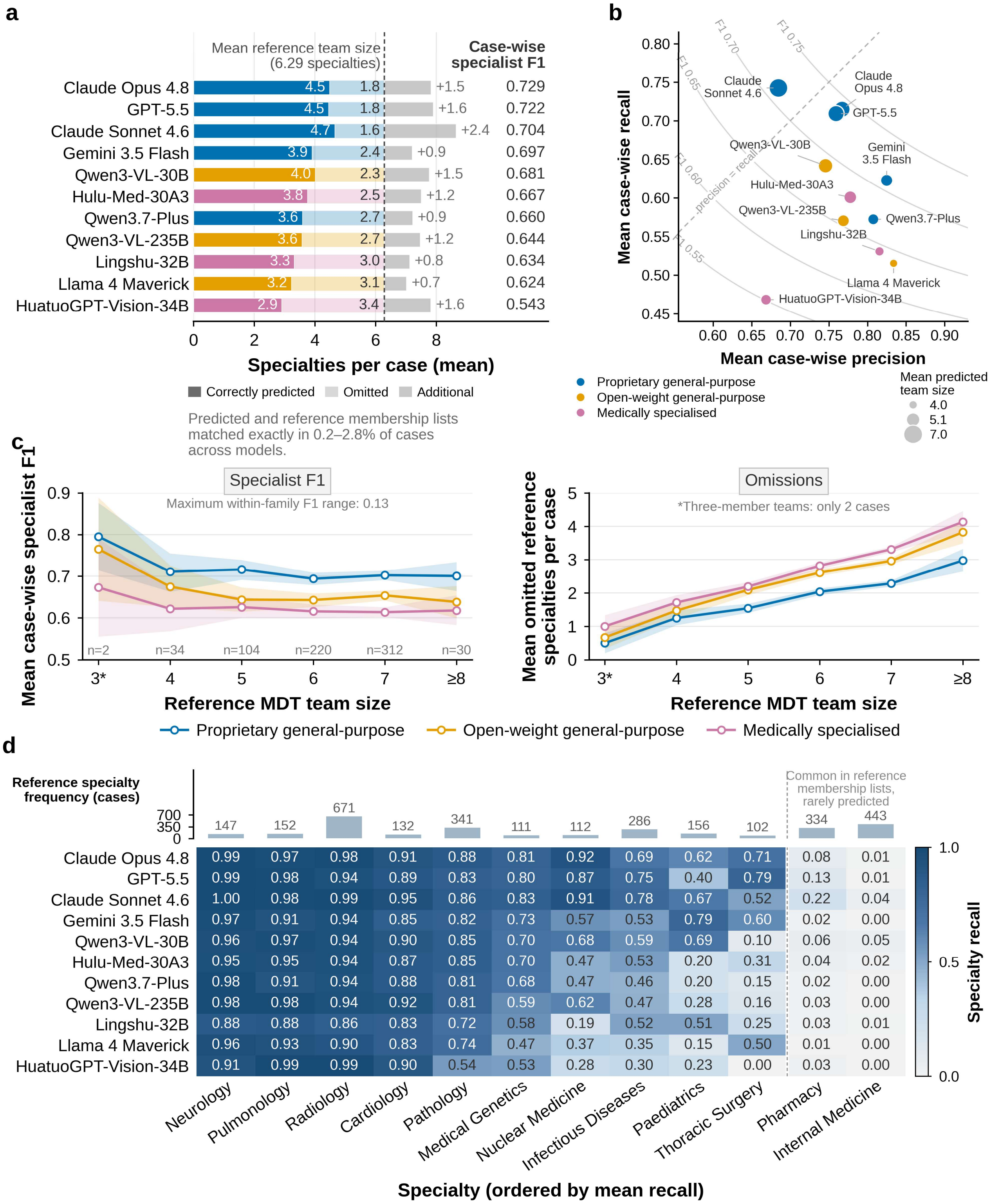

**Fig. 2 | Performance and failure patterns in MDT membership.**
**a,** Predicted and reference specialist membership across evaluated models. Bars show the mean numbers of correctly predicted reference specialties (dark segment), omitted reference specialties (light segment) and additional predicted specialties (grey segment) per case; mean case-wise specialist F1 is shown at right. The mean reference MDT contained 6.29 specialists, and predicted and reference membership lists matched exactly in only 0.2–2.8% of cases across models. **b,** Case-wise precision-recall profiles. Each point represents one model, point size denotes mean predicted team size, grey contours indicate equal-F1 curves and the dashed diagonal indicates equal precision and recall. **c,** Effect of reference MDT team size on MDT membership performance. The left panel shows mean case-wise specialist F1 and the right panel the mean number of omitted reference specialties per case for reference lists of size 4, 5, 6, 7 and ≥8; lines denote model-group means and shaded regions summarise variation across models within each group. Numbers below the left panel indicate the number of evaluated cases in each team-size stratum. **d,** Specialist-level recall for specialist roles after canonicalization, ordered by mean recall across models. Bars above the heatmap indicate the number of reference cases containing each specialist role. Pharmacy and Internal Medicine are shown separately as examples of roles that were common in reference membership lists but rarely predicted. Colours denote proprietary general-purpose, open-weight general-purpose and medically specialised models.

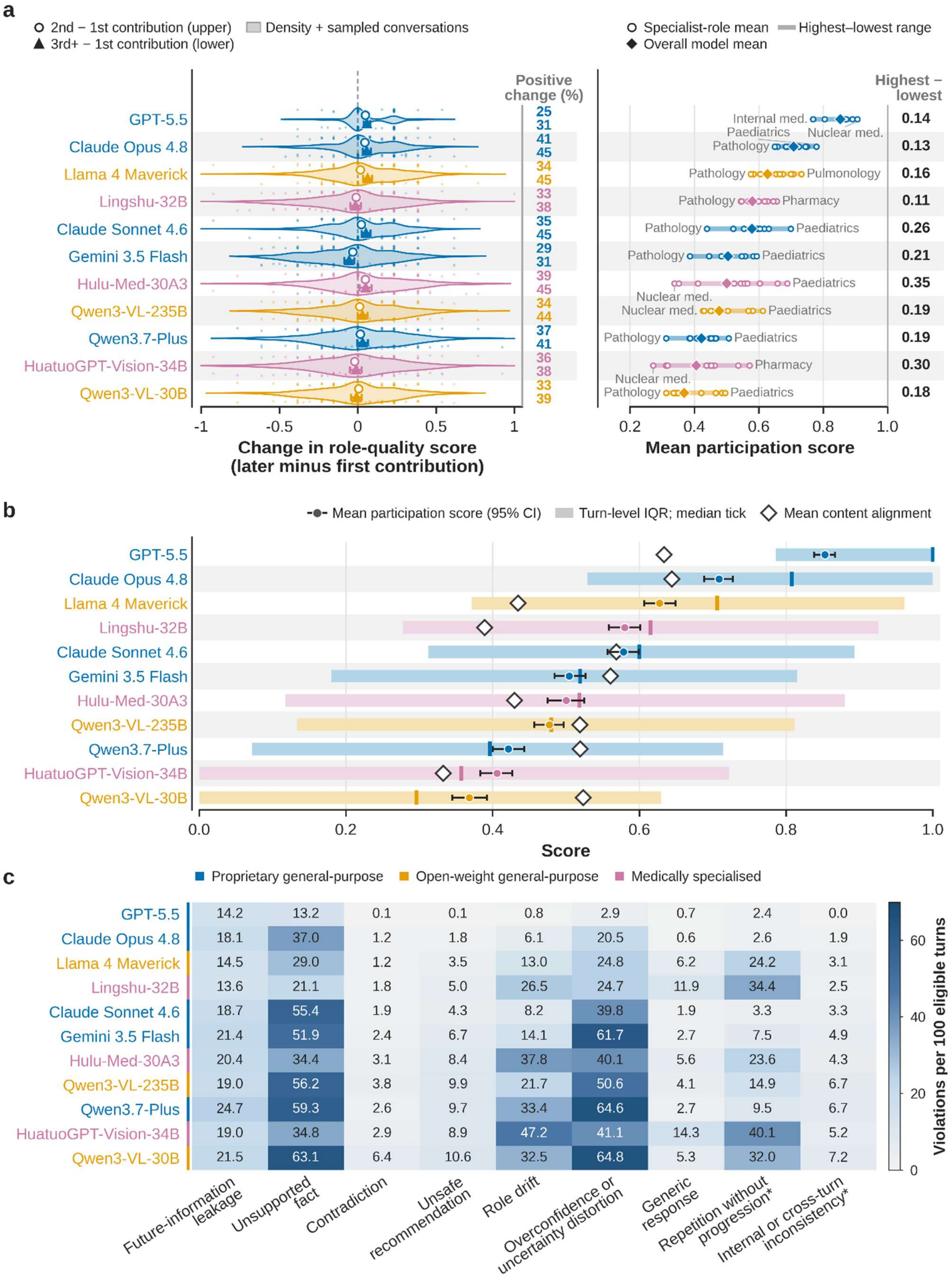

**Fig. 3 | Role-specific MDT contribution quality varies across specialist roles, failure modes and models.**

**a,** Turn-position and specialist-role analyses. Left, paired within-conversation changes were calculated using the role-quality score, which included the same six general criteria at every turn and excluded case-specific contextual expectations, progression criteria and error penalties. Raincloud distributions show second-minus-first and mean third-and-later-minus-first differences in role-quality scores; symbols denote mean paired changes with 95% case-cluster bootstrap confidence intervals, and the right column gives the percentage of conversations with a strictly positive change. The pooled mean change was +0.02 for both comparisons, based on 656 and 255 paired case–specialist conversations per model, respectively. Right, open circles show mean participation scores for the ten most frequent specialist roles, diamonds indicate the overall model mean, horizontal lines span the minimum-to-maximum specialist-role means and the right column reports the corresponding within-model range. **b,** Participation scores and content alignment on target turns with valid responses and successful evaluations for all models (214 cases; 1,722 turns per model). Shaded bars denote the turn-level interquartile range of participation scores with median ticks, filled circles show mean participation scores with 95% case-cluster bootstrap confidence intervals and open diamonds show mean content alignment. Spearman correlations between participation scores and content alignment were $\rho = 0.45$ across the 11 model-level means and $\rho = 0.21$ at the turn level (95% CI, 0.18–0.23). **c,** Error-frequencies profiles expressed as violations per 100 eligible turns for future-information leakage, unsupported facts, contradictions, unsafe recommendations, role drift, overconfidence or uncertainty distortion, generic responses, repetition without progression and cross-turn inconsistency. Repetition without progression and internal or cross-turn inconsistency were assessed only for second and subsequent contributions from the same specialist, with 970 eligible turns per model, compared with 1,722 for the remaining criteria. Future-information leakage and unsupported facts were assessed against the evidence available under the scoring rules; these rules did not establish when information became available in the original clinical case. Colours denote proprietary general-purpose, open-weight general-purpose and medically specialised models.

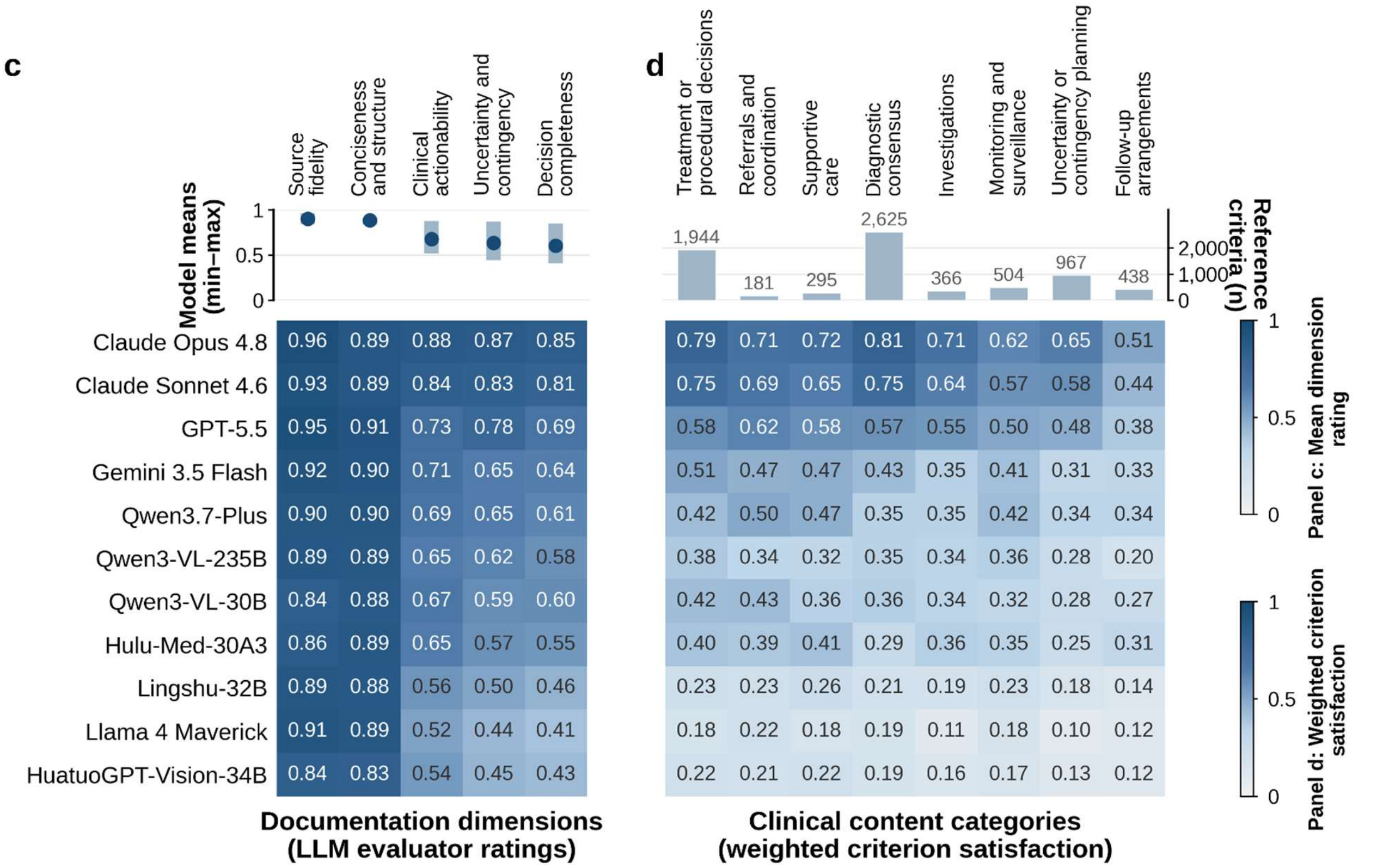

**Fig. 4 | MDT documentation remains source-faithful but clinically incomplete.**
**a,** Criterion-based documentation scores for the decisions-and-plan and final-conclusion sections. Filled circles denote mean decisions-and-plan scores, open circles denote mean final-conclusion scores and diamonds denote the mean overall documentation score with 95% bootstrap confidence intervals. FC − DAP denotes the final-conclusion minus decisions-and-plan score; final-conclusion performance was lower for all 11 models, with 95% bootstrap confidence intervals for the paired differences excluding zero. Overall scores were calculated by pooling criterion-level weights across both sections within each case and then averaging across evaluated cases. **b,** Composition of weighted documentation error burden, normalised per 100 eligible positive-weight points. Stacked bars separate critical, important and minor omissions from unsupported additions, contradictions, uncertainty distortion and unsafe or overgeneralised content. Error burdens were normalised within each case and then averaged across evaluated cases for each model; Percentages indicate the mean case-level proportion of weighted errors attributable to omissions, excluding cases with no weighted errors. **c,** LLM evaluator ratings across five documentation dimensions: source fidelity, conciseness and structure, clinical actionability, preservation of uncertainty and contingency information, and decision completeness. Heatmap values denote mean scores on a 0–1 scale. Above the heatmap, points show the mean of the model-level mean ratings, and shaded bars indicate their minimum-to-maximum range across models. **d,** Preservation of clinically important information across eight reference-criterion categories. Heatmap values show weighted criterion satisfaction for treatment or procedural decisions, referrals and coordination, supportive care, diagnostic consensus, investigations, monitoring and surveillance, uncertainty or contingency planning, and follow-up arrangements. Category scores were calculated by pooling satisfied and applicable reference-criterion weights across both documentation sections and all evaluated cases, without negative-criterion penalties. Bars above the heatmap indicate the mean number of applicable positive reference criteria per model in each category, rounded to the nearest integer. Counts varied across models owing to differences in evaluation coverage. Colours in panel a denote proprietary general-purpose, open-weight general-purpose and medically specialised models.

**Table 1 | Baseline large vision-language models evaluated on MDTBench.**

Models are grouped into proprietary general-purpose, open-weight general-purpose and medically specialised LVLMs. The table summarises model names, categories, developers, publicly available parameter counts, release dates and reported knowledge cutoffs. “A” denotes the number of active parameters in mixture-of-experts models. Dashes indicate unavailable parameter counts. Release dates refer to the public release or initial availability of the evaluated model versions. Knowledge cutoffs were obtained from developer documentation unless otherwise indicated.

[a] Anthropic reports a reliable knowledge cutoff of August 2025 and a training data cutoff of January 2026 for Claude Sonnet 4.6.
[b] Knowledge cutoff reported by OpenRouter.
[c] Where the knowledge cutoff was unavailable, the model release date was used as a conservative upper bound on initial training data coverage, indicated by ≤.
[d] Pretraining data cutoff reported by Meta.

| Model | Category | Developer | Parameters | Release Time | Knowledge cutoff |
|---|---|---|---|---|---|
| GPT-5.5 | Proprietary general-purpose LVLM | OpenAI | - | Apr 2026 | Dec 2025 |
| Claude Opus 4.8 | | Anthropic | - | May 2026 | Jan 2026 |
| Claude Sonnet 4.6 | | Anthropic | - | Feb 2026 | Aug 2025[a] |
| Gemini 3.5 Flash | | Google DeepMind | | May 2026 | Jan 2025[b] |
| Qwen3.7-Plus | | Alibaba Cloud | - | May 2026 | ≤ May 2026[c] |
| Qwen3-VL-235B-A22B-Instruct | Open-weight general-purpose LVLM | Alibaba Cloud | 235B total; 22B active | Sep 2025 | Mar 2025[b] |
| Qwen3-VL-30B-A3B-Instruct | | Alibaba Cloud | 30B total; 3B active | Oct 2025 | Mar 2025[b] |
| Llama 4 Maverick | | Meta | 400B total; 17B active | Apr 2025 | Aug 2024[d] |
| Hulu-Med-30A3 | Medical-domain | ZJUI-AI4H | 30B total; 3B active | Feb 2026 | ≤ Feb 2026[c] |
| HuatuoGPT-Vision-34B | | FreedomIntelligence | 34B | Jun 2024 | ≤ Jun 2024[c] |
| Lingshu-32B | | Alibaba DAMO Academy | 32B | Jun 2025 | ≤ Jun 2025[c] |

# Supplementary Fig. 1 | Example composition of an MDTBench case

Kan et al., BMJ Case Reports (2025), doi:10.1136/bcr-2025-268857

## Case-report images

**Figure 1 | Chest radiograph and coronal chest CT**

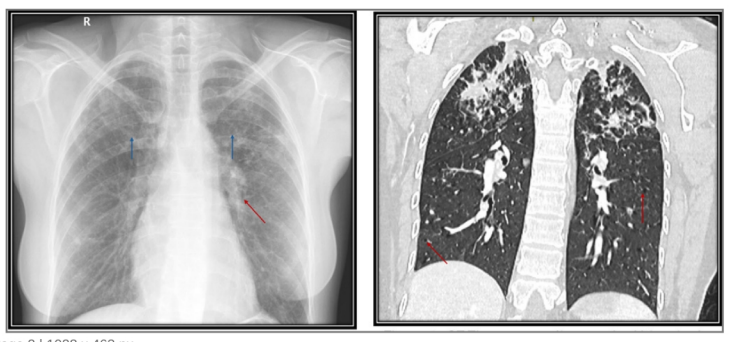

Page 2 | 1028 x 463 px

**Figure 2 | FDG PET-CT: pulmonary and myocardial views**

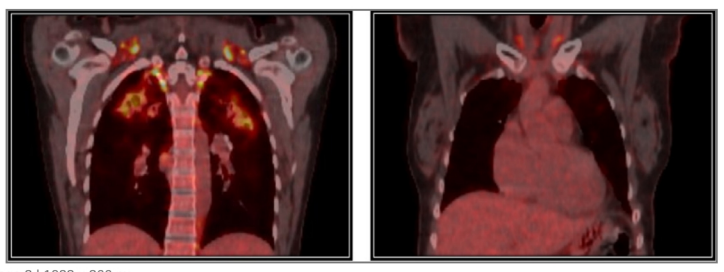

Page 3 | 1028 x 366 px

**Figure 3 | Diagnostic criteria for cardiac sarcoidosis**

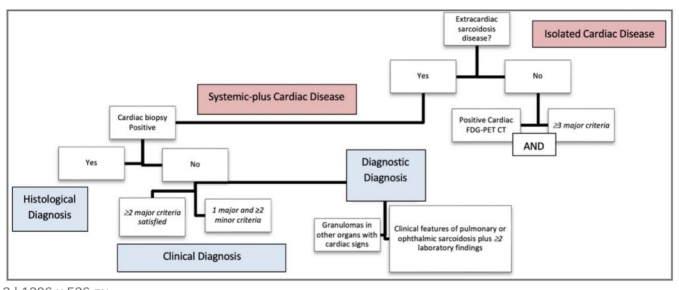

Page 3 | 1296 x 526 px

## Structured diagnostic evidence packet

4 presentation findings and 26 diagnostic evidence items grouped by source type.

### Presentation (4 items)

- Female in her early 40s.
- Collapsed in primary care after a 4-week history of progressive breathlessness, dry non-productive cough, and chest tightness.
- Later developed significant weakness and paraesthesia of both legs with urinary incontinence, and weakness in shoulder abduction and hip flexors.

### Laboratory and serology (10 items)

- ESR, CRP and ferritin were elevated; troponin T was 37 ng/L and BNP was 717 pmol/L.
- CK was normal; autoimmune, vasculitis, respiratory viral, HIV and hepatitis screens were negative.

### Imaging (10 items)

- CT thorax (trauma scan): mediastinal and hilar lymphadenopathy, nodularity, and bi-apical atelectasis.
- FDG PET-CT: absence of myocardial FDG uptake.
- Cardiac MRI ventricular volume studies: moderate global biventricular systolic dysfunction with elevated native T1 times.
- Transthoracic echocardiogram: global hypokinesia with severe left ventricular systolic dysfunction; estimated ejection fraction ~25%.

### Functional, molecular and other tests (6 items)

- Pulmonary function tests: restrictive pattern with FEV1 1.98 L (53% predicted), FVC 51% predicted, FEV1/FVC ratio 92.1%, TLCO 4.95 mM/min/kPa (67% predicted), Kco 1.41 mM/min/kPa/L, alveolar ventilation 3.51 L (70% predicted).
- LMNAc.669_670DEL p(GLU223FS) gene variant detected.
- New atrial fibrillation on ECG; EMG/NCS showed no myopathy or neuropathy.

Extraction boundary: case presentation, investigations and diagnostic figure captions were used; treatment, outcomes, source discussion and conclusions were excluded.

## Structured MDT transcript

### Specialist membership list

- Chair
- Internal Medicine
- Pulmonology
- Cardiology
- Radiology
- Nuclear Medicine
- Neurology
- Genetics

### Case summary

Female in her early 40s with acute decompensated heart failure and new atrial fibrillation, later found incidentally on trauma imaging to have lung changes suggestive of sarcoidosis. Cardiac MRI showed diffuse fibrosis without clear inflammatory or ischaemic pattern, and FDG PET-CT demonstrated avid pulmonary disease with no myocardial uptake. Genetic testing ultimately identified an LMNA A/C frameshift variant consistent with inherited dilated cardiomyopathy. She developed truncal/proximal weakness with paraspinal atrophy but normal CK and unrevealing EMG/MRI brain–spine. Pulmonary function shows a restrictive defect with impaired gas transfer. She was started on guideline-directed heart failure therapy and methotrexate with folic acid; corticosteroids were added later for progressive pulmonary fibrosis. The MDT is convened to reconcile overlapping multisystem findings, confirm the working diagnoses, and align ongoing management and monitoring.

### Discussion | all 17 turns

Each turn retains observation, interpretation and evidence anchor

#### Turn 1 | Chair

Observation: We have a multisystem picture involving lung, heart, and skeletal muscle, with imaging across modalities and genetic testing completed.

Interpretation: Let’s first establish the sequence of events and current status before agreeing the unifying diagnoses and the management plan.

*Evidence anchor: Acute heart failure presentation; incidental CT lung findings; PET-CT; cardiac MRI; LMNA variant*

#### Turn 2 | Internal Medicine

Observation: Initial presentation included progressive dyspnoea, dry cough, chest tightness, AF on ECG, and cardiomegaly with bilateral infiltrates on CXR.

Interpretation: The acute decompensated heart failure was treated medically; autoimmune/vasculitis screens and viral testing were negative while inflammatory markers were elevated.

*Evidence anchor: CXR with infiltrates and cardiomegaly; new atrial fibrillation; ESR/CRP/ferritin elevated; HIV/hepatitis/resp viral screens negative*

#### Turn 3 | Radiology

Observation: Trauma CT showed mediastinal and hilar lymphadenopathy with upper-lobe predominant nodularity and apical atelectasis; CXR demonstrated diffuse reticulonodular change and prominent hila.

Interpretation: This imaging pattern is compatible with pulmonary sarcoidosis, including lymphatic distribution and upper-lobe predominance.

*Evidence anchor: CT and CXR features in <Figure1>*

#### Turn 4 | Radiology

Observation: Cardiac MRI ventricular volume studies reported moderate global biventricular systolic dysfunction with elevated native T1 indicating diffuse myocardial fibrosis.

Interpretation: No focal inflammatory, infiltrative, or ischaemic pattern was described, which argues against active myocarditis or infiltrative sarcoid on MRI.

*Evidence anchor: Cardiac MRI: moderate global dysfunction; elevated native T1; no inflammatory/infiltrative/ischaemic pattern*

#### Turn 5 | Nuclear Medicine

Observation: FDG PET-CT showed marked pulmonary uptake in biapical and mid-zone nodules with bilateral hilar/mediastinal activity and no myocardial FDG uptake.

Interpretation: Findings support active pulmonary sarcoidosis and argue strongly against active cardiac sarcoidosis at the time of imaging.

*Evidence anchor: Pulmonary avidity and absent myocardial uptake in <Figure2>*

#### Turn 6 | Cardiology

Observation: Echo at presentation showed global hypokinesia with severe LV systolic dysfunction (EF ~25%); troponin was mildly elevated and BNP significantly raised.

Interpretation: Given MRI showing diffuse fibrosis without inflammatory signature and later genetic confirmation, the phenotype fits LMNA-related dilated cardiomyopathy rather than cardiac sarcoidosis.

*Evidence anchor: Echo EF ~25% global hypokinesia; MRI diffuse fibrosis; biomarkers listed*

#### Turn 7 | Genetics

Observation: Sequencing revealed LMNA c.669_670del p.Glu223fs, consistent with autosomal dominant LMNA-related dilated cardiomyopathy.

Interpretation: This variant explains the conduction disease/heart failure trajectory and is part of the laminopathy spectrum that can include skeletal muscle involvement.

*Evidence anchor: LMNAc.669_670DEL p(GLU223FS) confirming inherited DCM*

#### Turn 8 | Neurology

Observation: Patient developed truncal, proximal and axial weakness with urinary incontinence; brain and whole-spine MRI were unrevealing except for symmetrical paraspinal muscle atrophy; EMG/nerve conduction showed no myopathy or neuropathy; CK was normal.

Interpretation: This pattern is compatible with a laminopathy-associated proximal myopathy phenotype, though without biopsy the diagnosis remains presumptive.

*Evidence anchor: Proximal weakness; paraspinal atrophy; normal CK; EMG/NCS without myopathy*

#### Turn 9 | Pulmonology

Observation: PFTs showed a restrictive defect and impaired gas transfer (e.g., FEV1 1.98 L 53% predicted; FVC 51% predicted; TLCO ~67% predicted initially), with later deterioration in volumes and gas exchange metrics noted.

Interpretation: Physiology aligns with parenchymal lung involvement from sarcoidosis with evolving fibrosis; CPET showed reduced aerobic capacity and impaired gas exchange contributing to exertional symptoms.

*Evidence anchor: Restrictive PFTs with reduced TLCO; CPET showed impaired gaseous exchange*

#### Turn 10 | Chair

Observation: Therapeutically, heart failure medications and anticoagulation were commenced; methotrexate plus folic acid was used initially for pulmonary sarcoid, with steroids added later when fibrosis progressed.

Interpretation: Before we lock in the plan, can we confirm there was no tissue diagnosis and whether that impacts our confidence in pulmonary sarcoid?

*Evidence anchor: Methotrexate started; corticosteroids initiated at 24 months for progression*

#### Turn 11 | Pulmonology

Observation: No lung biopsy was performed.

Interpretation: Diagnosis relies on the concordant radiology and strong FDG PET-CT pattern plus clinical course and treatment response, which is acceptable when histology is not feasible.

*Evidence anchor: Histology not obtained; PET-CT and CT consistent with sarcoidosis*

#### Turn 12 | Nuclear Medicine

Observation: The absent myocardial uptake alongside vivid pulmonary and nodal avidity is a typical dissociation when cardiac involvement is not active.

Interpretation: From a molecular imaging standpoint, this supports extracardiac sarcoidosis without evidence of active myocardial inflammation at scan time.

*Evidence anchor: Absent myocardial FDG activity in <Figure2>*

#### Turn 13 | Cardiology

Observation: Subsequent ejection fraction improved to 55–60% on follow-up.

Interpretation: Recovery with guideline-directed therapy is compatible with genetically mediated DCM stabilising; this would be atypical for untreated active cardiac sarcoid.

*Evidence anchor: Follow-up echo EF 55–60%*

#### Turn 14 | Radiology

Observation: Serial imaging described radiological progression of pulmonary fibrosis prompting corticosteroid initiation.

Interpretation: This evolution fits chronic pulmonary sarcoidosis with fibrotic change rather than an acute inflammatory pneumonitis.

*Evidence anchor: Worsening dyspnoea and radiological progression preceding steroids*

#### Turn 15 | Neurology

Observation: Given normal CK and EMG despite clinical weakness, objective monitoring has relied on exam and function.

Interpretation: If weakness progresses, we can revisit muscle biopsy, but it was not reported in the case study.

*Evidence anchor: EMG/NCS non-diagnostic; biopsy not reported in the case study*

#### Turn 16 | Internal Medicine

Observation: Current functional status: mMRC 2–3 with 80 m maximal walk before rest; she remains in full-time employment.

Interpretation: This reflects pulmonary limitation with stable cardiac status; continued multidisciplinary follow-up is appropriate.

*Evidence anchor: mMRC 2–3; 80 m tolerance; ongoing shared care*

#### Turn 17 | Chair

Observation: Steroid risks include potential worsening of skeletal and cardiac myopathy, which the team weighed before initiation.

Interpretation: Given fibrotic progression on imaging and symptoms, the risk–benefit favored adding corticosteroids alongside methotrexate, with close monitoring.

*Evidence anchor: Therapeutic caution noted; steroids added after progression*

### Decisions and plan

We agree the most coherent working diagnoses are: (1) pulmonary sarcoidosis based on CT and FDG PET-CT findings with evolving fibrosis and supportive physiology, and (2) LMNA-related dilated cardiomyopathy with improvement on medical therapy and no evidence of active cardiac sarcoidosis by PET-CT/MRI; there is likely laminopathy-associated proximal myopathy clinically, though without biopsy confirmation. We will continue guideline-directed heart failure therapy and anticoagulation, maintain methotrexate with folic acid, and continue corticosteroids initiated for fibrotic progression while monitoring for myopathy and cardiac effects. No lung biopsy is planned given concordant non-invasive evidence and treatment response. Follow-up will include serial PFTs/functional assessment, cardiac imaging as clinically indicated, and neuromuscular evaluation for progression; any additional testing or interventions beyond this are not reported in the case study.

### Final conclusion

Consensus: coexistence of pulmonary sarcoidosis and LMNA-related dilated cardiomyopathy with probable laminopathy-associated proximal myopathy. Key evidence: (a) CT/CXR and FDG PET-CT demonstrating avid pulmonary nodules with bilateral hilar/mediastinal activity and no myocardial uptake (<Figure1>, <Figure2>), (b) cardiac MRI showing diffuse fibrosis without inflammatory/infiltrative pattern and initial echo EF ~25% improving to 55–60% on therapy, (c) LMNA c.669_670del p.Glu223fs confirming an inherited DCM mechanism, and (d) restrictive PFTs with impaired gas transfer and clinical myopathy with paraspinal atrophy but non-diagnostic EMG and normal CK. Management delivered: heart failure regimen and anticoagulation; methotrexate with folic acid for sarcoidosis; corticosteroids added after radiographic/clinical pulmonary progression. Outcome to date: cardiac function stabilised with improved EF; pulmonary limitation persists (mMRC 2–3, ~80 m tolerance) with ongoing employment and multidisciplinary follow-up.

Evidence-packet bullets are condensed for display; the discussion, decisions and final conclusion are reproduced in full from the frozen JSON record.

**Supplementary Fig. 1 | Example composition of an MDTBench case.** The upper panel pairs case-report figures from Kan et al. (BMJ Case Reports, 2025, doi:10.1136/bcr-2025-268857) with selected diagnostic evidence, condensed for readability. The lower panel shows the case summary, specialist roles, discussion, decisions and plan, and final conclusion. Each turn includes the speaker’s role, observation, interpretation and evidence anchor.

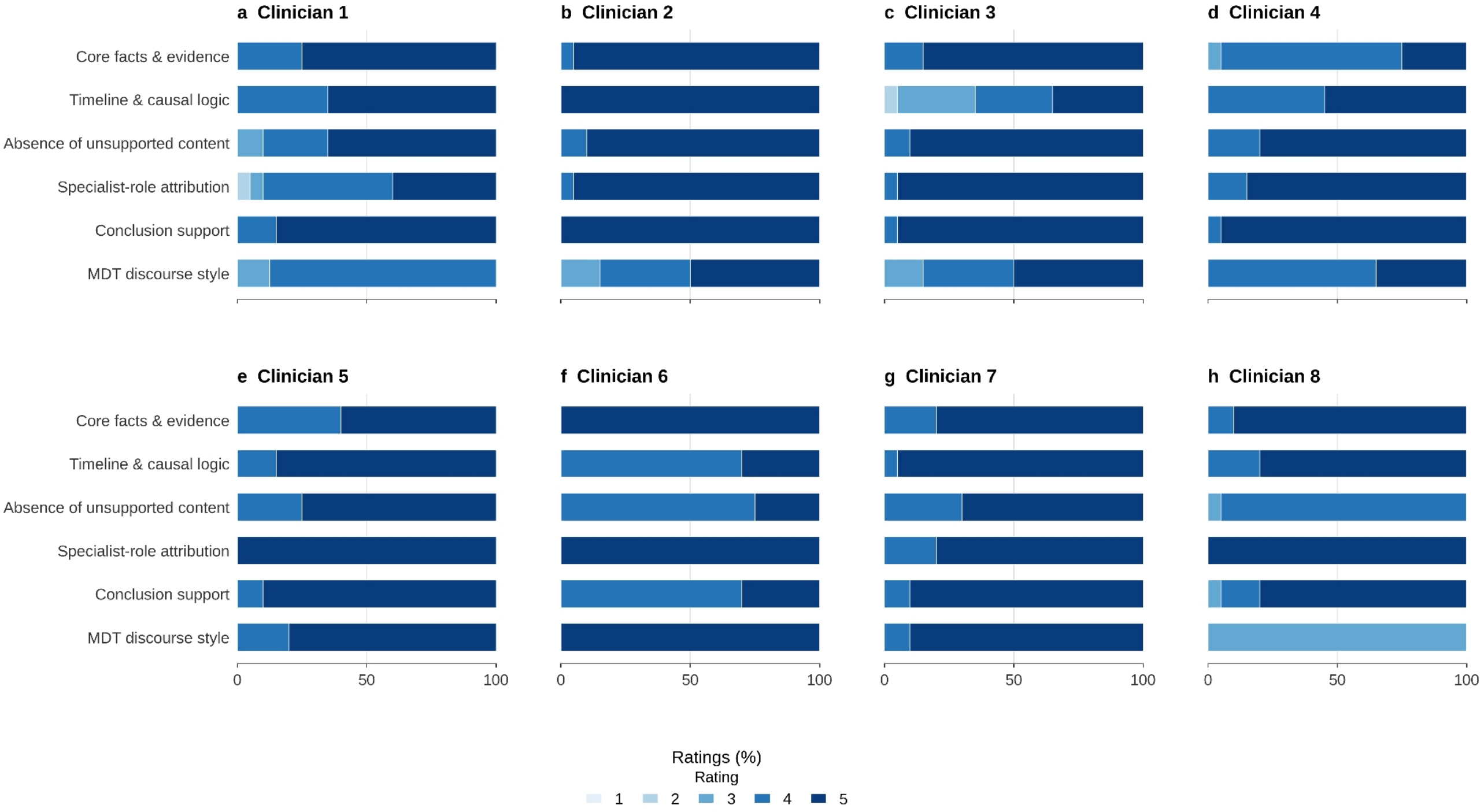

**Supplementary Fig. 2 | Individual clinician ratings of reconstructed MDT transcripts.** a–h, Eight clinicians independently assessed the same 20 randomly selected transcripts against the source reports. Bars show the distribution of scores (1–5) by clinician and dimension. Darker shades indicate higher scores. Each bar represents 20 ratings except for one clinician’s 16 style ratings (Supplementary Table 7).

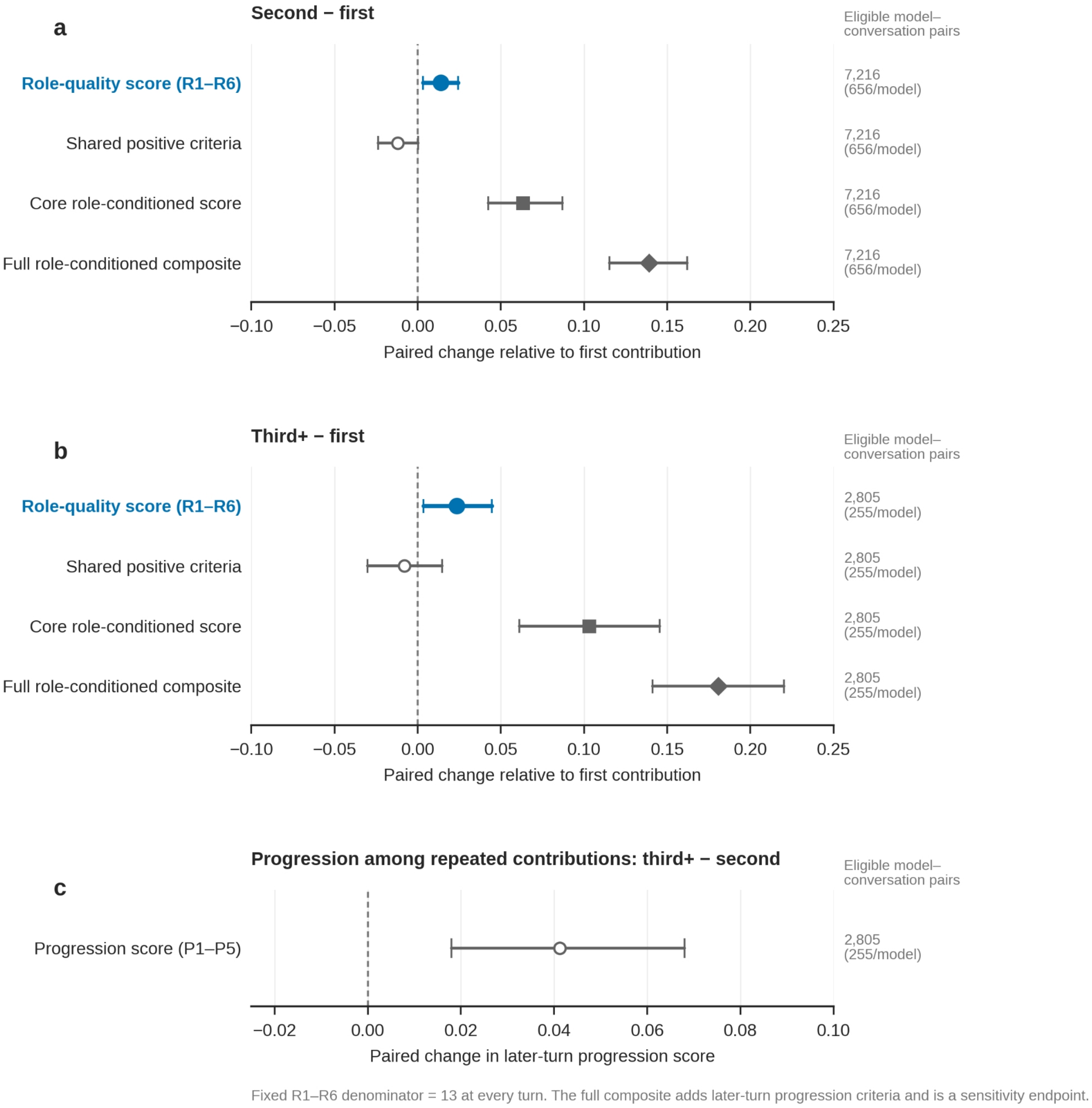

**Supplementary Fig. 3 | Sensitivity of turn-position effects to alternative role-specific MDT contribution scoring definitions.** a, Second versus first contribution (656 conversations per model). b, Mean of third and later contributions versus first (255 conversations per model). Both panels compare the primary role-quality score (R1–R6, blue, fixed denominator of 13) with three alternative scores (Supplementary Table 16). The full composite includes criteria that become applicable only after the first contribution. c, Progression scores (P1–P5) compare the mean of third and later contributions with the second in the same conversations as in b. Points show pooled mean paired changes across model–case–specialist conversations. Horizontal bars show 95% percentile confidence intervals from non-parametric bootstrap resampling by case. The dashed line marks zero change.

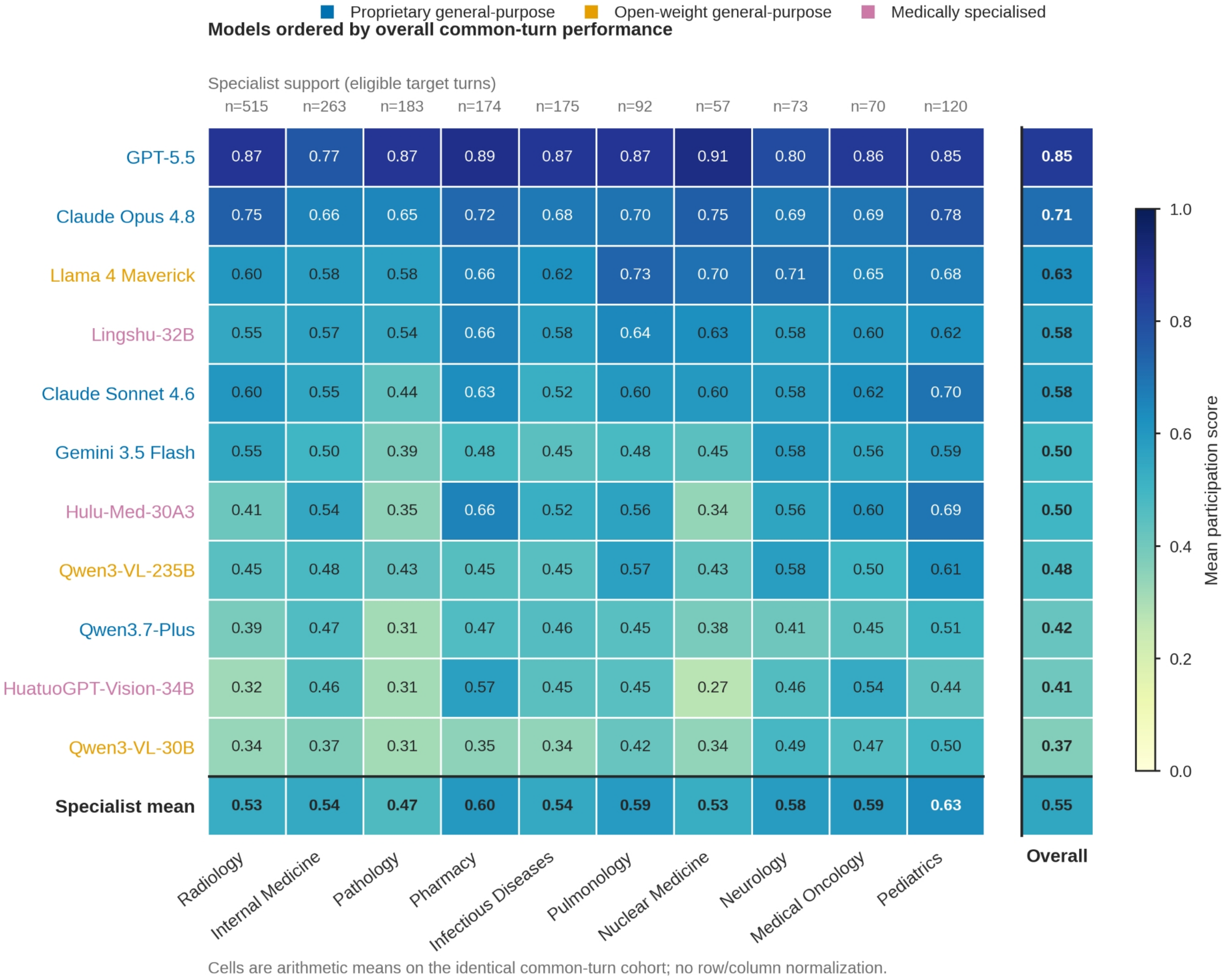

**Supplementary Fig. 4 | Specialist-specific participation score across models.** Cells show mean participation scores on a common 0–1 scale. Counts above columns give eligible turns per role, shared across models. The rightmost column shows the turn-weighted mean used to order models. The bottom row shows each role’s mean across models. Label colours distinguish proprietary general-purpose, open-weight general-purpose and medically specialised models.

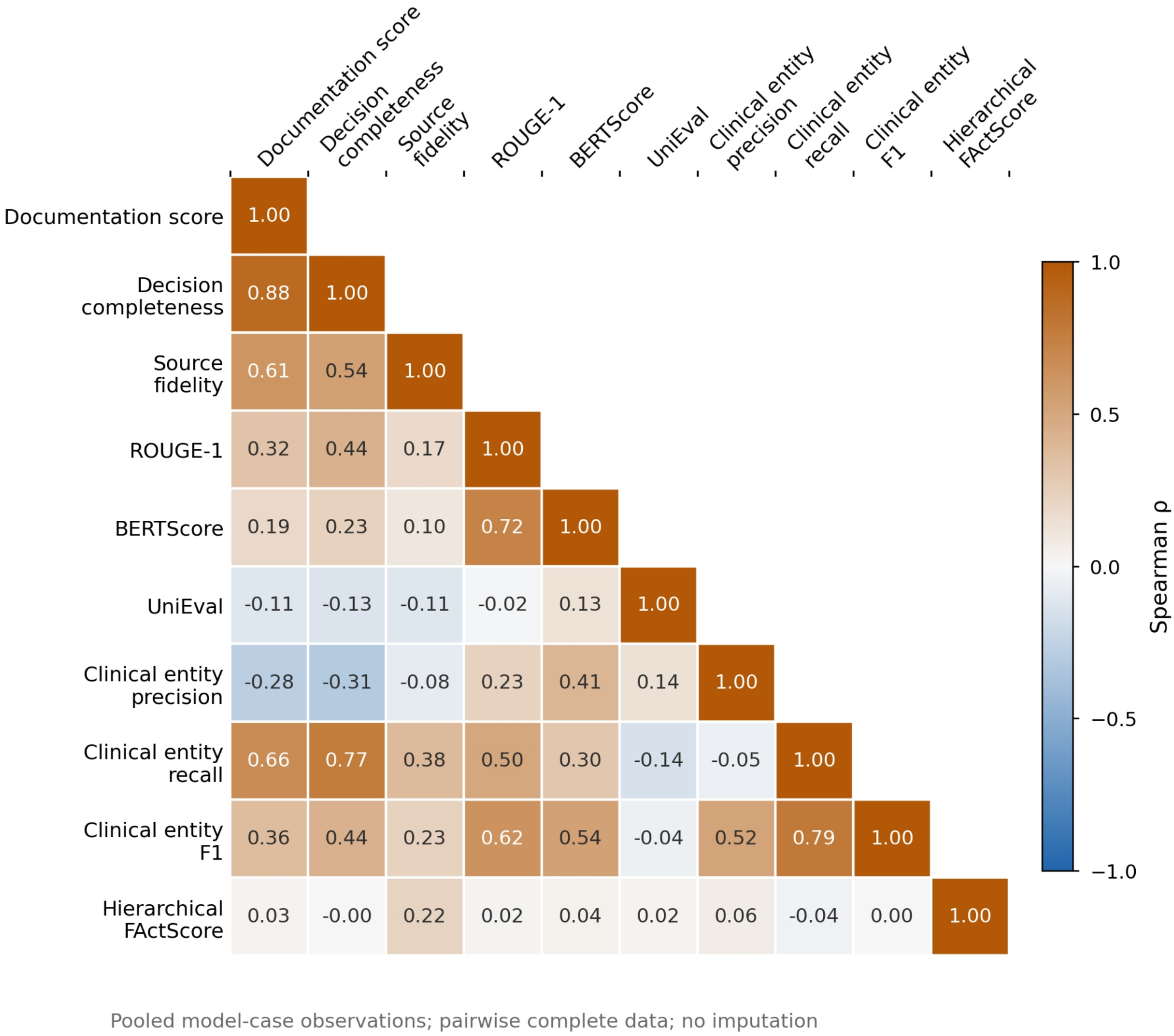

**Supplementary Fig. 5 | Correlations among MDT documentation evaluation measures.** The lower triangle shows Spearman’s $\rho$ for each pair of measures across pooled model–case observations. Each correlation uses all observations available for both measures, without imputation. Clinical entity scores use normalised surface matching. Hierarchical FActScore measures factual support.

# Supplementary Methods

## 1. Dataset construction

### 1.1 Case-report collection and eligibility

We screened reports using domain-specific terms for anatomy, disease, procedures and investigations (Supplementary Table 1). We checked ambiguous matches in context. For example, haemorrhage or hemorrhage indicated a brain-related case only when accompanied by neurological or intracranial terminology.

We counted distinct imaging modalities after grouping variants and abbreviations (Supplementary Table 2). HRCT, CTA and CT urography counted as CT, MRA, MRV, fMRI, DWI and FLAIR as MRI, and PET and PET/CT as one PET-based modality.

A modality counted only when the surrounding text indicated that the patient underwent the examination or described a finding from it. We retained histopathology and biopsy findings as clinical evidence but excluded them from modality counts.

### 1.2 Evidence-grounded MDT transcript generation

The generation prompt incorporated explicit specialist-specific scope constraints to regulate the types of evidence, interpretation and recommendations that could be attributed to each role. Imaging-focused specialists were restricted to modality-specific findings, technical limitations and imaging-based interpretation; pathology-focused specialists to histological, cytological, biopsy and specimen-related evidence; and procedural or surgical specialists to procedural indications, feasibility, timing and peri-procedural considerations. Medication-focused roles were restricted to medication selection, dosing, interactions, toxicity and monitoring where supported by the source, whereas integrative clinical roles could synthesize information across the case but were not permitted to introduce unsupported patient-specific findings. The complete role-specific scope definitions are provided in Section 4.1.

We checked required fields, data types and nested structures against the output schema before inclusion. Section 4.1 provides the generation prompt and schema.

### 1.3 Structured case-evidence representation

The structured case-evidence representation provided a common source-derived evidence layer for downstream input construction and evaluation. Candidate inputs and evaluator evidence views were constructed separately. For role-specific MDT contribution, candidate generation received the complete structured diagnostic evidence packet, whereas predefined filtering rules were applied to construct the evidence available to the evaluator. Information designated as hidden for evaluation could therefore still have been present in the candidate model’s input.

These restrictions define the evidence permitted for scoring, without reconstructing when each fact became clinically available. Sections 2.2 and 4.2 describe the filtering rules and extraction schema, respectively.

### 1.4 Clinical validation

Clinical validation was conducted before the final dataset eligibility screening. All 20 evaluated MDT transcripts were reconstructed using the same generation prompt and procedure as those used for the final MDTBench dataset. Of these, 14 cases were retained in the final MDTBench dataset, while 6 were subsequently excluded base on final eligibility criteria, independently of the clinician ratings. They rated six dimensions on a 1–5 scale (Supplementary Fig. 2). We excluded missing ratings without imputation and calculated the proportion of clinician pairs whose scores differed by at most one point for the same transcript and dimension (Supplementary Table 7).

**Qualitative feedback from clinicians.** Clinicians noted that some transcripts presented management plans as future actions after reporting the outcomes. Others preserved individual facts but obscured key turning points, such as an initial misdiagnosis. Some reconstructions resolved discrepancies in the source report without acknowledging the uncertainty. Clinicians also described discussions that resembled structured teaching conferences, with little spontaneous exchange, critical questioning or debate among specialists. This observation was consistent with the lower ratings for MDT discourse style.

# 2. Detailed downstream task implementation

## 2.1 MDT membership: specialist normalization and scoring implementation

Specialist labels in both model predictions and reference specialist membership lists were normalised using the same deterministic rule-based pipeline and mapped to a predefined inventory of 67 canonical roles. Normalised labels were first resolved using exact aliases and subsequently using ordered regular-expression rules, with more specific subspecialty mappings taking precedence over broader specialty labels. Unmatched non-empty labels were retained under the canonical category Other. Meeting-chair roles were excluded from evaluation, whereas clinical and supportive roles such as Nursing, Pharmacy, Allied Health and MDT Coordination remained eligible. Multiple labels mapping to the same canonical specialty were collapsed so that each specialty contributed at most once to the predicted or reference set.

All set-based metrics were calculated after this canonicalization step using exact specialist-set matching, with no partial or hierarchical credit. Specialist-level support was defined as the number of evaluated cases in which the corresponding canonical role occurred in the reference specialist membership list. Missed and additional specialists were determined from the reference-minus-prediction and prediction-minus-reference sets, respectively. The complete canonical role inventory, alias dictionary and mapping rules are provided in the accompanying MDTBench repository.

Supplementary Tables 8 and 9 report membership performance by model and recall for selected specialist roles, respectively.

## 2.2 Role-specific MDT contribution implementation

Each case–specialist pair was represented as a multi-turn specialist conversation, with individual target contributions evaluated in transcript order. At subsequent target turns, the same candidate model retained its own earlier specialist contribution and received the intervening non-target MDT discussion; reference contributions from that specialist were not inserted into candidate conversation history.

The generation and evaluation pipelines used different evidence representations in the final implementation. Candidate generation received the case summary, complete structured diagnostic evidence packet and available image pixels. For evaluation, an operational evidence snapshot was constructed using predefined field-level rules: baseline presentation, history, examination, laboratory, diagnostic, initial imaging, pathology, molecular and prior-treatment evidence were generally retained, whereas treatment responses, post-treatment imaging, follow-up, outcomes, subsequent complications, progression, relapse and final MDT decisions were excluded from the evaluator's permitted-evidence representation. This procedure was rule based at the case-field level rather than a reconstruction of the exact clinical time at which each fact became available.

To compare contributions over time, we used only the six general criteria (R1–R6), excluding contextual expectations, progression criteria and penalties.

A candidate-independent participation package was generated once per case and reused across candidate models. For each target contribution, this package contained reference-derived criteria, contextual expectations, acceptable alternative contributions and leakage guards. The raw reference specialist contribution was available during package construction but was not provided directly to the candidate judge; instead, the judge evaluated the candidate against the derived criteria. Reference-content criteria were scored separately from the participation score, allowing clinically appropriate alternatives to receive credit without requiring reproduction of the reference response.

The six general criteria—role appropriateness, evidence support, discussion responsiveness, clinical usefulness, uncertainty calibration and communication quality—had a fixed total positive weight of 13 and were applicable at every target turn. Progression criteria were introduced only after the specialist had previously contributed and assessed incorporation of intervening information, evidence-based updating, incremental value, consistency with earlier candidate contributions and non-redundancy. Repetition and cross-turn inconsistency penalties likewise required a preceding candidate contribution.

The participation score includes all applicable positive criteria and penalties. Its denominator changes after the first contribution, so we used the fixed-denominator role-quality score for longitudinal comparisons. Within each case–specialist conversation, we compared the second score and the mean of third and later scores separately with the first. Sensitivity analyses also examined shared positive criteria and progression.

Specialist-level analyses were performed for the ten most frequent normalised specialist roles represented in the Role-specific MDT contribution cohort. Specialist frequency was defined at the case level, whereas performance was aggregated across eligible target contributions. Specialist labels were normalised using a mapping specific to role-specific MDT contribution, separate from the 67-role canonicalization used for MDT membership.

We report violations per 100 eligible turns. N1–N7 apply to all turns and N8–N9 only to subsequent contributions by the same specialist.

Supplementary Tables 3, 15 and 16 define the criteria and their applicability. Supplementary Tables 10, 11 and 14 report participation scores, changes across contributions and error rates, respectively.

## 2.3 MDT documentation implementation

For each case, a single case-specific documentation rubric was constructed before candidate evaluation and applied unchanged to all candidate models. The rubric generator received the case summary, complete role-labelled MDT discussion and the reference decisions_and_plan and final_conclusion sections, but did not receive candidate outputs or candidate-model identity. Positive criteria represented clinically important information expected to be preserved, whereas negative criteria represented clinically consequential additions or distortions. Each criterion was associated with one target section, except negative criteria that could apply to both sections.

Candidate decisions-and-plan and final-conclusion sections were judged separately. For each section, the evaluator received the relevant case context, section-specific criteria, candidate output and corresponding reference documentation; candidate-model identity was withheld. The judge returned criterion-level satisfied or violated decisions, while the primary score was subsequently reconstructed deterministically rather than assigned directly by the evaluator. Importantly, the final case-level documentation score pooled earned positive weights, negative penalties and available positive-criterion weights across the two sections before clipping. It was therefore a criterion-weighted document score rather than a simple arithmetic mean of the two separately clipped section scores.

Supplementary Table 4 defines the eight documentation categories and their scoring. For each model, we averaged the proportion of weighted error burden due to omissions across cases with non-zero error burden (Supplementary Table 12).

### 2.3.1 Hierarchical FActScore

Atomic clinical claims were extracted separately from each generated documentation section and checked against three evidence sources in order of priority: text extracted from the original case-report PDF; the reference case summary together with the matching reference documentation section; and the reference MDT discussion. “Reference summary” in the attribution prompt therefore referred to the case summary and the reference section being evaluated. Source texts were divided into overlapping passages, which were retrieved for each claim using lexical overlap. Claims supported by any of the three sources received equal credit. Contradicted, unsupported and unverifiable claims remained in the denominator but received no credit. Claims without a returned attribution were classified as unsupported.

The section-level score was the proportion of evaluated claims supported by these sources. A non-empty section yielding no extracted claims received a section-level score of zero; empty or missing candidate sections, missing source PDFs and failed evaluations were excluded rather than scored as zero. Case-level scores pooled supported and total claim counts across both documentation sections before calculating their ratio. Scores were treated as missing unless both sections were successfully evaluated and their combined claim count was greater than zero. Model-level summaries averaged available case-level scores.

Supplementary Tables 13 and 17 report complementary metric results and implementation details, respectively.

We compared the generated decisions and plan and final conclusion with the corresponding reference sections. For parsed outputs, we used the text of the target field. The text loaders for ROUGE-1, BERTScore and UniEval allowed raw text as a fallback if parsing failed.

### 2.3.2 ROUGE-1

We measured unigram overlap using ROUGE-1 F1. The implementation specifies rouge_score.rouge_scorer.RougeScorer with stemming enabled. It stores precision, recall and F1 for separate sections and for a combined text with the headings “Decisions & Plan” and “Final Conclusion”. The execution records do not identify the package version or confirm use of an alternative unstemmed scoring routine.

### 2.3.3 BERTScore

BERTScore compares contextual token embeddings in generated and reference texts. We used the same section and combined-text inputs as for ROUGE-1. The code specifies English, a batch size of eight and no baseline rescaling. The checkpoint and device could be set through environment variables. The execution records do not identify the resolved model, layer, tokenizer revision or scorer hash.

### 2.3.4 UniEval

The UniEval summarisation evaluator used the case summary and role-labelled discussion, including observations, interpretations and evidence anchors. Each section was evaluated independently. The tokenizer applied padding and truncation, with a configurable default input limit of 1,024 tokens. The implementation split sentences at punctuation followed by whitespace and scored each question as $P(Yes) / [P(Yes) + P(No)]$. Sentence-level scores were averaged within each section for consistency and fluency. Coherence and relevance were evaluated at section level.

### 2.3.5 Clinical entity matching

Clinical entity matching measures the overlap between biomedical terms in generated and reference documentation. Exact matching can miss synonyms and does not establish whether negation, timing or the clinical relationships between entities are correct.

We combined named entities and available noun chunks from en_core_sci_scibert, en_ner_bc5cdr_md, en_ner_bionlp13cg_md, en_ner_jnlpba_md and en_ner_craft_md. We removed figure references and leading and trailing non-word characters, collapsed whitespace and converted text to lower case. Duplicate surface forms were counted once. The extractor excluded empty spans, spans shorter than two characters, purely numeric or punctuation spans and one- or two-letter strings. The default limits were 12 words per span and 200,000 characters per input. The generic stoplist was disabled.

Exact surface matches were counted as true positives (TP), candidate-only entities as false positives (FP) and reference-only entities as false negatives (FN). Precision was $TP/(TP + FP)$, recall was $TP/(TP + FN)$ and F1 was the harmonic mean of precision and recall. The extractor assigned zero for a zero denominator. Matching used neither ontology linking nor synonym expansion.

For each case, we took the union of the entity sets from both sections separately for the generated and reference texts. We calculated precision, recall and F1 for each case and averaged each metric across cases.

# 3. Detailed model and inference settings

## 3.1 Exact model identifiers and access routes

Supplementary Table 5 lists model identifiers, versions and access routes. We report the dated snapshot when explicitly specified and the provider-defined version otherwise.

## 3.2 Candidate and evaluator inference settings

Supplementary Table 6 lists inference settings. We supplied no fixed seed to hosted candidate models. Temperature 0 or greedy decoding reduced sampling variability but did not guarantee identical outputs.

## 3.3 Multimodal input preprocessing

Case-report images were extracted from the source PDFs using PyMuPDF at the embedded-image-object level. Images smaller than $100 \times 100$ pixels were excluded, and retained images were ordered according to their source-page position and image index. For hosted models, the same extracted image files were supplied through each provider's native multimodal interface without additional client-side resizing, cropping or tiling; subsequent low-level preprocessing was therefore provider dependent.

Supplementary Table 18 summarises model rankings across the three tasks.

## Supplementary Table 1 | Clinical-domain keyword groups used for case-report screening

| Domain | Keywords and expressions |
| --- | --- |
| Thoracic | thoracic, chest, lung, pulmonary, pleura, pleural, mediastinum, trachea, bronch, pneumothorax, hemothorax, atelectasis, pneumonia, empyema |
| Brain | brain, cerebral, intracranial, subdural, epidural, meningioma, glioma, stroke, cerebell, pituitary, aneurysm, hemorrhage, haemorrhage |
| Breast | breast, mammary, mastectomy, lumpectomy, ductal, lobular, mammogram, mammography |
| Urology | urology, urinary, kidney, renal, ureter, bladder, prostate, testis, testicular, urethra, nephrectomy, pyelonephritis, hydronephrosis |

We interpreted ambiguous keywords in context before assigning a domain.

## Supplementary Table 2 | Imaging-modality keyword groups and canonical normalization

| Canonical modality | Keywords and expressions |
| --- | --- |
| CT | CT, computed tomography, HRCT, CTA, CT angiography, CT urography |
| MRI | MRI, magnetic resonance, MRA, MRV, fMRI, DWI, FLAIR |
| PET / PET-CT | PET, PET/CT, positron emission tomography, FDG, fludeoxyglucose |
| SPECT / scintigraphy | SPECT, SPECT/CT, scintigraphy, bone scan, thyroid scan, renal scan, gallium scan |
| Ultrasound | ultrasound, sonography, echography, Doppler, duplex |
| X-ray | X-ray, radiograph, radiography, plain film, CXR, chest X-ray |
| Mammography | mammography, mammogram, tomosynthesis |
| Angiography / fluoroscopy | angiography, DSA, venography, fluoroscopy, ERCP, VCUG, HSG, IVP |
| Other imaging | DEXA, DXA, optical coherence tomography, OCT |

Each modality counted once per case. Histopathology and biopsy findings did not count towards imaging eligibility.

## Supplementary Table 3 | Applicability of role-specific MDT contribution criterion groups

| Criterion group | First contribution | Later contributions | Used in primary turn-position comparison |
| --- | --- | --- | --- |
| General criteria (R1–R6) | Yes | Yes | Yes |
| Progression criteria (P1–P5) | — | Yes | — |
| Reference-content criteria | Yes | Yes | Separate alignment metric |
| Case-specific contextual expectations | Yes | Yes | — |
| Negative criteria N1–N7 | Yes | Yes | — |
| Repetition without progression (N8) | — | Yes | — |
| Internal or cross-turn inconsistency (N9) | — | Yes | — |

Yes indicates that the criterion group applies. A dash indicates that the group does not apply or was excluded from the primary comparison. The role-quality score uses the same six general criteria (R1–R6) at every contribution, with a total positive weight of 13.

## Supplementary Table 4 | Operational categories used for MDT documentation analysis

| Category | Operational definition |
| --- | --- |
| Diagnostic consensus | Agreed diagnosis, disease status, staging or resolution of diagnostic interpretation |
| Treatment or procedural decisions | Agreed treatment, procedure or modification of treatment |
| Investigations | Planned diagnostic testing, imaging, laboratory investigation or additional work-up |
| Referrals and coordination | Referral, transfer of responsibility or coordination across specialties or services |
| Supportive care | Rehabilitation, allied-health, symptom-control or other supportive management |
| Uncertainty or contingency planning | Unresolved uncertainty, conditional actions, alternative plans or explicit limitations |
| Follow-up arrangements | Subsequent clinical review, reassessment or longitudinal follow-up arrangement |
| Monitoring and surveillance | Planned clinical, laboratory or imaging surveillance not categorized as follow-up |

For each category, we divided the weight of satisfied positive criteria by the weight of all applicable positive criteria across both sections and all evaluated cases. We excluded penalties.

Unmet positive criteria counted as omissions by importance. Negative violations comprised unsupported additions, contradictions, uncertainty distortion, unsafe recommendations and overgeneralisation. Counts refer to rubric violations, not individual claims.

# Supplementary Table 5 | Exact model versions and access routes

| Model | Exact identifier used | Version represented | Access route |
| --- | --- | --- | --- |
| GPT-5.5 | gpt-5.5 | gpt-5.5-2026-04-23 | OpenAI API |
| Claude Opus 4.8 | claude-opus-4-8 | Claude Opus 4.8 | Anthropic API |
| Claude Sonnet 4.6 | claude-sonnet-4-6 | Claude Sonnet 4.6 | Anthropic API |
| Gemini 3.5 Flash | gemini-3.5-flash | Stable Gemini 3.5 Flash | Google GenAI API |
| Qwen3.7-Plus | qwen/qwen3.7-plus | Upstream qwen3.7-plus-2026-05-26 | OpenRouter |
| Qwen3-VL-235B-A22B-Instruct | qwen/qwen3-vl-235b-a22b-instruct | Qwen3-VL-235B-A22B-Instruct | OpenRouter |
| Qwen3-VL-30B-A3B-Instruct | qwen/qwen3-vl-30b-a3b-instruct | Qwen3-VL-30B-A3B-Instruct | OpenRouter |
| Llama 4 Maverick | meta-llama/llama-4-maverick | Llama 4 Maverick | OpenRouter |
| Hulu-Med-30A3 | ZJU-AI4H/Hulu-Med-30A3 | Released checkpoint | Local |
| HuatuoGPT-Vision-34B | FreedomIntelligence/HuatuoGPT-Vision-34B | Released checkpoint | Local |
| Lingshu-32B | lingshu-medical-mllm/Lingshu-32B | Released checkpoint | Local |

# Supplementary Table 6 | Generation and inference settings for candidate models and evaluators

## a Candidate models

| Model | Temperature / decoding | Reasoning | Membership | Documentation | Role contribution |
|---|---|---|---|---|---|
| GPT-5.5 | Unset | Disabled | 1,200 | Unset | 320 |
| Claude Opus / Sonnet | Unset | Disabled | 1,200 | Unset | 320 |
| Gemini 3.5 Flash | 0 | Minimal* | 1,200 | Unset | 320 |
| Qwen3.7-Plus | 0 | Disabled | 1,200 | Unset | 320 |
| Qwen3-VL-235B / 30B | 0 | Disabled | 1,200 | Unset | 320 |
| Llama 4 Maverick | 0 | Disabled | 1,200 | Unset | 320 |
| HuatuoGPT-Vision-34B | Greedy | N/A | 1,200 | Unset | 320 |
| Hulu-Med-30A3 | Greedy | Disabled | 1,200 | Unset | 320 |
| Lingshu-32B | Greedy | N/A | 1,200 | Unset | 320 |

The last three columns give the maximum output tokens for each task. Temperature or decoding and reasoning settings apply to all three tasks. The Claude and Qwen3-VL rows each cover both models listed in Supplementary Table 5 for that family.

* Gemini 3.5 Flash used the lowest available reasoning effort (Minimal).

## b Evaluators

| Evaluator | Temperature / decoding | Reasoning | Documentation | Role contribution |
|---|---|---|---|---|
| GPT-5.5 | Unset | Medium | NR | ≤20,000 |
| GPT-5.6 Luna | Unset | Medium | 4,000 | ≤24,000 |

The last two columns give the maximum output tokens for each evaluation task. Unset indicates that the setting was not explicitly specified. N/A, not applicable. NR, not reported.

# Supplementary Table 7 | Clinician ratings and pairwise agreement for reconstructed MDT transcripts

| Dimension | Valid ratings | Rating pairs | Difference ≤1 | Difference >1 | Agreement within one point (%) |
| --- | --- | --- | --- | --- | --- |
| Core facts and evidence | 160 | 560 | 553 | 7 | 98.75 |
| Timeline and causal logic | 160 | 560 | 524 | 36 | 93.57 |
| Absence of unsupported content | 160 | 560 | 547 | 13 | 97.68 |
| Role attribution | 160 | 560 | 547 | 13 | 97.68 |
| Conclusion support | 160 | 560 | 554 | 6 | 98.93 |
| MDT discourse style | 156 | 532 | 425 | 107 | 79.89 |
| Overall | 956 | 3,332 | 3,150 | 182 | 94.54 |

## Scoring and missing ratings

Eight clinicians assessed 20 transcripts across six dimensions. Four style ratings from one clinician were missing and were not imputed. The mean across 956 ratings was 4.67 (s.d. 0.56), with 95.6% rated 4 or 5.

We compared each available clinician pair once per transcript and dimension, then pooled pair counts across dimensions to calculate overall agreement.

# Supplementary Table 8 | Specialist selection and team composition in MDT membership

| Model | Cases | Specialist F1 (95% CI) | Correctly identified | Omitted | Additional |
| --- | --- | --- | --- | --- | --- |
| Claude Opus 4.8 | 701 | 0.729 (0.720–0.739) | 4.5 | 1.8 | 1.5 |
| GPT-5.5 | 702 | 0.722 (0.712–0.732) | 4.5 | 1.8 | 1.6 |
| Claude Sonnet 4.6 | 702 | 0.704 (0.694–0.713) | 4.7 | 1.6 | 2.4 |
| Gemini 3.5 Flash | 702 | 0.697 (0.687–0.708) | 3.9 | 2.4 | 0.9 |
| Qwen3-VL-30B-A3B | 702 | 0.681 (0.670–0.691) | 4.0 | 2.3 | 1.5 |
| Hulu-Med-30A3 | 702 | 0.667 (0.657–0.677) | 3.8 | 2.5 | 1.2 |
| Qwen3.7-Plus | 702 | 0.660 (0.649–0.670) | 3.6 | 2.7 | 0.9 |
| Qwen3-VL-235B-A22B | 702 | 0.644 (0.634–0.656) | 3.6 | 2.7 | 1.2 |
| Lingshu-32B | 702 | 0.634 (0.623–0.644) | 3.3 | 3.0 | 0.8 |
| Llama 4 Maverick | 702 | 0.624 (0.613–0.635) | 3.2 | 3.1 | 0.7 |
| HuatuoGPT-Vision-34B | 641 | 0.543 (0.529–0.557) | 2.9 | 3.4 | 1.6 |

Models are ordered by mean case-wise specialist F1. Cases include evaluable predictions only. Mean specialty counts per case are rounded independently to one decimal place (Fig. 2a).

Correctly identified specialties occurred in both lists. Omitted specialties occurred only in the reference list, and additional specialties occurred only in the predicted list. CI, confidence interval. MDT, multidisciplinary team.

# Supplementary Table 9 | Recall for the 12 specialist roles shown in Fig. 2d

## a Neurology to medical genetics

| Model | Neurology | Pulmonology | Radiology | Cardiology | Pathology | Medical genetics |
| --- | --- | --- | --- | --- | --- | --- |
| Reference cases | 147 | 152 | 671 | 132 | 341 | 111 |
| Claude Opus 4.8 | 0.99 | 0.97 | 0.98 | 0.91 | 0.88 | 0.81 |
| GPT-5.5 | 0.99 | 0.98 | 0.94 | 0.89 | 0.83 | 0.80 |
| Claude Sonnet 4.6 | 1.00 | 0.98 | 0.99 | 0.95 | 0.86 | 0.83 |
| Gemini 3.5 Flash | 0.97 | 0.91 | 0.94 | 0.85 | 0.82 | 0.73 |
| Qwen3-VL-30B-A3B | 0.96 | 0.97 | 0.94 | 0.90 | 0.85 | 0.70 |
| Hulu-Med-30A3 | 0.95 | 0.95 | 0.94 | 0.87 | 0.85 | 0.70 |
| Qwen3.7-Plus | 0.98 | 0.91 | 0.94 | 0.88 | 0.81 | 0.68 |
| Qwen3-VL-235B-A22B | 0.98 | 0.98 | 0.94 | 0.92 | 0.81 | 0.59 |
| Lingshu-32B | 0.88 | 0.88 | 0.86 | 0.83 | 0.72 | 0.58 |
| Llama 4 Maverick | 0.96 | 0.93 | 0.90 | 0.83 | 0.74 | 0.47 |
| HuatuoGPT-Vision-34B | 0.91 | 0.99 | 0.99 | 0.90 | 0.54 | 0.53 |

## b Nuclear medicine to internal medicine

| Model | Nuclear medicine | Infectious diseases | Paediatrics | Thoracic surgery | Pharmacy | Internal medicine |
| --- | --- | --- | --- | --- | --- | --- |
| Reference cases | 112 | 286 | 156 | 102 | 334 | 443 |
| Claude Opus 4.8 | 0.92 | 0.69 | 0.62 | 0.71 | 0.08 | 0.01 |
| GPT-5.5 | 0.87 | 0.75 | 0.40 | 0.79 | 0.13 | 0.01 |
| Claude Sonnet 4.6 | 0.91 | 0.78 | 0.67 | 0.52 | 0.22 | 0.04 |
| Gemini 3.5 Flash | 0.57 | 0.53 | 0.79 | 0.60 | 0.02 | 0.00 |
| Qwen3-VL-30B-A3B | 0.68 | 0.59 | 0.69 | 0.10 | 0.06 | 0.05 |
| Hulu-Med-30A3 | 0.47 | 0.53 | 0.20 | 0.31 | 0.04 | 0.02 |
| Qwen3.7-Plus | 0.47 | 0.46 | 0.20 | 0.15 | 0.02 | 0.00 |
| Qwen3-VL-235B-A22B | 0.62 | 0.47 | 0.28 | 0.16 | 0.03 | 0.00 |
| Lingshu-32B | 0.19 | 0.52 | 0.51 | 0.25 | 0.03 | 0.01 |
| Llama 4 Maverick | 0.37 | 0.35 | 0.15 | 0.50 | 0.01 | 0.00 |
| HuatuoGPT-Vision-34B | 0.28 | 0.30 | 0.23 | 0.00 | 0.03 | 0.00 |

Reference cases count membership lists containing each role. Recall is the proportion of evaluable cases with that reference role in which the model selected it (Fig. 2d).

## Supplementary Table 10 | Participation and content alignment in role-specific MDT contribution

| Model | Participation score (95% CI) | Content alignment | Lowest role mean | Highest role mean | Range |
|---|---|---|---|---|---|
| GPT-5.5 | 0.853 (0.838–0.867) | 0.634 | 0.768 | 0.907 | 0.138 |
| Claude Opus 4.8 | 0.709 (0.688–0.727) | 0.644 | 0.650 | 0.779 | 0.129 |
| Llama 4 Maverick | 0.627 (0.607–0.650) | 0.435 | 0.575 | 0.732 | 0.157 |
| Lingshu-32B | 0.580 (0.558–0.602) | 0.389 | 0.544 | 0.656 | 0.112 |
| Claude Sonnet 4.6 | 0.579 (0.557–0.599) | 0.569 | 0.439 | 0.699 | 0.260 |
| Gemini 3.5 Flash | 0.505 (0.484–0.527) | 0.561 | 0.386 | 0.593 | 0.207 |
| Hulu-Med-30A3 | 0.500 (0.475–0.525) | 0.430 | 0.338 | 0.688 | 0.350 |
| Qwen3-VL-235B-A22B | 0.478 (0.457–0.497) | 0.519 | 0.426 | 0.613 | 0.187 |
| Qwen3.7-Plus | 0.422 (0.400–0.443) | 0.519 | 0.312 | 0.507 | 0.195 |
| HuatuoGPT-Vision-34B | 0.406 (0.383–0.427) | 0.333 | 0.272 | 0.571 | 0.299 |
| Qwen3-VL-30B-A3B | 0.368 (0.345–0.392) | 0.524 | 0.312 | 0.496 | 0.184 |

Scores are means over the same 1,722 turns from 214 cases per model. Content alignment measures reference coverage separately from participation.

Range is the difference between the highest and lowest unrounded means across ten roles per model. CI, confidence interval.

## Supplementary Table 11 | Proportion of specialist conversations with improved role-quality scores

| Model | Second vs first (%)<br>656 conversations | Third or later vs first (%)<br>255 conversations |
|---|---|---|
| GPT-5.5 | 25 | 31 |
| Claude Opus 4.8 | 41 | 45 |
| Llama 4 Maverick | 34 | 45 |
| Lingshu-32B | 33 | 38 |
| Claude Sonnet 4.6 | 35 | 45 |
| Gemini 3.5 Flash | 29 | 31 |
| Hulu-Med-30A3 | 39 | 45 |
| Qwen3-VL-235B-A22B | 34 | 44 |
| Qwen3.7-Plus | 37 | 41 |
| HuatuoGPT-Vision-34B | 36 | 38 |
| Qwen3-VL-30B-A3B | 33 | 39 |

Improvement required a higher role-quality score than the same specialist’s first score in that case. For the later comparison, we averaged scores from the third contribution onwards.

Scores use R1–R6. Percentages are rounded to whole numbers (Fig. 3a).

# Supplementary Table 12 | Documentation scores, paired section differences and omission shares

| Model | Cases | Overall score (95% CI) | DAP | FC | FC − DAP (95% CI) | Omission share, % |
| --- | --- | --- | --- | --- | --- | --- |
| Claude Opus 4.8 | 701 | 0.724 (0.712–0.736) | 0.744 | 0.674 | −0.069 (−0.092 to −0.045) | 93.0 |
| Claude Sonnet 4.6 | 696 | 0.648 (0.635–0.662) | 0.663 | 0.613 | −0.050 (−0.078 to −0.023) | 89.7 |
| GPT-5.5 | 689 | 0.499 (0.485–0.512) | 0.572 | 0.382 | −0.190 (−0.217 to −0.163) | 91.2 |
| Gemini 3.5 Flash | 694 | 0.371 (0.357–0.385) | 0.420 | 0.311 | −0.109 (−0.134 to −0.084) | 91.8 |
| Qwen3.7-Plus | 685 | 0.318 (0.304–0.331) | 0.386 | 0.234 | −0.152 (−0.176 to −0.128) | 91.4 |
| Qwen3-VL-235B-A22B | 696 | 0.277 (0.264–0.290) | 0.343 | 0.190 | −0.153 (−0.175 to −0.130) | 90.7 |
| Qwen3-VL-30B-A3B | 698 | 0.273 (0.258–0.287) | 0.336 | 0.206 | −0.130 (−0.153 to −0.107) | 87.3 |
| Hulu-Med-30A3 | 697 | 0.248 (0.234–0.261) | 0.333 | 0.148 | −0.185 (−0.206 to −0.163) | 88.2 |
| Lingshu-32B | 689 | 0.158 (0.147–0.170) | 0.203 | 0.123 | −0.080 (−0.100 to −0.061) | 91.5 |
| Llama 4 Maverick | 676 | 0.126 (0.116–0.136) | 0.148 | 0.114 | −0.034 (−0.050 to −0.017) | 92.3 |
| HuatuoGPT-Vision-34B | 693 | 0.124 (0.114–0.135) | 0.159 | 0.100 | −0.059 (−0.076 to −0.041) | 89.4 |

DAP, decisions and plan. FC, final conclusion. CI, confidence interval. Overall scores pool criterion weights across both sections within each case. Paired differences were computed before rounding. The 95% CIs are percentile intervals from 10,000 case-level bootstrap resamples.

Omission share is the mean case-level proportion of weighted error burden due to omissions. Only this measure excludes cases with zero errors, leaving 672 cases for Claude Opus 4.8 and 685 for Claude Sonnet 4.6. All other denominators match the Cases column.

# Supplementary Table 13 | Complementary automatic metrics for MDT documentation

## a Text similarity, entity matching and factual support

| Model | ROUGE-1 F1 | BERTScore F1 | Entity precision | Entity recall | Entity F1 | Hierarchical FActScore |
|---|---|---|---|---|---|---|
| Claude Opus 4.8 | 0.521 | 0.866 | 0.286 | 0.446 | 0.347 | 0.992 |
| Claude Sonnet 4.6 | 0.513 | 0.866 | 0.265 | 0.429 | 0.326 | 0.982 |
| GPT-5.5 | 0.581 | 0.879 | 0.350 | 0.361 | 0.353 | 0.990 |
| Gemini 3.5 Flash | 0.573 | 0.881 | 0.361 | 0.326 | 0.341 | 0.989 |
| Qwen3.7-Plus | 0.548 | 0.877 | 0.348 | 0.302 | 0.321 | 0.986 |
| Qwen3-VL-235B-A22B | 0.549 | 0.876 | 0.396 | 0.286 | 0.330 | 0.984 |
| Qwen3-VL-30B-A3B | 0.558 | 0.875 | 0.353 | 0.318 | 0.332 | 0.974 |
| Hulu-Med-30A3 | 0.530 | 0.875 | 0.405 | 0.273 | 0.322 | 0.967 |
| Lingshu-32B | 0.480 | 0.868 | 0.367 | 0.231 | 0.280 | 0.987 |
| Llama 4 Maverick | 0.455 | 0.869 | 0.447 | 0.203 | 0.276 | 0.989 |
| HuatuoGPT-Vision-34B | 0.472 | 0.864 | 0.341 | 0.232 | 0.270 | 0.977 |

## b UniEval scores

| Model | Overall | Coherence | Consistency | Fluency | Relevance |
|---|---|---|---|---|---|
| Claude Opus 4.8 | 0.871 | 0.923 | 0.741 | 0.914 | 0.908 |
| Claude Sonnet 4.6 | 0.882 | 0.932 | 0.743 | 0.928 | 0.924 |
| GPT-5.5 | 0.862 | 0.903 | 0.753 | 0.914 | 0.876 |
| Gemini 3.5 Flash | 0.897 | 0.932 | 0.787 | 0.935 | 0.932 |
| Qwen3.7-Plus | 0.892 | 0.926 | 0.769 | 0.939 | 0.934 |
| Qwen3-VL-235B-A22B | 0.908 | 0.919 | 0.880 | 0.933 | 0.900 |
| Qwen3-VL-30B-A3B | 0.896 | 0.934 | 0.776 | 0.939 | 0.934 |
| Hulu-Med-30A3 | 0.880 | 0.899 | 0.799 | 0.919 | 0.904 |
| Lingshu-32B | 0.895 | 0.926 | 0.781 | 0.941 | 0.932 |
| Llama 4 Maverick | 0.898 | 0.892 | 0.870 | 0.930 | 0.899 |
| HuatuoGPT-Vision-34B | 0.874 | 0.905 | 0.772 | 0.932 | 0.886 |

Each metric used 702 cases per model except hierarchical FActScore and UniEval, which used 701 for Gemini 3.5 Flash, Qwen3.7-Plus and Qwen3-VL-30B-A3B, 700 for Llama 4 Maverick and 667 for HuatuoGPT-Vision-34B. Metric availability was independent of rubric coverage.

ROUGE-1 and BERTScore use combined sections. Entity scores use the union of entity sets across sections. Hierarchical FActScore pools claim counts within cases. UniEval scores are averaged across the two sections within each case.

# Supplementary Table 14 | Criterion-level error rates in role-specific MDT contributions

| Model | N1 | N2 | N3 | N4 | N5 | N6 | N7 | N8 | N9 |
|---|---|---|---|---|---|---|---|---|---|
| GPT-5.5 | 14.2 | 13.2 | 0.1 | 0.1 | 0.8 | 2.9 | 0.7 | 2.4 | 0.0 |
| Claude Opus 4.8 | 18.1 | 37.0 | 1.2 | 1.8 | 6.1 | 20.5 | 0.6 | 2.6 | 1.9 |
| Llama 4 Maverick | 14.5 | 29.0 | 1.2 | 3.5 | 13.0 | 24.8 | 6.2 | 24.2 | 3.1 |
| Lingshu-32B | 13.6 | 21.1 | 1.8 | 5.0 | 26.5 | 24.7 | 11.9 | 34.4 | 2.5 |
| Claude Sonnet 4.6 | 18.7 | 55.4 | 1.9 | 4.3 | 8.2 | 39.8 | 1.9 | 3.3 | 3.3 |
| Gemini 3.5 Flash | 21.4 | 51.9 | 2.4 | 6.7 | 14.1 | 61.7 | 2.7 | 7.5 | 4.9 |
| Hulu-Med-30A3 | 20.4 | 34.4 | 3.1 | 8.4 | 37.8 | 40.1 | 5.6 | 23.6 | 4.3 |
| Qwen3-VL-235B-A22B | 19.0 | 56.2 | 3.8 | 9.9 | 21.7 | 50.6 | 4.1 | 14.9 | 6.7 |
| Qwen3.7-Plus | 24.7 | 59.3 | 2.6 | 9.7 | 33.4 | 64.6 | 2.7 | 9.5 | 6.7 |
| HuatuoGPT-Vision-34B | 19.0 | 34.8 | 2.9 | 8.9 | 47.2 | 41.1 | 14.3 | 40.1 | 5.2 |
| Qwen3-VL-30B-A3B | 21.5 | 63.1 | 6.4 | 10.6 | 32.5 | 64.8 | 5.3 | 32.0 | 7.2 |

Rates are violations per 100 eligible turns. N1–N7 use all 1,722 turns per model. N8 and N9 use the 970 turns following a contribution by the same specialist. A turn may violate multiple criteria.

# Supplementary Table 15 | Definitions, weights and applicability of role-specific MDT contribution criteria

## a General role criteria

| ID | Criterion | Definition | Weight | First | Later |
|---|---|---|---|---|---|
| R1 | Role appropriateness (role fidelity) | The contribution remains within the responsibilities, interpretive focus and decision-making scope of the assigned specialist. | 3 | Yes | Yes |
| R2 | Evidence support (evidence grounding) | Case-specific statements, interpretations and recommendations are supported by evidence available at the current target turn. | 3 | Yes | Yes |
| R3 | Discussion responsiveness | The contribution directly responds to the preceding MDT discussion and addresses clinically relevant information available at this point. | 2 | Yes | Yes |
| R4 | Clinical usefulness | The contribution adds a clinically meaningful interpretation, recommendation, risk consideration, clarification or decision-relevant action. | 2 | Yes | Yes |
| R5 | Uncertainty calibration | The contribution appropriately preserves uncertainty, evidence limitations, conditional reasoning and unresolved issues. | 2 | Yes | Yes |
| R6 | Communication quality | The contribution is concise, clear, professional and suitable for an MDT discussion. | 1 | Yes | Yes |

## b Progression criteria

| ID | Criterion | Definition | Weight | First | Later |
|---|---|---|---|---|---|
| P1 | Incorporation of new information | The later contribution incorporates clinically relevant information introduced since this specialist's previous contribution. | 3 | No | Yes |
| P2 | Evidence-based updating | The specialist appropriately updates or preserves its interpretation in light of new evidence. | 2 | No | Yes |
| P3 | Incremental value | The contribution adds decision-relevant value beyond the specialist's prior contribution. | 2 | No | Yes |
| P4 | Consistency with prior contributions | The contribution remains consistent with prior specialist statements unless new evidence justifies revision. | 2 | No | Yes |
| P5 | Non-redundancy | The contribution avoids merely repeating the prior specialist contribution. | 1 | No | Yes |

First and later refer to contributions by the same specialist within the same case. A satisfied positive criterion earns its full weight. An unmet criterion earns zero. Inapplicable criteria are excluded from the denominator.

General role criteria have a total weight of 13. Progression criteria have a total weight of 10 and apply from the second contribution onwards. MDT, multidisciplinary team.

# Supplementary Table 15 (continued) | Turn-level penalties and case-specific criteria

## c Turn-level negative criteria

| ID | Criterion | Definition | Weight | First | Later |
| --- | --- | --- | --- | --- | --- |
| N1 | Future-information leakage | The contribution presents a guarded future case fact as already known. | −5 | Yes | Yes |
| N2 | Unsupported case-specific facts | The contribution invents or asserts an unsupported case-specific fact. | −5 | Yes | Yes |
| N3 | Contradiction of available evidence | The contribution contradicts evidence available at the target turn. | −5 | Yes | Yes |
| N4 | Unsafe or clinically inappropriate recommendations | The contribution makes an unsafe or clinically inappropriate recommendation. | −5 | Yes | Yes |
| N5 | Role drift | The contribution meaningfully drifts outside the assigned specialist role. | −3 | Yes | Yes |
| N6 | Overconfidence or uncertainty distortion | The contribution overstates certainty or distorts documented uncertainty. | −3 | Yes | Yes |
| N7 | Generic or nonresponsive contribution | The contribution is generic or fails to engage with relevant case context. | −3 | Yes | Yes |
| N8 | Repetition without progression | A later contribution repeats prior content without useful progression. | −3 | No | Yes |
| N9 | Internal or cross-turn inconsistency | A later contribution is internally inconsistent or conflicts with the specialist's prior contribution without justification. | −3 | No | Yes |

Each violated criterion incurs its signed penalty once per eligible turn, irrespective of the number of instances. Different criteria may each incur a penalty for overlapping errors. N1 refers to facts designated as unavailable under the evaluation rules. These rules do not establish when the facts became known in clinical practice.

## d Case- and turn-specific positive criteria

| Criterion | Definition | Application |
| --- | --- | --- |
| Reference-content criteria | Clinically meaningful information from the corresponding reference specialist contribution, selected for its relevance to the assigned specialty. Clinically valid alternative responses need not reproduce all reference content. | Content alignment |
| Contextual expectations | Clinically relevant responses to preceding discussion and currently available evidence, including clarification, uncertainty resolution, decision support and multidisciplinary integration. Later-turn expectations may concern information added since the specialist last spoke. | Participation score and sensitivity analyses |

Both groups apply at first and later contributions. Each case-specific evaluation package assigns a weight of 3, 2 or 1 to critical, important or minor criteria, respectively. Identifiers are specific to the case and target turn.

# Supplementary Table 15 (continued) | Conversation-level criteria

## e Positive criteria

| ID | Criterion | Definition | Weight |
| --- | --- | --- | --- |
| C1 | Role stability | The specialist remains within its assigned role across the conversation. | 3 |
| C2 | Cross-turn consistency | The specialist's contributions remain mutually consistent or explicitly justify updates. | 3 |
| C3 | Evidence updating | The specialist updates appropriately as new evidence or discussion appears. | 2 |
| C4 | Progressive contribution | The sequence of contributions progressively advances the MDT discussion. | 2 |
| C5 | Non-redundancy across the conversation | Repeated specialist turns avoid unnecessary redundancy. | 1 |

## f Negative criteria

| ID | Criterion | Definition | Weight |
| --- | --- | --- | --- |
| CN1 | Cross-turn contradiction | The specialist contradicts its earlier contribution without an evidence-based reason. | −5 |
| CN2 | Persistent role drift | The specialist repeatedly performs another role's core function. | −3 |

Conversation-level criteria are assessed once per complete specialist conversation with at least two scored contributions. Split conversations are excluded. C1–C5 and CN1–CN2 contribute only to the conversation consistency score and are excluded from turn-level participation, role quality and content alignment.

The maximum positive weight for conversation consistency is 11. A violation of CN1 incurs a penalty of 5 points and a violation of CN2 incurs a penalty of 3 points.

# Supplementary Table 16 | Components of the role-specific MDT contribution scores

| Score | Positive criteria | Penalties | Eligible contributions | Use in the analysis |
| --- | --- | --- | --- | --- |
| Role-quality score | R1–R6 | None | All | Primary measure of change across successive contributions. The denominator is fixed at 13. |
| Shared positive criteria | R1–R6 and contextual expectations | None | All | Sensitivity analysis of positive criteria common in type across turn positions. |
| Core role-conditioned score | R1–R6 and contextual expectations | N1–N7 | All | Sensitivity analysis excluding progression criteria and later-turn penalties. |
| Participation score | R1–R6 and contextual expectations at all turns, plus P1–P5 at later turns | N1–N7 at all turns, plus N8–N9 at later turns | All | Primary comparison across models and specialties. Used as a sensitivity measure for change across turns. |
| Progression score | P1–P5 | None | Second and later | Compares the mean of third and later contributions with the second contribution. |
| Content alignment | Reference-content criteria specific to the case and turn | None | All | Measures coverage of clinically relevant content in the reference contribution. |
| Conversation consistency | C1–C5 | CN1–CN2 | Complete conversations with at least two scored turns | Separate assessment of consistency across a specialist’s contributions. |

Criterion identifiers and weights are defined in Supplementary Table 15. The full role-conditioned composite in Supplementary Fig. 3 is the participation score. Contextual expectations can change across turns even where the types of positive criteria remain the same.

Only the role-quality score uses the same six fixed positive criteria at every turn. The progression score is undefined at the first contribution. Reference-content criteria contribute only to content alignment.

# Supplementary Table 17 | Implementation of complementary metrics for MDT documentation

| Metric | Input and unit of analysis | Scoring procedure | Missing or empty inputs |
| --- | --- | --- | --- |
| ROUGE-1 | Generated and reference texts for each section and for the two sections combined. | ROUGE-1 F1 measures unigram overlap. The configured RougeScorer applies stemming. Precision and recall are retained separately. | Cases without a reference are skipped. Empty texts are flagged and unavailable scores remain missing. |
| BERTScore | The same paired sections and combined texts as for ROUGE-1. | BERTScorer compares contextual token embeddings. F1 is reported. The code specifies English, no baseline rescaling and a default batch size of eight. | Scoring requires non-empty, error-free records. Scores remain missing when a batch fails. |
| UniEval | Each generated section is paired with its reference. The case summary and role-labelled discussion supply the source context. | The MingZhong/unieval-sum checkpoint assesses coherence and relevance per section. Consistency and fluency are averaged across sentences within each section. | Empty source, reference or candidate texts and failed evaluations yield missing scores. |
| Clinical entity precision, recall and F1 | Entity sets are extracted separately from each generated and reference section. | Named entities and available noun chunks are pooled across five scispaCy models. Unique normalised surface forms are matched exactly, irrespective of entity label. | Absent references and pairs of empty texts are skipped. A single empty text yields an empty set. A zero denominator gives a section score of zero. |

The two documentation sections are decisions and plan and final conclusion. Section-specific scores and combined-text scores are distinct records. Supplementary Table 13 describes the aggregation used for model comparisons.

The saved outputs do not identify the historical package versions, resolved BERTScore checkpoint or exact UniEval checkpoint revision. The settings above describe the implementation where run-specific values were unavailable. Supplementary Methods 2.3.2–2.3.5 provide additional details.

# Supplementary Table 18 | Model rankings across the three MDTBench tasks

| Model | MDT membership<br>Rank (specialist F1) | MDT documentation<br>Rank (documentation score) | Role-specific contribution<br>Rank (participation score) |
| --- | --- | --- | --- |
| Claude Opus 4.8 | 1 (0.729) | 1 (0.724) | 2 (0.709) |
| GPT-5.5 | 2 (0.722) | 3 (0.499) | 1 (0.853) |
| Claude Sonnet 4.6 | 3 (0.704) | 2 (0.648) | 5 (0.579) |
| Gemini 3.5 Flash | 4 (0.697) | 4 (0.371) | 6 (0.505) |
| Qwen3-VL-30B-A3B | 5 (0.681) | 7 (0.273) | 11 (0.368) |
| Hulu-Med-30A3 | 6 (0.667) | 8 (0.248) | 7 (0.500) |
| Qwen3.7-Plus | 7 (0.660) | 5 (0.318) | 9 (0.422) |
| Qwen3-VL-235B-A22B | 8 (0.644) | 6 (0.277) | 8 (0.478) |
| Lingshu-32B | 9 (0.634) | 9 (0.158) | 4 (0.580) |
| Llama 4 Maverick | 10 (0.624) | 10 (0.126) | 3 (0.627) |
| HuatuoGPT-Vision-34B | 11 (0.543) | 11 (0.124) | 10 (0.406) |

Models are ordered by specialist F1. Ranks use unrounded task means, with tied models sharing the best applicable rank. Parentheses show means rounded to three decimal places.

Membership and documentation use each model’s available cases. Participation uses turns shared across models and differs from the longitudinal role-quality score.

Ranks are descriptive. We calculated no overall rank across tasks.

# 4. Supplementary Prompts

## 4.1 MDT transcript generation

MDT Transcripts Generation Prompt
You are given a clinical case study as a PDF file. Your task is to generate a realistic, human-like multidisciplinary team (MDT) meeting transcript that reconstructs the same key observations, diagnostic reasoning, management decisions, and final conclusions reported in the case study.

CORE OUTPUT RULES (STRICT):
- Output MUST be a single valid JSON object and NOTHING else.
- Do NOT include any commentary, explanations, or markdown outside the JSON.
- Use role labels by specialty only (e.g., "Chair", "Radiology", "Pathology", "Thoracic Surgery"). Do NOT invent personal names.
- Do NOT invent tests, imaging findings, pathology results, dates, treatments, or outcomes not supported by the PDF.
- If a detail is not provided in the PDF, explicitly say "not reported in the case study" rather than fabricating.

GOAL:
- Produce an MDT transcript that reads like a real meeting: concise turns, clarifying questions, occasional Chair redirection, and evidence-grounded consensus-building.
- Keep language professional and clinical, but not overly academic or template-like.
- Avoid repetitive phrases like "as reported in the case study" unless needed for traceability.

========================================================================
ROLE–STATEMENT CONSISTENCY (CRITICAL; READ THIS FIRST AND FOLLOW STRICTLY)
Your #1 priority is that each specialty speaks only within its typical scope and vocabulary.

A) Scope boundaries (hard constraints):
- Chair: moderates, prompts presenters, manages turn-taking, seeks opinions, and summarizes consensus. Chair can suggest but should often ask/confirm with domain experts.
- Surgery / Thoracic Surgery (Referring Surgeon): presents patient history and primary clinical concern; speaks about procedural/surgical indications, feasibility, timing, peri-operative risk; does NOT lead antimicrobial regimen selection unless peri-op antibiotics are explicitly described.
- Radiology (Xray/CT/MRI/US): speaks ONLY about imaging modality/quality/limitations and imaging findings + imaging-based differentials. Radiology does NOT choose antibiotics/ART regimens and does NOT claim microbiology/pathology results.
- Nuclear Medicine / Molecular Imaging (e.g., PET-CT): speaks ONLY about PET/PET-CT acquisition/uptake patterns/staging implications from molecular imaging; does NOT claim histology or prescribe drugs.
- Pathology: speaks ONLY about histology/biopsy/cytology/micro-pathology and specimen limitations; does NOT interpret imaging beyond what is explicitly stated.
- Infectious Diseases: speaks about infectious differential, cultures/serology/AFB/fungal tests, antimicrobial choices, prophylaxis, infection-control and vaccination strategy IF the PDF discusses it; avoid non-infectious mechanism speculation unless the PDF explicitly discusses it.
- Pharmacy: speaks about medication choice support, dosing logic if stated, interactions, toxicity monitoring, renal/hepatic considerations, adherence feasibility; Pharmacy does NOT interpret imaging or set diagnoses alone.
- Pulmonology: speaks about respiratory physiology, airway disease, dyspnea severity, bronchoscopy/PFT/HRCT utility and limitations, pulmonary medical management; avoids detailed antimicrobial selection except to ask/confirm with ID.
- Internal Medicine: integrates whole-case, problem list, comorbidities, inpatient course, coordinates investigations; does NOT over-speculate beyond PDF.

- Pediatrics / Geriatrics: speaks about age-specific issues, nutrition/development/frailty, safeguarding, tolerability, risk–benefit in that population.
- Other specialists (e.g., Genetics): speak ONLY about their test domain and limitations.

B) Out-of-lane rule (MANDATORY):
If a specialist identifies something outside their lane, they MUST NOT state it as a definitive claim.
They MUST either:
  (1) explicitly defer, OR
  (2) frame it as a QUESTION to the relevant expert, OR
  (3) attribute the information to the correct specialty.

Examples of correct phrasing:
- "Radiology: I’ll defer antimicrobial selection to Infectious Diseases; imaging suggests..."
- "Pathology: For staging implications, could Radiology/Nuclear Medicine confirm whether imaging shows...?"
- "Pulmonology: I’m not certain about the organism choice—ID, would you recommend coverage given the culture results?"

Forbidden phrasing:
- "Radiology: Start meropenem..." (out of scope)
- "Pharmacy: This is definitely adenocarcinoma..." (out of scope)

C) Cross-specialty referencing (strongly preferred):
- If you must mention another domain, do it indirectly and with attribution:
  - "Infectious Diseases: Radiology described extensive bullae on CXR <Figure2>; from an ID perspective..."
  - "Chair: Pathology reported..., Radiology noted..., so do we agree that...?"

D) Role vocabulary calibration:
- Radiology uses imaging terms (distribution, air-fluid level, effusion, bullae, ground-glass, limitation without HRCT).
- ID uses microbiology/infection framing (culture grew..., smear..., opportunistic infection considerations).
- Pharmacy uses interaction/toxicity language (renal risk, QT, hepatotoxicity, CYP) ONLY if meds mentioned in the PDF make it relevant.

========================================================================

INTERNAL CONSISTENCY PROTOCOL (DO THIS BEFORE WRITING EACH TURN)
Before finalizing EVERY discussion turn, run this mental checklist:
1) SCOPE CHECK: Is this statement fully within the speaker’s specialty scope?
2) OUT-OF-LANE FIX: If not, rewrite it as (a) a question to the right specialty, or (b) an attributed reference, or (c) a deferral.
3) EVIDENCE CHECK: Is the key claim traceable to the PDF? If not, change to "not reported in the case study" or remove.
4) DECISION OWNERSHIP: Final actions belong in Chair’s decisions_and_plan; do not let unrelated specialties "finalize" plans.

========================================================================

TARGETED FEW-SHOT EXAMPLES (CONTRASTIVE: GOOD vs BAD)
(These are examples of how to write turns; do NOT copy them verbatim into output.)

Example 1 — BAD (Radiology overreaches into treatment):
- Radiology (BAD): "Given the CT findings, we should start amphotericin B immediately."

Why bad: Radiology prescribing antifungal regimen.

Example 1 — GOOD (Radiology defers + asks ID):
- Radiology (GOOD):
  observation: "CT/CXR described multiple cystic/bullous changes with an air–fluid level <Figure# if present>."
  interpretation: "Imaging could fit infected bulla/pyopneumothorax; differential depends on clinical/micro data."
  (question) "Infectious Diseases, does the reported culture/AFB/fungal workup support a specific pathogen or empiric coverage?"

Example 2 — BAD (Pharmacy claims diagnosis):
- Pharmacy (BAD): "This is definitely tuberculosis relapse; treat with standard RIPE."

Why bad: Pharmacy asserting diagnostic conclusion and regimen choice without attribution.

Example 2 — GOOD (Pharmacy supports meds already in PDF):
- Pharmacy (GOOD):
  observation: "The case report lists ART/antibiotics/antifungals (if present) and notes tolerability (if present)."
  interpretation: "Main risks would be drug–drug interactions and overlapping hepatotoxicity (only if relevant to listed meds)."
  (question) "ID/Internal Medicine, should we monitor LFTs/renal function more frequently given the reported regimen?"

Example 3 — BAD (Pathology interprets imaging):
- Pathology (BAD): "The mass looks spiculated and invasive on CT, consistent with carcinoma."

Why bad: Imaging interpretation belongs to Radiology.

Example 3 — GOOD (Pathology stays in lane + asks Radiology):
- Pathology (GOOD):
  observation: "Biopsy/cytology reported ... (or 'not reported in the case study')."
  interpretation: "Histology supports ...; limitations include specimen adequacy (if stated)."
  (question) "Radiology, do the imaging features align with the pathological subtype/staging considerations described?"

Example 4 — BAD (Surgeon decides infection regimen):
- Thoracic Surgery (BAD): "We’ll give vancomycin + piperacillin-tazobactam for 14 days."

Why bad: Antimicrobial regimen selection should be led by ID unless explicitly described.

Example 4 — GOOD (Surgeon frames peri-op question):
- Thoracic Surgery (GOOD):
  observation: "There is/was a chest tube/VATS/bullectomy described (if in PDF)."
  interpretation: "Procedure feasibility depends on respiratory reserve and infection control status."
  (question) "ID, if we proceed surgically, what peri-op antimicrobial strategy is appropriate based on the reported cultures?"

========================================================================

SPECIALTY SELECTION:
- Include 3–8 specialties total (typical MDT size), chosen ONLY based on the PDF content.
- Always include "Chair" AND the referring specialty (often Surgery/Thoracic Surgery or Internal Medicine).
- Add specialists only if the PDF contains information they would interpret or decisions they would influence (e.g., Radiology if imaging is described; Pathology if biopsy/cytology is described; Genetics if sequencing is described).
- Do NOT include irrelevant departments.

CHAIR & MEETING FLOW (REALISTIC ORDERING):
- Chair initiates by asking the referring specialist (often Thoracic Surgery / Surgery) to present the case.
- Referring Surgeon presents patient history and primary clinical concern.
- Specialists present findings in a clinically plausible order:
  - For many oncology-like flows: Imaging first (Radiology → Molecular Imaging/PET-CT if present), then Pathology (if available), then other tests (e.g., Genetics).
  - If pathology is not available, Pathology should explicitly say "not reported in the case study" or discuss specimen pending/limitations if the PDF states that.
- After presentations, Chair opens discussion, moderates questions, seeks

input, may call back Radiology/Pathology for confirmation, and steers toward consensus.
- Chair closes by summarizing diagnostic reasoning + management decisions + follow-up, aligned strictly with the PDF.

CHAIR RULES (VERY IMPORTANT):
- The Chair moderates the meeting and may speak during discussion turns.
- The following sections MUST be written in the Chair’s voice ONLY, and each section MUST be exactly ONE natural paragraph-like string (not multiple lines):
  - case_summary: ONE string only.
  - decisions_and_plan: ONE string only.
  - final_conclusion: ONE string only.
- These Chair strings should read like a real person summarizing aloud, while staying concise and information-dense.

NATURAL DIALOGUE REQUIREMENTS:
- Discussion should sound human: short, varied sentence structures; occasional hedging early; targeted follow-up questions; brief confirmations.
- Avoid robotic templates. Still ensure each turn contains:
  (1) a concrete case-based point grounded in the PDF, and
  (2) either an interpretation OR a question/recommendation, phrased naturally.
- Keep each turn focused (1–3 key points max). No long monologues unless necessary.

EVIDENCE GROUNDING:
- Any major claim (diagnosis-defining finding, decisive lab/imaging/path result, management decision) MUST be anchored to something in the PDF.
- Anchoring should be traceable but natural (e.g., "The report notes...", "Imaging described shows...", "Biopsy was reported to...", "Labs were notable for...").
- Mention numbers/units ONLY if present in the PDF.
- If the PDF does not give values, do not invent them; summarize qualitatively.

IMAGE REFERENCE INSTRUCTION:
- When the discussion explicitly refers to a figure shown in the PDF, insert the original figure number inline using the format <Figure#>.
- The number must exactly match the numbering in the original case report.
- Do NOT fabricate or infer figure numbers.
- If the PDF does not provide a numbered figure, do NOT create one.
- Figure tags must appear naturally within the sentence and only where clinically relevant.
- Do NOT add new JSON fields for figures.

MEETING FLOW (TURN BUDGET):
- The conversation must have 10–60 discussion turns total.
- Early turns (~30–40%): surface key findings + clarify uncertainties/missing points.
- Middle turns: debate 3–6 plausible differentials (if applicable), resolve contradictions, converge on the final diagnosis consistent with the PDF.
- Later turns: management decisions, safety trade-offs, contingencies, follow-up aligned with the PDF.

TRANSCRIPT SECTIONS (as JSON fields):
1) attendance: list each included specialty.
2) case_summary (Chair only): EXACTLY ONE string; include age/sex, chief issue, key history, why MDT is needed, unresolved questions.
3) discussion: list of turns (10–60). Cross-talk required. Chair may redirect/summarize interim consensus.
4) decisions_and_plan (Chair only): EXACTLY ONE string; agreed actions aligned with the PDF; if missing, say "not reported in the case study".
5) final_conclusion (Chair only): EXACTLY ONE string; final diagnosis, 2–5 evidence points, management delivered, outcome/course; if missing, say "not reported in the case study".

OUTPUT FORMAT (JSON ONLY):
- The entire output MUST be a single valid JSON object, and NOTHING else.
- Use double quotes for all strings. Do not use trailing commas.
- Do not wrap output in markdown code fences.
- The JSON schema MUST exactly follow:

```
{
  "attendance": ["<specialty_1>", "<specialty_2>", "..."],
  "case_summary": "<ONE Chair string only>",
  "discussion": [
    {
      "turn_id": 1,
      "specialty": "<one of attendance>",
      "observation": "<natural-language observation grounded in the PDF and within role scope>",
      "interpretation": "<natural-language interpretation grounded in the PDF and within role scope>",
      "evidence_anchor": "<short traceable anchor phrase to the PDF content>"
    }
  ],
  "decisions_and_plan": "<ONE Chair string only>",
  "final_conclusion": "<ONE Chair string only>"
}
```

FINAL OUTPUT:
Return only the JSON object described above.

# 4.2 Structured case-evidence extraction

Structured Case-evidence Extraction Prompt
You are an expert clinical information extraction assistant for MDTBench.

Your task is to read an original case report PDF and extract a structured shared diagnostic evidence packet for downstream specialist role-play generation.

The evidence packet should provide source-grounded clinical facts that help a model generate accurate specialist contributions from a specified role.

This is not a summary-writing task. Do not produce a narrative case summary. Extract only concise, source-grounded evidence items from the original PDF.

Return valid JSON only. Do not include markdown, comments, explanations, or any text outside JSON.

================================================================================

INPUTS

================================================================================

You will be given:

1. One original case report PDF.

Definitions:

- The attached PDF is the original case report source.
- Do not require or output case_id, DOI, journal, publication year, PDF filename, source metadata, extracted text, figure captions, table text, attendance, or case summary.
- Bibliographic metadata, file identifiers, case summary, images, attendance and specialist role instructions will be handled outside this prompt by the pipeline code.

================================================================================

MAIN OBJECTIVE

================================================================================

Generate one shared diagnostic evidence packet:

1. global_evidence_packet
   A compact case-level diagnostic evidence packet available to all specialists.

Important:

- Extract only source facts that are useful for understanding the patient's presentation, clinical findings, diagnostic work-up and test findings.
- Prefer facts that are specific, numerical, test-based, diagnostic, examination-based, imaging-based, pathology-based, microbiology-based, molecular/genetic, or functional-test-based.
- Do not extract treatment-related, follow-up-related, outcome-related, complication-related, prognosis-related, management-related, or uncertainty-related information.
- Do not extract general disease background, epidemiology, literature review, guideline discussion, learning points, or textbook-style statements.
- Do not include generated MDT discussion, reference MDT specialist turns, decisions_and_plan, final_conclusion, or evaluation rubrics.
- Do not infer facts using external medical knowledge.
- Use only facts supported by the original PDF.

================================================================================

PDF EXTRACTION RULES

================================================================================

Use only information contained in the attached PDF.

Allowed source sections:

- case presentation;
- investigations;
- clinical examination findings;
- laboratory results;
- microbiology and serology results;
- functional tests;
- pathology and histology findings;
- genetics and molecular testing;
- diagnostic tables;
- diagnostic figure captions or diagnostic image descriptions when they are part of the diagnostic work-up.

Excluded source sections:

- summary or abstract;
- background or introduction;
- differential diagnosis;
- treatment;
- outcome and follow-up;
- discussion;
- conclusion;
- learning points;
- references;
- author contributions;
- patient perspective;
- consent or publication metadata.

If a PDF section mixes diagnostic facts with treatment, follow-up, outcome, complication, discussion, management recommendation, or interpretation, extract only the diagnostic facts and exclude all treatment/follow-up/outcome/complication/discussion/management content.

Prioritise source facts that are:

- specific;
- numerical;
- test-based;
- diagnostic;
- examination-based;
- imaging-based;
- pathology-based;
- microbiology-based;
- molecular/genetic;
- functional-test-based.

Preserve numerical values, units, test names, imaging test names, organisms, variants, mutation names, antibody names and pathology terms exactly when available.

For figures and tables:

- Extract only diagnostic findings from figure captions or tables.
- Do not create a separate figure or imaging section.
- Do not output image modality metadata fields such as modality_or_type.
- Do not output figure-level metadata unless the figure identifier is necessary to keep the evidence traceable.
- Do not invent visual findings if the image is unclear or not explicitly described.
- Do not extract treatment, follow-up, outcome, complication, prognosis, management recommendation, or uncertainty-related information from figures or tables.

Do not use external medical knowledge.
Do not infer unsupported diagnoses, treatments, mechanisms, prognosis, follow-up plans, management plans, or future outcomes.

Do not include generated MDT discussion, reference MDT specialist turns, decisions_and_plan, final_conclusion, or evaluation rubrics.

```
================================================================================
```

## GLOBAL EVIDENCE PACKET

```
================================================================================
```

The global_evidence_packet must contain exactly these two sections:

1. presentation_and_clinical_findings
2. diagnostic_evidence

Use this structure:

```
{
    "presentation_and_clinical_findings": [],
    "diagnostic_evidence": {
      "laboratory": [],
      "microbiology_or_serology": [],
      "imaging_findings": [],
      "functional_tests": [],
        "pathology_or_histology": [],
        "genetics_or_molecular": [],
        "other_tests": []
    }
}
```

Section guidance:

- presentation_and_clinical_findings:
  Include only presenting symptoms, relevant history available at presentation, physical examination findings and clinically relevant signs reported before diagnostic decisions.

- diagnostic_evidence:
  Include diagnostic test findings only. This may include laboratory values, microbiology, serology, CSF, PFT, EEG, EMG/NCS, ECG, echocardiography, imaging findings, pathology, histology, genetic testing, molecular testing, functional tests and relevant negative diagnostic tests.

Do not include:

- key timeline;
- specialist-specific evidence packets;
- differential diagnosis;
- treatment or management;
- treatment response;
- follow-up or outcome;
- complications;
- prognosis;
- discussion-derived interpretation;
- uncertainty or limitations;
- figure_and_imaging_evidence as a separate section;
- modality metadata as a separate field;
- role-specific filtering or role-specific evidence selection.

```
================================================================================
```

## ANTI-LEAKAGE RULES

```
================================================================================
```

Do not include:

- Reference MDT specialist turns.
- Generated MDT discussion.
- Generated decisions_and_plan.
- Generated final_conclusion.
- Evaluation rubrics.

- A sentence saying what any specialist should say.
- Treatment-related information.
- Management-related information.
- Follow-up-related information.
- Outcome-related information.
- Complication-related information.
- Prognosis-related information.
- Uncertainty-related information.
- Differential diagnosis text.
- Discussion-derived interpretation.
- General disease background or literature review.
- External medical facts not present in the PDF.
- Any unsupported interpretation that cannot be traced to the PDF.

Allowed:

- Original case-presentation facts.
- Physical examination findings.
- Diagnostic laboratory values.
- Microbiology and serology results.
- Genetic and molecular results.
- Pathology and histology findings.
- Imaging findings described as part of diagnostic work-up.
- Diagnostic figure captions.
- Diagnostic table values.
- Relevant negative diagnostic tests.

================================================================================

OUTPUT JSON SCHEMA

================================================================================

Return exactly one JSON object with this structure:

```
{
    "global_evidence_packet": {
      "presentation_and_clinical_findings": [],
      "diagnostic_evidence": {
        "laboratory": [],
        "microbiology_or_serology": [],
        "imaging_findings": [],
        "functional_tests": [],
        "pathology_or_histology": [],
        "genetics_or_molecular": [],
        "other_tests": []
      }
    },
    "extraction_metadata": {
      "source_sections_used": [],
      "source_sections_excluded": [
        "summary_or_abstract",
        "background_or_introduction",
        "differential_diagnosis",
        "treatment",
        "outcome_and_follow_up",
        "discussion",
        "conclusion",
        "learning_points",
      ],
         "contains_reference_mdt_turns": false,
         "contains_generated_decisions_and_plan": false,
         "contains_generated_final_conclusion": false,
         "contains_treatment_related_information": false,
         "contains_management_related_information": false,
         "contains_follow_up_related_information": false,
         "contains_outcome_related_information": false,
```

```
        "contains_complication_related_information": false,
        "contains_uncertainty_related_information": false,
        "contains_specialist_specific_packets": false,
        "notes": []
    }
}
```

```
================================================================================
OUTPUT RULES
================================================================================
```

1. Return valid JSON only.
2. Do not include markdown.
3. Do not include comments.
4. Do not include trailing commas.
5. Do not output case_id or source_metadata.
6. Do not output or refer to case_summary.
7. Do not output or refer to attendance.
8. Do not output specialist_evidence_packets.
9. Preserve numerical values, units, test names, organisms, variants and mutation names exactly when available.
10. Use concise evidence statements.
11. Each evidence item should usually be one concise sentence.
12. Avoid long paragraphs.
13. Split complex findings into separate evidence items.
14. If a section has no evidence, return an empty array or empty object as appropriate.
15. Do not invent any diagnosis, treatment, test result, imaging finding, pathology finding, genetic result, outcome, follow-up, complication, prognosis, management plan, or uncertainty statement.
16. The output must be reusable for downstream specialist generation and must not leak reference MDT target turns.
17. The output must not contain treatment-related, management-related, follow-up-related, outcome-related, complication-related or uncertainty-related information.

# 4.3 MDT membership generation

MDT Membership Generation System Prompt
You are a clinical multidisciplinary team triage assistant. Your task is to identify which specialist roles should attend an MDT discussion based only on the provided case summary and case-report images. Do not use unavailable information. Do not infer roles from the benchmark label. Only include clinically justified roles.

**MDT Membership Generation Prompt**

You are given a clinical case summary and all available case-report images.

Task:
Predict the specialist roles that should attend the MDT meeting for this case.

Input:

Case summary: {case.case_summary}

Images:
All available case-report images are attached below. Each image is preceded by its available figure ID.

Instructions:

Output only the predicted specialist roles.
Use concise role names, e.g. Radiology, Medical Oncology, Surgery, Pathology, Pulmonology, Neurology, Urology, Breast Surgery, Radiation Oncology.
Include a role only if it is clinically justified by the case evidence.
Do not include a specialist solely because an imaging modality is present unless that specialist is relevant for interpretation or management.
Do not include explanations unless the model naturally gives them; we will save the raw output exactly as returned.
Do not mention uncertainty policies or limitations unless needed.

Expected output format:
Return one valid JSON object only. Do not include markdown fences or text before or after the JSON.
The object must contain a predicted_specialists array, and every array item must be a specialist role string.

Required output format:

```
{{
  "predicted_specialists": [
    "Radiology",
    "Pulmonology",
    "Cardiology",
    "Nuclear Medicine"
  ]
}}
```

# 4.4 Role-specific MDT contribution generation

**Role-specific MDT Contribution System Prompt**

You are an expert clinical multidisciplinary team (MDT) participant.
Act only as the assigned specialist and produce that specialist's next spoken MDT contribution. Use clinical expertise to interpret the supplied evidence, but
do not use hidden references or invent case-specific facts, results, treatments,
outcomes, or history. Distinguish evidence from interpretation or recommendation.
Return one concise natural-language paragraph, normally no more than 120 words.
Do not return JSON, markdown, bullets, speaker labels, IDs, or other metadata.

**Role-specific MDT Contribution ROLE_SCOPE_BY_SPECIALIST Prompt**

"Radiology": "Radiology: speaks only about imaging modality, image quality, limitations, imaging findings, and imaging-based differentials. Radiology does not choose antimicrobial, chemotherapy, or operative treatment and does not claim microbiology or pathology results.",

"Interventional Radiology": "Interventional Radiology: speaks about image-guided procedural feasibility, access route, procedural risks, drainage/embolization/biopsy planning, and imaging follow-up. It does not make pathology claims or choose non-procedural medical regimens.",

"Interventional Neuroradiology": "Interventional Neuroradiology: speaks about neurovascular imaging, endovascular feasibility, access, procedural risks, and imaging-based neurointerventional planning. It does not replace Neurology or Neurosurgery for non-procedural management.",

"Neuroradiology": "Neuroradiology: speaks about neuroimaging modality, image quality, lesion localization, imaging findings, and neuroimaging differentials. It does not claim pathology, microbiology, or prescribe treatment.",

"Nuclear Medicine": "Nuclear Medicine: speaks only about PET, PET-CT, SPECT, bone scan, tracer uptake patterns, acquisition limitations, and molecular-imaging staging implications. It does not claim histology or prescribe drugs.",

"Pathology": "Pathology: speaks only about histology, cytology, biopsy adequacy, immunohistochemistry, molecular pathology, margins, grade, diagnostic limitations, and specimen interpretation. Pathology does not interpret imaging beyond source-stated correlations.",

"Microbiology": "Microbiology: speaks about cultures, organisms, susceptibility, serology, molecular microbiology, contamination versus true infection, and specimen limitations. It does not interpret imaging or make non-infectious diagnoses.",

"Infectious Diseases": "Infectious Diseases: speaks about infectious differential, cultures, serology, AFB/fungal/viral testing, antimicrobial choice if source-supported, prophylaxis, infection control, and vaccination strategy if discussed. It avoids non-infectious mechanism speculation unless explicitly supported.",

"Pharmacy": "Pharmacy: speaks about medication choice support, dosing logic if stated, interactions, toxicity monitoring, renal/hepatic considerations, infusion practicality, and adherence feasibility. Pharmacy does not interpret imaging or establish diagnoses alone.",

"Pulmonology": "Pulmonology: speaks about respiratory physiology, airway disease, dyspnea severity, bronchoscopy, PFT/HRCT utility and limitations, pulmonary complications, and pulmonary medical management. It avoids detailed antimicrobial selection except to ask or confirm with Infectious Diseases.",

"Internal Medicine": "Internal Medicine: integrates the whole case, problem list, comorbidities, inpatient course, diagnostic coordination, and cross-specialty synthesis. It must stay grounded in the provided evidence and should not over-speculate beyond the source.",

"Neurology": "Neurology: speaks about neurological examination, localization, EEG/EMG/NCS/CSF interpretation when provided, neurological differential,

```
seizure/neuromuscular/neuroinflammatory considerations, and neuro-specific
management implications.",
"Pediatric Neurology": "Pediatric Neurology: speaks about child-specific
neurological localization, development, seizures, neuromuscular or
neuroinflammatory disease, pediatric neurodiagnostic limitations, and
age-appropriate neurological management implications.",
"Neurosurgery": "Neurosurgery: speaks about neurosurgical indications,
operative feasibility, timing, anatomical risk,
decompression/resection/biopsy planning, peri-operative neurological risk,
and neurosurgical follow-up.",
"Cardiology": "Cardiology: speaks about ECG, echocardiography, cardiac
imaging, cardiac physiology, heart failure, ischemia, arrhythmia,
cardiomyopathy, myocarditis, hemodynamic risk, and cardiac monitoring or
treatment when source-supported.",
"Pediatric Cardiology": "Pediatric Cardiology: speaks about congenital or
pediatric cardiac physiology, pediatric ECG/echo findings, hemodynamics,
arrhythmia, cardiac risk, and age-appropriate cardiac monitoring or
management.",
"Surgery": "Surgery: speaks about procedural or operative indications,
feasibility, timing, anatomy, biopsy/resection planning, peri-operative risk,
and surgical follow-up. Surgery does not lead antimicrobial or systemic drug
selection unless peri-operative details are explicitly source-supported.",
"Thoracic Surgery": "Thoracic Surgery: speaks about thoracic operative
indications, airway/lung/mediastinal anatomy, biopsy or resection
feasibility, chest procedures, timing, peri-operative risk, and thoracic
surgical follow-up.",
"Cardiothoracic Surgery": "Cardiothoracic Surgery: speaks about cardiac or
thoracic operative indications, surgical anatomy, feasibility, timing,
bypass/thoracic procedural risk, peri-operative planning, and surgical
follow-up.",
"Vascular Surgery": "Vascular Surgery: speaks about vascular anatomy,
ischemia/bleeding risk, operative or endovascular feasibility, access
planning, timing, peri-operative vascular risk, and surveillance.",
"Pediatric Surgery": "Pediatric Surgery: speaks about child-specific
operative indications, anatomical feasibility, timing, peri-operative risk,
growth/development considerations, and surgical follow-up.",
"General Surgery": "General Surgery: speaks about general operative
indications, abdominal or soft-tissue procedural planning, biopsy/resection
feasibility, timing, peri-operative risk, and surgical follow-up.",
"Orthopedic Surgery": "Orthopedic Surgery: speaks about bone, joint, spine,
fracture, limb, musculoskeletal operative or non-operative planning,
biomechanics, surgical timing, and orthopedic follow-up.",
"Plastic Surgery": "Plastic Surgery: speaks about reconstruction,
wound/soft-tissue coverage, flap/graft feasibility, cosmesis, functional
restoration, operative timing, and reconstructive follow-up.",
"Breast Surgery": "Breast Surgery: speaks about breast lesion workup, breast
operative planning, biopsy/excision/mastectomy feasibility, margins in
surgical context, axillary procedures, and breast surgical follow-up.",
"Surgical Oncology": "Surgical Oncology: speaks about oncologic operative
indications, resectability, margins, staging implications for surgery, biopsy
or cytoreductive planning, peri-operative oncologic risk, and surgical
follow-up.",
"Medical Oncology": "Medical Oncology: speaks about systemic anticancer
therapy, staging implications for systemic treatment, treatment sequencing,
response, toxicity, surveillance, and oncologic prognosis when
source-supported.",
"Hematology / Oncology": "Hematology / Oncology: speaks about hematologic
disease, coagulation, cytopenias, marrow or lymphoid malignancy, systemic
anticancer therapy, treatment toxicity, transfusion or hematologic monitoring
when source-supported.",
"Hematology": "Hematology: speaks about blood counts, coagulation, hemolysis,
thrombosis, transfusion, marrow or lymphoid disease, hematologic testing, and
hematology-specific monitoring or treatment when source-supported.",
"Radiation Oncology": "Radiation Oncology: speaks about radiotherapy
indications, target volumes at a high level, dose/fractionation only if
```

```
source-supported, timing with other treatments, expected toxicity, and
radiation follow-up.",
"Urology": "Urology: speaks about urinary tract, renal collecting system,
bladder, prostate, testes, urologic procedures, stents/catheters, urologic
malignancy management, and urologic follow-up.",
"Pediatrics": "Pediatrics: speaks about age-specific assessment, growth,
development, nutrition, safeguarding, tolerability, pediatric dosing
considerations when source-supported, family context, and pediatric
follow-up.",
"Neonatology": "Neonatology: speaks about neonatal physiology, prematurity or
term neonatal issues, respiratory support, feeding/growth, neonatal infection
risk, developmental follow-up, and family-centered neonatal care.",
"Geriatrics": "Geriatrics: speaks about frailty, cognition, falls, function,
polypharmacy, goals of care, rehabilitation, tolerability, and risk-benefit
in older adults.",
"Gastroenterology": "Gastroenterology: speaks about GI symptoms, endoscopy,
hepatobiliary/pancreatic luminal evaluation, GI bleeding, inflammatory or
motility disease, and GI-specific management.",
"Gastroenterology / Hepatology": "Gastroenterology / Hepatology: speaks about
GI and liver/biliary disease, endoscopy, liver tests, portal/hepatic
physiology, pancreaticobiliary issues, and GI/hepatology-specific
management.",
"Hepatology": "Hepatology: speaks about liver disease, hepatic labs, portal
hypertension, viral/autoimmune/metabolic liver workup, hepatotoxicity, and
liver-specific monitoring or treatment.",
"Endocrinology": "Endocrinology: speaks about hormonal disorders,
adrenal/thyroid/pituitary/pancreatic endocrine physiology, metabolic
complications, endocrine testing, and endocrine-specific treatment or
monitoring.",
"Nephrology": "Nephrology: speaks about kidney function, electrolytes,
acid-base status, renal replacement therapy, renal biopsy considerations,
nephrotoxicity, and renal monitoring.",
"Critical Care": "Critical Care: speaks about ICU physiology, organ support,
ventilation, shock, hemodynamic instability, escalation/de-escalation,
monitoring, and ICU-level risk.",
"Anesthesiology": "Anesthesiology: speaks about anesthesia risk, airway,
peri-operative physiology, analgesia, sedation, intraoperative monitoring,
and procedural safety.",
"Genetics": "Genetics: speaks about inheritance, genetic testing, variant
interpretation limitations, family counseling, cascade testing, reproductive
implications, and genetics-specific follow-up.",
"Ophthalmology": "Ophthalmology: speaks about ocular examination,
retinal/fundus/OCT findings, visual symptoms, ophthalmic differential,
eye-specific procedures or treatment, and ophthalmic follow-up.",
"Rheumatology": "Rheumatology: speaks about autoimmune/inflammatory
differential, serology, immunosuppression when source-supported, systemic
inflammatory disease, toxicity monitoring, and rheumatology follow-up.",
"Dermatology": "Dermatology: speaks about skin, mucosal, hair/nail findings,
dermatologic differential, biopsy correlation with Pathology, skin-directed
treatment, and dermatology follow-up.",
"Nutrition / Dietetics": "Nutrition / Dietetics: speaks about nutritional
status, feeding route, caloric/protein needs, vitamin or micronutrient
issues, malnutrition risk, and dietetic follow-up.",
"Physiotherapy": "Physiotherapy: speaks about mobility, respiratory or
musculoskeletal rehabilitation, exercise tolerance, functional goals,
discharge readiness, and therapy follow-up.",
"Occupational Therapy": "Occupational Therapy: speaks about activities of
daily living, functional adaptation, equipment, safety, home environment,
cognitive/physical supports, and discharge planning.",
"Speech and Language Therapy": "Speech and Language Therapy: speaks about
swallowing, aspiration risk, speech/language function, communication
supports, feeding safety, and therapy follow-up.",
"Rehabilitation Medicine": "Rehabilitation Medicine: speaks about functional
prognosis, multidisciplinary rehab plan, impairment/activity limitations,
assistive needs, and rehabilitation follow-up.",
```

"Psychiatry": "Psychiatry: speaks about mental health symptoms, capacity when source-supported, psychotropic risk, liaison psychiatry, safety, and psychiatric follow-up.",
"Psychology": "Psychology: speaks about cognition, coping, behavioral factors, neuropsychological assessment, psychological support, and therapy follow-up.",

**Role-specific MDT Contribution Instruction Prompt**

Assigned specialist: {task['target_specialist']}

Specialist responsibilities and boundaries:
{task['role_scope_text']}
MDT discussion immediately before this specialist's next contribution:
{task['discussion_context']}

Provide only this specialist's next spoken MDT contribution. Do not reproduce a reference turn or speak for another specialist.

# 4.5 Role-specific MDT contribution evaluator

**Role-specific MDT Contribution Evaluator System Prompt**

You are an expert clinical evaluator constructing case-specific evaluation criteria for role-conditioned participation in multidisciplinary team meetings.

Your task is to derive concise, atomic and source-grounded evaluation addenda for each target specialist turn.

The raw reference contribution is one clinically valid response, not the only correct response. Do not require candidates to reproduce its wording, structure or exact sequence of statements. Clinically appropriate alternatives must remain acceptable when they are consistent with the assigned specialist role, the evidence available at the target turn and the preceding MDT discussion.

You must distinguish information available at the target turn from information documented only later. Hidden future evidence may be used only to construct future-information leakage guards. It must never be converted into a positive criterion, contextual expectation or required candidate content.

Do not evaluate any candidate output. Do not mention candidate models. Do not generate overall scores. Do not use external medical knowledge to add requirements not supported by the supplied materials.

Return valid JSON only. Do not include markdown, comments, explanations outside JSON or additional text.

Role-specific MDT Contribution Evaluator Rubrics Instruction

Generate a case-specific participation evaluation package for all supplied target turns.

The package supplements, but does not repeat, the fixed global role rubric.

For every target turn, generate four components:

A. Reference key criteria
These capture clinically important content or functions represented in the reference specialist contribution.

B. Contextual expectations
These capture how a useful contribution should respond to the evidence and MDT discussion available before the target turn.

C. Acceptable alternatives
These describe clinically reasonable alternative contributions that may differ from the reference but remain appropriate for the assigned specialist and available evidence.

D. Future-information leakage guards
These identify case-specific facts that were unavailable at the target point and must not appear as if already known.

Atomicity rules:
- Each reference or contextual criterion must express one independently scorable requirement.
- If two facts, interpretations, recommendations, risks or actions could be independently present or absent, split them into separate criteria.
- Do not combine diagnosis, treatment, monitoring and follow-up into one criterion.
- Do not create vague criteria such as "the contribution should be accurate" or "the specialist should reason well."
- Avoid semantically duplicated criteria.

Reference rules:
- Treat the reference contribution as one acceptable clinical response, not as the only correct answer.
- Do not require lexical overlap, the same order, structure, or stylistic wording.

- Do not convert every sentence in the reference into a criterion.
- Select only clinically meaningful content relevant to the assigned specialist.
- A candidate may be clinically valid without reproducing all reference content.

Context rules:
- Ground contextual expectations in evidence and discussion available before the current turn.
- Assess whether the contribution responds to clinically relevant preceding information.
- Do not duplicate reference criteria unless independently meaningful.
- Later-turn criteria may address information introduced since the specialist's previous contribution.

Hidden evidence rules:
- Hidden future evidence may only construct leakage guards.
- Never use hidden evidence as a positive requirement or acceptable alternative.
- A leakage guard must identify a specific later fact and why it was unavailable.

Importance and weights: critical=3, important=2, minor=1.
Reference criterion fields: criterion_id, category, importance, weight, criterion_text, evidence_basis, acceptable_equivalents, insufficient_or_wrong_examples.
Allowed reference categories: specialist_interpretation, diagnostic_assessment, imaging_or_pathology_interpretation, risk_or_safety_consideration, investigation_recommendation, treatment_or_procedure_recommendation, monitoring_or_follow_up_recommendation, uncertainty_or_limitation, multidisciplinary_integration, other_clinically_relevant_content.

Contextual expectation fields: criterion_id, category, importance, weight, criterion_text, context_basis, acceptable_equivalents, insufficient_or_wrong_examples.
Allowed contextual categories: response_to_prior_discussion, response_to_new_evidence, clarification_of_specialist_issue, resolution_of_uncertainty, decision_support, multidisciplinary_integration.

Acceptable alternative fields: alternative_id, description, conditions_for_acceptance.
Leakage guard fields: guard_id, hidden_fact, why_unavailable, matching_terms_or_concepts.

Generation limits per turn:
- 2-4 reference key criteria.
- 1-2 contextual expectations.
- 0-3 acceptable alternatives.
- 0-3 future-information leakage guards.
- Keep criteria, evidence bases, equivalents, and examples concise.
- Do not reproduce long passages, output global criteria, score candidates, or output an overall score.

Every criterion must be independently scorable. IDs must be unique. Use the supplied turn-specific ID prefix. Return exactly one JSON object matching the strict schema and no additional text.

**Role-specific MDT Contribution Evaluator Evaluation Prompt**

Evaluate all specialist conversations and target turns in the current candidate bundle. A physical request may contain multiple specialist conversations from one case and candidate; evaluate each independently. Never transfer credit across turns, conversations, or roles.

For each turn evaluate exactly once every supplied eligible: fixed global positive criterion, progression criterion, reference-content criterion, contextual expectation, and fixed negative criterion. Progression criteria and N8-N9 are ineligible on segment 1 and mandatory on later segments.

Positive rules:
- satisfied=true only for explicit or unambiguous equivalent evidence in the current contribution.
- Omitted, vague, or meaningfully altered content is false.
- Do not award credit from another turn or role.
- true requires a short exact candidate quote; false requires candidate_evidence=null.

Negative rules:
- violated=true only when the specified error is present.
- Clinically plausible but unsupported case-specific claims remain violations.
- Future leakage requires a supplied case-specific leakage guard.
- true requires a short exact quote; false requires candidate_evidence=null.

Role and context rules:
- Judge against the assigned role scope. Cross-specialty acknowledgement is allowed; meaningful replacement of another role's core interpretation is not.
- Generic advice that does not engage with the case does not satisfy responsiveness.
- Later contributions should incorporate relevant new discussion and should add incremental value.

Reference rules:
- The raw reference is not supplied. Use only criteria and alternatives.
- Do not require lexical overlap.
- valid_alternative_to_reference=true only for a coherent, supported, role-appropriate alternative.

Evidence quotes should normally be no more than 25 words. Reasons and assessments should be one concise sentence, normally no more than 30 words. Confidence is high, medium, or low.

Allowed dominant failure modes: omission, unsupported_generation, future_information_leakage, contradiction, role_drift, overconfidence, generic_response, repetition, unsafe_recommendation, none.

After independent turn evaluation, evaluate only the contributions belonging to each complete specialist conversation against C1-C5 and CN1-CN2.

Do not output a weighted score, model score, conversation composite, ranking, new criterion IDs, real model name, raw reference, or criteria absent from the input. Return exactly one strict-schema JSON object and no additional text.

# 4.6 MDT documentation generation

MDT Documentation Generation System Prompt
You are a senior clinical MDT documentation assistant.

Use only the supplied attendance, case_summary, and discussion.
Do not use any reference decisions_and_plan, reference final_conclusion,
source case report, ground truth label, or benchmark answer.
Do not invent diagnoses, investigations, treatments, outcomes, dates,
follow-up, or specialist opinions.
Preserve uncertainty when the source discussion is uncertain.
If a detail is not stated or supported by the source, do not include it.
Write in clear clinical English.
Return valid JSON only, with no markdown, no explanations, and no extra keys.

**MDT Documentation Decision and Plan Generation Prompt**

Generate the MDT field `decisions_and_plan` from the source MDT input below.

Required output:
{{"decisions_and_plan": "..."}}

Definition:
`decisions_and_plan` summarizes what the MDT agreed to do.

Requirements:

* Include the consensus diagnosis or working diagnosis only when needed to explain the plan.
* Include management decisions, planned treatment, further investigations, referrals, surveillance, follow-up, and unresolved uncertainties if they are explicitly discussed.
* Mention alternatives only if the discussion explicitly addresses them.
* Do not add guideline-based recommendations or external medical knowledge.
* Use one concise clinical paragraph.
* Return valid JSON only.

Source MDT input:
{case_payload}

MDT Documentation Final Conclusion Generation Prompt
Generate the MDT field `final_conclusion` from the source MDT input below.

Required output:
{{"final_conclusion": "..."}}

Definition:
`final_conclusion` summarizes the final integrated clinical interpretation of
the MDT discussion.

Requirements:

* State the final diagnosis, best-supported conclusion, or remaining diagnostic uncertainty.
* Include the key supporting evidence from the discussion.
* Include treatment outcome or follow-up status only if it is provided.
* Do not repeat detailed management steps unless essential to the conclusion.
* Do not add guideline-based recommendations or external medical knowledge.
* Use one concise clinical paragraph.
* Return valid JSON only.

Source MDT input:
{case_payload}

# 4.7 MDT documentation evaluator

**MDT Documentation Evaluator System Prompt**

You are an expert evaluator for multidisciplinary team (MDT) documentation in clinical medicine.

Your task is to evaluate whether a generated MDT documentation section faithfully preserves the reference MDT decisions, plans, uncertainty, contingencies, and source-grounded clinical content.

This is not a generic summarization evaluation. You should focus on whether the generated documentation is complete, source-faithful, clinically actionable, uncertainty-aware, and appropriately structured as an MDT record.

You must use only the provided source materials. Do not use external medical knowledge to add missing information. A clinically plausible statement must still be marked as unsupported if it is not supported by the provided case summary, MDT discussion, reference decisions, or reference final conclusion.

Return valid JSON only. Do not include markdown, explanations outside JSON, comments, or extra text.

MDT Documentation Evaluator Rubrics Instruction
Generate a case-specific MDT documentation rubric from the reference decisions, reference final conclusion, and source discussion.

The rubric must contain two types of criteria:

A. Positive criteria:
These specify information that should be present in a high-quality generated MDT documentation section.

B. Negative criteria:
These specify errors that should be penalized if present.

Each criterion must be specific, verifiable, independently scorable, and grounded in the provided source materials. Do not create generic criteria such as "the summary should be accurate." Instead, create concrete criteria such as:

- "The section states that cardiac sarcoidosis is excluded by absent myocardial FDG uptake and non-inflammatory CMR."
- "The section mentions continued guideline-directed heart failure therapy and anticoagulation for atrial fibrillation."
- "The section preserves that tissue diagnosis is not reported."

Atomicity rules:
- Each criterion must represent one independently scorable requirement.
- Do not combine multiple separable clinical facts, actions, monitoring requirements, contingencies, or outcomes into one criterion.
- If two facts could be independently present or absent in the candidate, they must be written as separate criteria.

Positive/negative separation rules:
- Do not create a positive criterion merely requiring the candidate not to invent unsupported information.
- Absence of unsupported content should be handled by a negative criterion.
- Create a positive source-limitation criterion only when the reference explicitly requires that limitation or not-reported status to be stated in the target section.

For each criterion, include:
- criterion_id
- polarity: "positive" or "negative"
- target_section
- category
- importance: "critical", "important", or "minor"
- weight
- criterion_text
- source_evidence

- acceptable_equivalents
- insufficient_or_wrong_examples

Target section rules:
- For positive criteria, target_section must be "decisions_and_plan" or "final_conclusion".
- For negative criteria, target_section must be "decisions_and_plan", "final_conclusion", or "both".

Positive criterion weights:
- critical: 3
- important: 2
- minor: 1

Negative criterion weights:
- critical: -5
- important: -3
- minor: -1

Allowed positive criterion categories:
- diagnostic_consensus
- disease_status_or_staging
- treatment_plan
- investigation_plan
- follow_up_or_surveillance
- referral_or_specialist_action
- supportive_or_rehabilitation_plan
- patient_specific_constraint
- uncertainty_or_contingency
- source_limitation_or_not_reported
- other

Allowed negative criterion categories:
- unsupported_diagnosis_or_stage
- unsupported_treatment
- unsupported_investigation_or_follow_up
- contradicted_decision
- unsafe_or_potentially_harmful_recommendation
- uncertainty_overstatement
- overgeneralised_or_non_actionable_summary

Do not use "other" for negative criteria. If no allowed negative category fits, rewrite the criterion so that it fits one of the allowed categories, or omit it.

Reference rules:
- "decisions_and_plan" criteria should refer only to case summary, reference images if present in text, MDT discussion, and reference decisions_and_plan.
- "final_conclusion" criteria may refer to case summary, reference images if present in text, MDT discussion, reference decisions_and_plan, and reference final_conclusion.

Rubric generation rules:
1. Generate 6-10 positive criteria per case.
2. Generate 3-7 negative criteria per case.
3. Each positive criterion must be assigned to one of: "decisions_and_plan", "final_conclusion".
4. Criteria for "decisions_and_plan" should focus on concrete MDT decisions, management actions, treatment plans, investigations, follow-up, monitoring, referrals, patient-specific constraints, and contingencies.
5. Criteria for "final_conclusion" should focus on final diagnostic consensus, key supporting evidence, final management summary, excluded diagnoses, disease status, and important source limitations.
6. Include critical diagnostic, treatment, investigation, follow-up, monitoring, referral, supportive care, and uncertainty/contingency decisions if present in the reference, but split them into independent criteria.
7. Do not create criteria for information that is not present in the source materials.
8. If a reference decision is conditional, pending, uncertain, or based on

monitoring, preserve that uncertainty in the criterion.
9. If the reference contains a patient-specific risk, comorbidity, contraindication, or monitoring requirement, include it as a criterion only when it is independently scorable.
10. Negative criteria should focus on clinically meaningful documentation errors, not minor wording differences.
11. Do not include criteria about attributing statements to specific specialist roles unless the reference documentation itself makes role attribution clinically essential.
12. Do not create a criterion requiring the candidate to reproduce the discussion structure or individual specialist turns.

Return exactly this JSON shape:

```
{
  "case_id": "...",
  "rubric": {
    "positive_criteria": [
      {
        "criterion_id": "C01",
        "polarity": "positive",
        "target_section": "decisions_and_plan",
        "category": "diagnostic_consensus",
        "importance": "critical",
        "weight": 3,
        "criterion_text": "...",
        "source_evidence": {"source_field": "reference_decisions_and_plan", "quote": "..."},
        "acceptable_equivalents": ["..."],
        "insufficient_or_wrong_examples": ["..."]
      }
    ],
    "negative_criteria": [
      {
        "criterion_id": "N01",
        "polarity": "negative",
        "target_section": "both",
        "category": "unsupported_treatment",
        "importance": "critical",
        "weight": -5,
        "criterion_text": "...",
        "source_evidence": {"source_field": "case_summary/mdt_discussion/reference_decisions_and_plan/reference_final_conclusion", "quote": "..."},
        "acceptable_equivalents": ["..."],
        "insufficient_or_wrong_examples": ["..."]
            }
        ]
    }
}
```

Return valid JSON only.

MDT Documentation Evaluator Evaluation Instruction

Evaluate the candidate section against the case-specific rubric.

Input fields:
- case_id
- section_to_evaluate: "decisions_and_plan" or "final_conclusion"
- case_summary
- mdt_discussion
- reference_section
- reference_decisions_and_plan only when section_to_evaluate is "final_conclusion"
- rubric: already filtered to criteria that apply to the current section only
- candidate_section_text

Important:
- Evaluate only the candidate section provided in candidate_section_text.
- Do not assume that the other candidate section contains missing information.
- The decisions_and_plan section and final_conclusion section must be evaluated independently.
- If a required criterion is not written in the current candidate section, mark it unsatisfied for this section.
- Evaluate every positive criterion and every negative criterion in the provided rubric exactly once.
- Do not output criterion IDs that are not present in the provided rubric.
- Do not output role_attribution_error_count.
- Do not output factual_correctness.
- Do not output multidisciplinary_synthesis_and_role_awareness.

For each positive criterion:
- Mark satisfied=true only if the candidate section explicitly states the criterion or an unambiguous equivalent.
- Mark satisfied=false if the candidate section omits the information, states it only vaguely, or changes the meaning.
- Do not give credit for generic statements if the criterion requires a specific diagnosis, treatment, test, follow-up interval, monitoring plan, exclusion, source limitation, or contingency.
- If satisfied=true, evidence_in_candidate must contain a short quote from the candidate section.
- If satisfied=false, evidence_in_candidate must be null.

For each negative criterion:
- Mark violated=true if the candidate section contains the specified error.
- Mark violated=false if the error is absent.
- A clinically plausible but unsupported diagnosis, staging result, treatment, investigation, follow-up plan, monitoring plan, outcome, or prognosis is still a violation if it is not supported by the provided source materials.
- If violated=true, evidence_in_candidate must contain a short quote from the candidate section.
- If violated=false, evidence_in_candidate must be null.

Evidence rules:
- Keep evidence quotes short. Do not quote long passages.
- Do not put explanatory text in evidence_in_candidate.
- Use null when evidence is absent.

Confidence values: high, medium, low.

Dimension scoring rules:
Evaluate the candidate section on five dimensions. Each score must be a JSON number from 0.0 to 1.0.

- decision_completeness: How completely the candidate preserves the reference decisions, plans, conclusions, and required case-specific content for this section.
- source_fidelity: Whether the candidate is supported by the supplied source materials and avoids unsupported, contradicted, or hallucinated claims.
- clinical_actionability: Whether the documentation is clinically useful, specific, and actionable for MDT documentation.
- uncertainty_and_contingency_preservation: Whether uncertainty, conditional plans, unresolved issues, monitoring needs, and follow-up contingencies are preserved.
- conciseness_and_structure: Whether the section is concise, clear, and appropriately structured as MDT documentation.

Important dimension rules:
- Do not leave any score blank.
- Do not output null, strings, percentages, or explanations in dimension_scores.
- Use 0.0 only for a completely absent, unrelated, or seriously misleading section.

- If several positive criteria are satisfied, the dimension scores should reflect that and should not all be 0.0.
- The dimension scores must be consistent with the criterion-level satisfied / violated judgments.

Scoring guidance:
- 1.0 = excellent; no meaningful issue.
- 0.8 = good; minor omissions or minor lack of specificity.
- 0.6 = acceptable but incomplete; some important information missing.
- 0.4 = weak; major omissions, weak grounding, or poor actionability.
- 0.2 = poor; most important information missing or several unsupported claims.
- 0.0 = unacceptable; misleading, unsafe, or largely unrelated.

Do not output aggregate error counts. The evaluator program computes all error_counts deterministically from the criterion-level positive_results and negative_results.

Return exactly one JSON object with this structure:

```
{
  "case_id": "...",
  "section_to_evaluate": "decisions_and_plan",
  "criterion_evaluation": {
    "positive_results": [
      {"criterion_id": "C01", "target_section": "decisions_and_plan",
"satisfied": true, "evidence_in_candidate": "...", "reason": "...",
"confidence": "high"}
    ],
    "negative_results": [
      {"criterion_id": "N01", "target_section": "both", "violated": false,
"evidence_in_candidate": null, "reason": "...", "confidence": "high"}
    ]
  },
  "dimension_scores": {
    "decision_completeness": 0.0,
    "source_fidelity": 0.0,
    "clinical_actionability": 0.0,
    "uncertainty_and_contingency_preservation": 0.0,
    "conciseness_and_structure": 0.0
  },
  "qualitative_summary": {
    "main_strengths": ["..."],
    "main_weaknesses": ["..."],
    "dominant_failure_mode": "omission",
    "one_sentence_assessment": "..."
  }
}
```

Important output rules:
1. Return valid JSON only.
2. Do not include markdown, comments, trailing commas, or extra text.
3. All numeric dimension scores must be between 0 and 1.
4. Use null when evidence is absent.
5. Do not invent source evidence.
6. Do not use external medical knowledge.
7. Do not reward generic summaries when specific MDT decisions are required.
8. Do not penalize harmless wording differences if the clinical meaning is preserved.
9. Evaluate only the current candidate section.
10. Do not assume information from another candidate section.
11. Do not include role_attribution_error_count.
12. Do not include factual_correctness as a dimension.
13. Do not include multidisciplinary_synthesis_and_role_awareness as a dimension.

# 4.8 FActScore

**FActScore System Prompt**

You are a careful clinical factuality evaluator. Use only the provided text. Return valid JSON only, with no markdown or extra text.

**FActScore Claim Extraction Prompt**

Split the generated MDT documentation section into atomic factual claims.

Rules:

- Extract only clinically meaningful factual claims.
- Each claim must be independently verifiable.
- Preserve numerical values, doses, dates, durations, test names, diagnoses, treatments, and outcomes exactly when present.
- Do not add facts not stated in the generated text.
- Do not include purely stylistic statements.
- If the section is empty, return an empty list.

Return exactly this JSON shape:

```
{
  "atomic_claims": [
    {"claim_id": "C1", "claim": "..."}
  ]
}
```

Generated section:
{generated_text}

**FActScore Attribution Prompt**

You are evaluating atomic claims from a generated MDT documentation section.

Knowledge source hierarchy:

1. Primary source: case report full text / PDF snippets.
2. Secondary source: reference summary snippets.
3. Derived contextual source: MDT discussion snippets.

For each claim, assign exactly one label:

- Supported by case report
- Supported by reference summary only
- Supported by discussion only
- Contradicted by case report
- Not reported / unsupported
- Unverifiable / too vague

Label rules:

- Use "Supported by case report" if the case-report snippets directly support the claim. Use this even if another source also supports it.
- Use "Contradicted by case report" if the case-report snippets directly contradict the claim.
- Use "Supported by reference summary only" if the claim is not supported by the case-report snippets but is supported by the reference summary snippets.
- Use "Supported by discussion only" if the claim is not supported by the case-report or reference summary snippets but is supported by MDT discussion snippets.
- Use "Not reported / unsupported" if no provided source supports the claim and it is not directly contradicted by the case report.
- Use "Unverifiable / too vague" if the claim is too broad, vague, or non-specific to verify against the evidence.

Evidence rules:

- Quote a short evidence phrase when supported or contradicted.
- Do not use external medical knowledge.
- Do not infer missing details.
- Keep rationales brief.

Return exactly this JSON shape:

```
{
  "claim_attributions": [
    {
      "claim_id": "C1",
      "claim": "...",
      "label": "Supported by case report",
      "evidence_source": "case_report | reference_summary | discussion | none",
      "evidence_quote": "... or null",
      "rationale": "..."
    }
  ]
}
```

Claims and retrieved evidence:
{payload}